\documentclass[10pt]{article}
\usepackage[preprint]{tmlr}

\usepackage{amsmath,amssymb,amsthm}
\usepackage{booktabs}
\usepackage{float}
\usepackage{algorithm}
\usepackage{algpseudocode}
\usepackage{mathtools}
\usepackage{bm}
\usepackage{graphicx}
\usepackage{tikz}
\usetikzlibrary{arrows.meta,positioning}
\usepackage{hyperref}
\usepackage{url}
\hypersetup{hidelinks,pdftitle={Structure-Guided Generative Diffusion: A Dyson Brownian Motion Approach}}

\newtheorem{theorem}{Theorem}
\newtheorem{lemma}[theorem]{Lemma}
\newtheorem{proposition}[theorem]{Proposition}
\newtheorem{corollary}[theorem]{Corollary}
\newtheorem{remark}[theorem]{Remark}

\newtheorem{assumption}[theorem]{Assumption}

\newtheorem{suppthm}{Theorem}[theorem]

\newtheorem{suppprop}[suppthm]{Proposition}
\newtheorem{suppcor}[suppthm]{Corollary}
\newtheorem*{boundaryremark}{Remark}

\newcommand{\R}{\mathbb{R}}
\newcommand{\E}{\mathbb{E}}
\newcommand{\Pbb}{\mathbb{P}}
\newcommand{\Ccap}{\mathcal{C}^{\mathrm{cap}}_{k}}
\newcommand{\Ubar}{U_{\mathrm{bar}}}
\newcommand{\tr}{\mathrm{tr}}
\newcommand{\diag}{\mathrm{diag}}

\graphicspath{{figures/}}

\newcommand{\Uconf}{U_{\mathrm{conf}}}
\newenvironment{xtable}{\begin{table}[tb]}{\end{table}}
\newenvironment{xfigure}{\begin{figure}[tb]}{\end{figure}}
\newenvironment{ntable}{\begin{table}[tb]}{\end{table}}
\newcommand{\KL}{\mathrm{KL}}
\newcommand{\PP}{\mathsf P}
\newcommand{\QQ}{\mathsf Q}
\newcommand{\RR}{\mathsf R}

\title{Structure-Guided Generative Diffusion: A Dyson Brownian Motion Approach}
\author{\name Ali Mohades \email ali.mohaddes@uni-hamburg.de \\
  \AND
  \name Hossein Mohades \email mohades.hosein@gmail.com \\
  \AND
  \name Radmehr Karimian \email radmehr.karimian@etu.unige.ch \\
  }
\begin{document}
\maketitle

\begin{abstract}
Generative diffusion models typically learn the underlying structure of a target distribution from data, even when substantial prior knowledge about that structure is available. Encoding this knowledge directly in the dynamics can constrain the states a sampler visits, even when the learned score is inaccurate. We investigate this principle for covariance spectrum generation, where ordering, positivity, spectral bounds, and eigenvalue interactions provide natural structural information.

We introduce Truncated Dyson Brownian Motion (T-DBM), a structure-guided generative diffusion framework that builds Coulomb repulsion and logarithmic barriers directly into the stochastic dynamics. By separating analytically specified structural forces from a learned residual score, our approach preserves spectral feasibility while allowing data-driven adaptation to the target distribution. We establish global strong well-posedness, boundary non-attainment, and exponential convergence to an explicit Gibbs equilibrium. Each exact implicit reverse step preserves feasibility, and we establish one-step robustness bounds for errors in the learned score.

Experiments on synthetic kernels, image patches and protein spectra illustrate the trade-offs between numerical stability, distributional accuracy and computational cost. Relative accuracy varies with the dataset and training-set size.
\end{abstract}

\section{INTRODUCTION}

Low-rank-plus-nugget covariances appear throughout spatial statistics, Gaussian-process priors, and patch models for images.
A $d\times d$ covariance that is well approximated by $k\ll d$ leading eigenpairs plus a positive nugget is completely determined, once a frame $V_k$ is chosen, by an ordered $k$-vector of eigenvalues lying in a Weyl chamber with a spectral floor.
Generating such matrices therefore reduces to generating a constrained spectrum and reconstructing
\[
\Sigma_{\mathrm{gen}}=V_k\,\diag(\lambda)\,V_k^\top+\eta_0\bigl(I-V_kV_k^\top\bigr).
\]
The modelling problem is to learn the distribution of spectra while keeping the dynamics inside this chamber, even when the learned score is inaccurate.
We fix $k$. For rank bounds in truncated diffusion, see \citet{karimian2026}.

Full-matrix Riemannian score models on $\mathbb{S}^d_{++}$ avoid the chamber geometry by working with affine-invariant or log-Euclidean metrics \citep{debortoli2022riemannian}.
They pay a $d\times d$ matrix-exponential cost and spend capacity on the spectral tail that a nugget already accounts for.
Plain $d$-particle Dyson Brownian motion prevents crossings \citep{dyson1962,tao2012}, but it evolves eigenvalues that will be replaced by $\eta_0$ and does not itself enforce a floor or a ceiling.
The spectral floor controls the norm of the inverse covariance, ordering preserves the association between eigenvalues and the prescribed frame, and a moving ceiling provides an upper bound specific to each draw.

\begin{figure}[t]
\centering
\begin{tikzpicture}[
  font=\small,
  box/.style={draw=ovline,fill=ovblue,rounded corners=2pt,line width=0.5pt,align=center,inner xsep=6pt,inner ysep=5pt,text width=11.6cm},
  half/.style={box,text width=5.4cm},
  ref/.style={text=ovdark,font=\footnotesize},
  arr/.style={-{Stealth[length=5pt]},draw=ovline,line width=0.7pt},
  lin/.style={draw=ovline,line width=0.7pt}]
\definecolor{ovline}{HTML}{56646F}
\definecolor{ovdark}{HTML}{3A4650}
\definecolor{ovblue}{HTML}{E4EDF5}
\definecolor{ovsand}{HTML}{F7E9C8}
\newcommand{\ovref}[1]{{\footnotesize\color{ovdark}~(#1)}}
\node[box] (known) {\textbf{Known spectral structure}\ovref{Section~\ref{sec:formulation}}\\Ordering, positivity, spectral bounds and eigenvalue interactions};
\node[box,below=0.42cm of known] (fwd) {\textbf{T-DBM forward diffusion}\ovref{Sections~\ref{sec:formulation}, \ref{sec:theory} and~\ref{sec:range}}\\Coulomb repulsion ($r$-adjacent or all pairs), logarithmic barriers, confinement};
\node[half,below=0.62cm of fwd.south west,anchor=north west] (bar) {\textbf{Analytic barrier score}\\$-\nabla\Ubar$, in closed form\ovref{Section~\ref{sec:theory}}};
\node[half,fill=ovsand,below=0.62cm of fwd.south east,anchor=north east] (res) {\textbf{Learned residual score}\\$s_\theta$, fitted to data\ovref{Section~\ref{sec:training}}};
\path (bar.south)--(res.south) coordinate[midway] (mid);
\node[box,below={0.62cm-5.5pt} of mid] (rev) {\textbf{Implicit reverse step}\ovref{Sections~\ref{sec:discrete} and~\ref{sec:robust}}\\Every exact implicit update preserves feasibility\\and bounds relative-gap changes under score errors.};
\node[box,below={0.42cm-5.5pt} of rev] (rec) {\textbf{Covariance reconstruction}\ovref{Proposition~\ref{prop:spd}}\\Prescribed eigenframe $V_k$ and positive nugget $\eta_0$};
\draw[arr] (known)--(fwd);
\draw[arr] (bar.north|-fwd.south)--(bar.north);
\draw[arr] (res.north|-fwd.south)--(res.north);
\draw[arr] (bar.south)--(bar.south|-rev.north);
\draw[arr] (res.south)--(res.south|-rev.north);
\draw[arr] (rev)--(rec);
\end{tikzpicture}
\caption{Overview of T-DBM. The known structure of the spectrum enters the dynamics analytically (blue); only the residual score is learned from data (yellow). The bound on relative gaps is for a single reverse step.}
\label{fig:overview}
\end{figure}
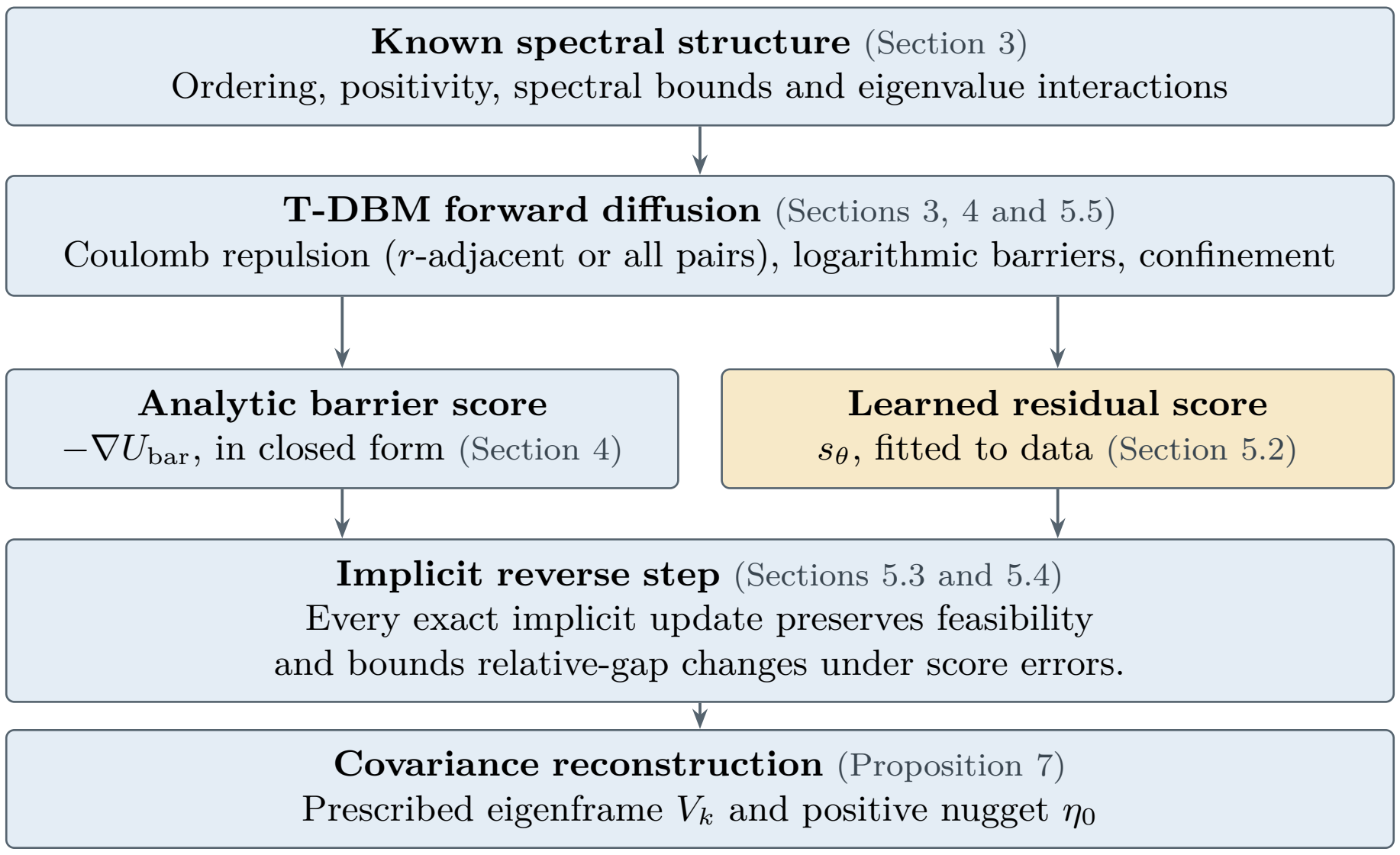

Truncated Dyson Brownian Motion (T-DBM) reduces the state to the ordered top-$k$ eigenvalues together with a scalar soft ceiling $c(t)$, and places analytic barriers on every face of
\begin{equation}
\Ccap=\bigl\{(\lambda,c)\in\R^k\times\R:\ c>\lambda_1>\cdots>\lambda_k>\eta_0>0\bigr\}.
\label{eq:chamber}
\end{equation}
Pairwise Coulomb forces prevent crossings; a soft floor keeps $\lambda_k>\eta_0$; a soft ceiling keeps $\lambda_1<c(t)$.
The process is overdamped Langevin dynamics for an explicit Hamiltonian $H$, so the invariant law and the reverse-time score split cleanly: the singular barrier score is analytic, and only a residual score need be learned.
Figure~\ref{fig:overview} gives an overview.

\paragraph{Contributions.}
(i)~A dual-control Langevin SDE on $\Ccap$ whose drift is exactly $-A\nabla H$ for a constant diffusion tensor $A$.
(ii)~Global strong well-posedness, through a collision-cluster non-hitting theorem that treats corners rather than isolated faces and a Foster--Lyapunov bound that is uniform up to the boundary; an explicit and unique Gibbs invariant law with quantitative convergence bounds; and a hybrid reverse-time SDE whose singular part is closed-form.
(iii)~An algebraically SPD reconstruction (factored apply $O(dk)$; dense form $O(d^2k)$) in a prescribed frame.
(iv)~A local bias--variance theorem for maximum likelihood that suggests a crossover scale for small misspecification. The barrier fixes the $p=k(k-1)/2+2$ exponents with which the density vanishes at its singular factors, trading a variance of order $p/N$ for a bias quadratic in their misspecification.
(v)~A structure-preserving implicit integrator that regularises inverse-gap moments at fixed positive step sizes under finite-moment assumptions, a one-step regression target for the residual score, and a learned T-DBM reverse SDE evaluated against tuned gap-coordinate diffusions on synthetic kernel spectra and on two real datasets.
(vi)~A relative-gap robustness bound for the implicit reverse update, and an extension to $r$-adjacent interactions that retains feasibility with a banded Newton solver (Sections~\ref{sec:robust} and~\ref{sec:range}).

The simulations show that restricting the interaction range can reduce sampling cost within T-DBM. The accuracy comparison with gap-coordinate methods varies across datasets and training-set sizes.
Eigenvectors are treated as observed side information, so T-DBM performs conditional spectral synthesis.
\section{RELATED WORK}

\paragraph{Random-matrix SDEs.}
Dyson showed that the eigenvalues of Hermitian Brownian motion obey a Coulomb-gas SDE and do not collide \citep{dyson1962}.
The connection with non-colliding Brownian motions, $\beta$-ensembles, and Dyson--Ornstein--Uhlenbeck processes is classical \citep{anderson2010rmt,tao2012}.
Non-collision for the Coulomb gas at Dyson $\beta_D\ge 1$ is classical \citep{anderson2010rmt,revuz1999}.
The Vandermonde Doob $h$-transform gives Dyson index $\beta_D=2$. Our pair exponent corresponds to $\beta_D=1$.

Boundary attainability for diffusions with singular repulsion in a constrained domain has, however, been studied directly, and Theorem~\ref{thm:nonhit} should be read against that line rather than as a first result of its kind.

\citet{cepa1997} construct diffusing particles with electrostatic repulsion as solutions of multivalued SDEs, and \citet{cepa2007} prove that mutually repelling Brownian particles admit no multiple collisions---the Coulomb part of our Table~\ref{tab:dim} in the uncapped chamber.
Closest to our setting, \citet{lepingle2010} treats Brownian motion in a convex polyhedron with a repellent drift attached to each face and proves that the reflected-repelled process does not hit the non-smooth part of the boundary, deriving a sufficient condition for non-attainability of a single face from the one-dimensional case; the attainability of the Weyl-chamber walls is settled there for the radial Dunkl process.
Our capped chamber $\Ccap$ is a convex polyhedron of exactly this type, and the mechanism---a Bessel comparison in the normal directions of a boundary stratum---is the same.
For the unit exponents in~\eqref{eq:H}, Table~\ref{tab:dim} records the effective dimension $\delta_S$ for every stratum, including those mixing Coulomb gaps with the two linear walls and the vertex where both walls and all $k$ eigenvalues coincide. These counts hold for all positive parameters in~\eqref{eq:H}.

\citet[Proposition~2.2]{ngotaguchi} establish ordered semi-implicit particle updates using pairwise monotonicity. Theorem~\ref{thm:robust} uses this identity for affine factors to control weighted log ratios under residual errors, including both walls. Finite-range Coulomb gases also have a precedent in \citet{pandey2020}. Section~\ref{sec:range} studies the reverse update and its banded solve for these interactions in the capped chamber.

\paragraph{Wishart and matrix-variate diffusions.}
Wishart processes \citep{bru1991} are the matrix analogue of squared Bessel processes; their eigenvalues satisfy a squared-Bessel particle system with a repulsion of the form $(\lambda_i+\lambda_j)/(\lambda_i-\lambda_j)$ and a degenerating diffusion coefficient $2\sqrt{\lambda_i}$ \citep{song2022eigenvalues}.
T-DBM is not a Wishart eigenvalue process: the diffusion coefficient on each $\lambda_i$ is constant, the potential is a Coulomb-plus-quadratic Hamiltonian, and the state includes an auxiliary ceiling.
The correct full-matrix baseline for generation is therefore a Riemannian or log-Euclidean score model on $\mathbb{S}^d_{++}$, not a Wishart SDE.

\paragraph{Chambers and walls.}
Brownian motion in truncated Weyl chambers has been studied primarily as a killed or conditioned process \citep{konig2010}.
Soft Langevin walls differ from killing: the process is conservative, the invariant is an explicit Gibbs measure with Vandermonde and linear wall factors, and the reverse-time score of each wall is available in closed form.
Mirror Langevin methods sample from constrained convex bodies by changing coordinates \citep{ahn2021mirror}; they do not encode pairwise spectral repulsion.

\paragraph{SPD and Riemannian generative models.}
Score-based models extend to SPD matrices through affine-invariant and log-Euclidean geometries \citep{debortoli2022riemannian,song2021sde}.
These methods generate a full matrix, including an eigenframe.
T-DBM generates only a constrained spectrum and reconstructs $\Sigma$ in a prescribed frame; the two programmes are complementary, and the cost of not sampling $V_k$---any mismatch between the prescribed frame and the true eigenframe enters $\Sigma_{\mathrm{gen}}$ at first order---is a limitation of the present scope rather than a quantity we estimate here.

\paragraph{Constrained and hybrid scores.}
Separating known singular geometry from a learned residual is natural for constrained domains and interacting particle systems \citep{fishman2023constrained,holdijk2023}.
Related constructions exist for simplices and polytopes \citep{floto2023simplex,fishman2023constrained} and for kinetic Langevin dynamics with specular reflection of velocity at the boundary \citep{nordenhog2025}.
T-DBM applies the same split simultaneously to Vandermonde faces, a moving ceiling, and a fixed floor.

\paragraph{Dyson dynamics in machine learning.}
Dyson SDEs have been used to track eigenvalue gaps in private low-rank matrix approximation \citep{mangoubi2022,mangoubi2025} and to generate graphs through permutation-invariant spectral dynamics \citep{schwarz2025}.
In the graph model, the spectrum follows the dynamics induced by a matrix Ornstein--Uhlenbeck process on the adjacency matrix, with a conditional Lie group diffusion for the remaining degrees of freedom.
This work synthesises a low-rank-plus-nugget covariance in a prescribed frame.

We are not aware of a learned covariance-diffusion baseline that generates GP kernels directly. Since T-DBM generates a constrained spectrum rather than a full matrix, the informative comparison is against unconstrained diffusions in coordinates that enforce the same constraints by reparameterisation; Section~\ref{sec:experiments} uses log-gap and softplus-gap VP-SDEs, an unconstrained VP-SDE, and a Gaussian fit. A Riemannian SPD model solves the harder problem of generating the eigenframe as well and is not a like-for-like baseline here.
\space
\section{FORMULATION}
\label{sec:formulation}

\subsection{State space}

Let $\lambda(t)=(\lambda_1(t),\ldots,\lambda_k(t))^\top$ denote the largest $k$ eigenvalues of a $d\times d$ covariance, ordered decreasingly.
Write $z=(\lambda,c)\in\R^{k+1}$ and fix a floor $\eta_0>0$ and a target ceiling $c^\star>\eta_0$.
The boundary of~\eqref{eq:chamber} consists of crossing faces $B_i=\{\lambda_i=\lambda_{i+1}\}$, the ceiling face $B_c=\{c=\lambda_1\}$, and the floor face $B_0=\{\lambda_k=\eta_0\}$.
Throughout, $p=\binom{k}{2}+2$ denotes the number of \emph{singular barrier factors} in $h$: one for each of the $\binom{k}{2}$ pairs $\lambda_i-\lambda_j$, plus the ceiling and floor factors. It is deliberately not the number of codimension-one faces of $\Ccap$, which is $k+1$; the barrier is a product over all pairs, not only over adjacent ones, and $p$ counts the exponents that a fitted model would have to choose.
The associated gaps are

\begin{equation}
X_0=c-\lambda_1,\qquad
X_i=\lambda_i-\lambda_{i+1}\ (1\le i<k),\qquad
X_k=\lambda_k-\eta_0.
\label{eq:gaps}
\end{equation}

A boundary hit occurs if and only if one or more $X_i$ vanish.

\subsection{Hamiltonian and Langevin SDE}

All subsequent statements follow from one design choice: overdamped Langevin dynamics for
\begin{align}
H(\lambda,c)
&= -\sum_{1\le i<j\le k}\log(\lambda_i-\lambda_j)
 -\log(c-\lambda_1)
 -\log(\lambda_k-\eta_0)\nonumber\\
&\quad +\frac{\beta}{2\alpha}\sum_{i=1}^k\lambda_i^2
 +\frac{\kappa}{\sigma_c^2}(c-c^\star)^2,
\label{eq:H}
\end{align}
with $\alpha,\beta,\kappa,\sigma_c>0$.
The first three terms diverge at every face of $\partial\Ccap$; the last two confine at infinity.
Let
\[
A=\diag(\underbrace{\alpha,\ldots,\alpha}_{k},\ \sigma_c^2/2).
\]
With generator convention $\mathcal{L}=f\cdot\nabla+\tr(A\nabla^2)$, the SDE
\begin{equation}
dz=-A\nabla H(z)\,dt+\sqrt{2A}\,dW
\label{eq:sde}
\end{equation}
expands to
\begin{align}
d\lambda_i
&=\Biggl(
\alpha\sum_{j\neq i}\frac{1}{\lambda_i-\lambda_j}
-\beta\lambda_i
-\frac{\alpha\,\delta_{i1}}{c-\lambda_1}
+\frac{\alpha\,\delta_{ik}}{\lambda_k-\eta_0}
\Biggr)dt
+\sqrt{2\alpha}\,dW_i,
\label{eq:dlam}\\
dc
&=\Biggl(
-\kappa(c-c^\star)
+\frac{\sigma_c^2/2}{c-\lambda_1}
\Biggr)dt
+\sigma_c\,dW_c.
\label{eq:dc}
\end{align}
Here $\delta_{i1}$ and $\delta_{ik}$ are Kronecker symbols (not to be confused with the Bessel dimension $\delta_C$ below).

The coordinate $c$ is an adaptive upper spectral scale, not an eigenvalue and not a physical parameter.
It makes the upper wall a Langevin force of $H$ and provides a sample-specific bound without imposing a fixed external cap.
A fixed ceiling $c\equiv c^\star$ is equally well-posed and Gibbs-reversible; $c$ does not enter $\Sigma_{\mathrm{gen}}$.

\begin{remark}[Coefficient consistency]
\label{rem:coeff}
The ceiling coefficient $\sigma_c^2/2$ is forced by $f=-A\nabla H$ once $A_{cc}=\sigma_c^2/2$ is chosen, and it places an isolated ceiling gap exactly at the two-dimensional Bessel non-hitting threshold.
It is not the only such choice: any positive diagonal $A$ paired with $f=-A\nabla H$ gives a Langevin process with the same Gibbs law, and the threshold is a property of that pairing rather than of the numerical value $\sigma_c^2/2$.
The floor force is required if $\lambda_k>\eta_0$ is to be enforced dynamically rather than by an external hard constraint.
The tensor $A$ is diagonal and is scalar exactly when $\sigma_c^2=2\alpha$, since eigenvalue coordinates have diffusion $2\alpha$, while $c$ has diffusion $\sigma_c^2$.
Linear gaps in $z$ remain affine after the whitening $y=A^{-1/2}z$, so the cluster argument of Section~\ref{sec:theory} still applies.
\end{remark}
\section{THEORY}
\label{sec:theory}

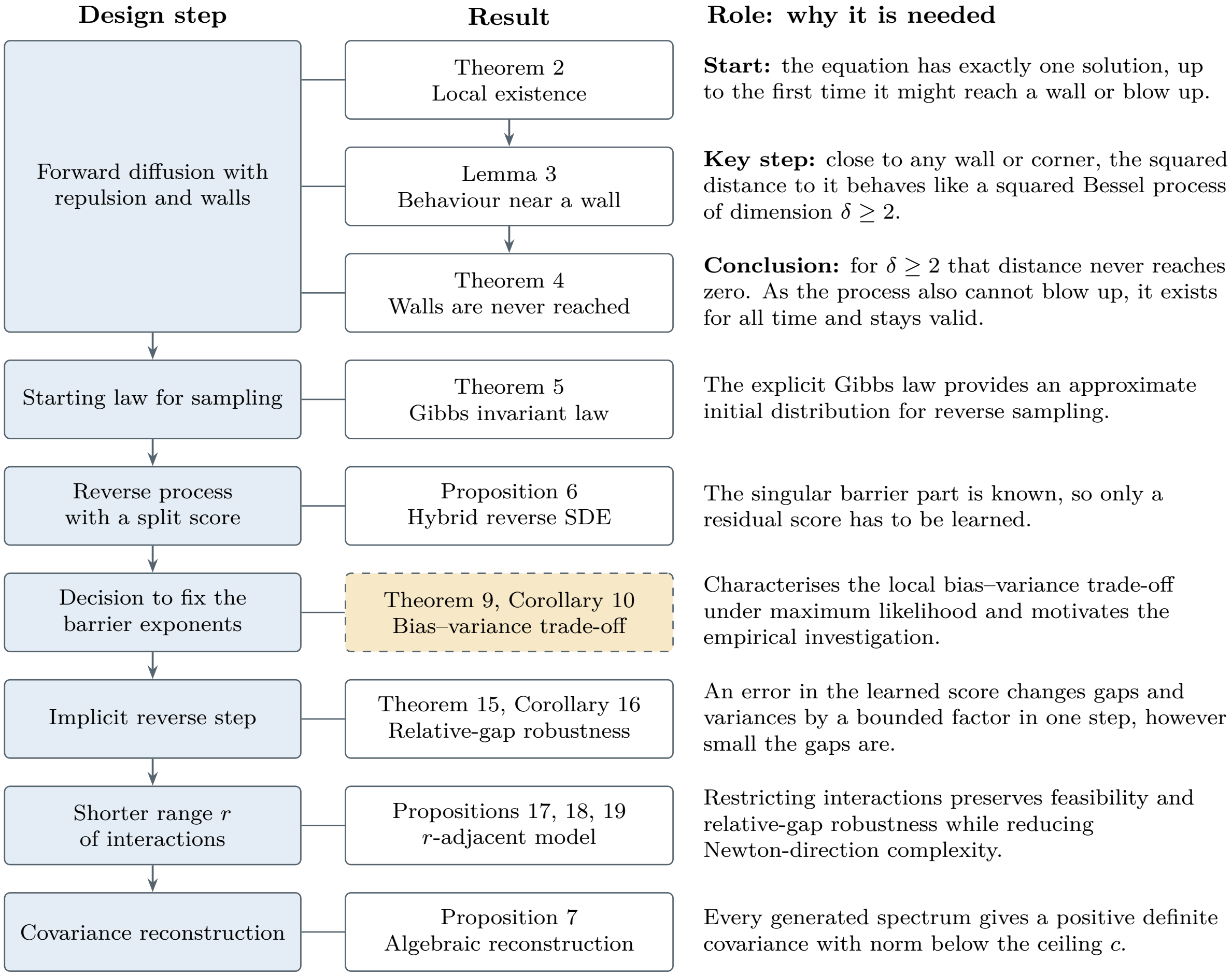
\begin{figure}[t]
\centering
\begin{tikzpicture}[
  font=\footnotesize,
  des/.style={draw=ovline,fill=ovblue,rounded corners=2pt,line width=0.5pt,align=center,inner sep=4pt,text width=3.5cm,minimum height=1.0cm},
  res/.style={draw=ovline,fill=white,rounded corners=2pt,line width=0.5pt,align=center,inner sep=4pt,text width=3.9cm,minimum height=1.0cm},
  why/.style={align=flush left,inner sep=2pt,text width=6.7cm},
  hd/.style={font=\small\bfseries},
  arr/.style={-{Stealth[length=5pt]},draw=ovline,line width=0.7pt},
  lnk/.style={draw=ovline,line width=0.5pt}]
\definecolor{ovline}{HTML}{56646F}
\definecolor{ovblue}{HTML}{E4EDF5}
\definecolor{ovsand}{HTML}{F7E9C8}
\def\ovstep{1.36}
\newcommand{\ovrow}[5]{
  \node[des] (d#1) at (0,-#1*\ovstep) {#2};
  \node[res,#5] (r#1) at (4.55,-#1*\ovstep) {#3};
  \node[why,anchor=west] (w#1) at (6.95,-#1*\ovstep) {#4};
  \draw[lnk] (d#1)--(r#1);}
\node[hd] at (0,-0.55) {Design step};
\node[hd] at (4.55,-0.55) {Result};
\node[hd,anchor=west] at (6.95,-0.55) {Role: why it is needed};
\node[des,minimum height=3.72cm] (d1) at (0,-2*\ovstep) {Forward diffusion with repulsion and walls};
\node[res] (ra) at (4.55,-1*\ovstep) {Theorem~\ref{thm:local}\\Local existence};
\node[res] (rb) at (4.55,-2*\ovstep) {Lemma~\ref{lem:cluster}\\Behaviour near a wall};
\node[res] (rc) at (4.55,-3*\ovstep) {Theorem~\ref{thm:nonhit}\\Walls are never reached};
\node[why,anchor=west] at (6.95,-1*\ovstep) {\textbf{Start:} the equation has exactly one solution, up to the first time it might reach a wall or blow up.};
\node[why,anchor=west] at (6.95,-2*\ovstep) {\textbf{Key step:} close to any wall or corner, the squared distance to it behaves like a squared Bessel process of dimension $\delta\ge2$.};
\node[why,anchor=west] at (6.95,-3*\ovstep) {\textbf{Conclusion:} for $\delta\ge2$ that distance never reaches zero. As the process also cannot blow up, it exists for all time and stays valid.};
\draw[lnk] (d1.east|-ra)--(ra);
\draw[lnk] (d1.east|-rb)--(rb);
\draw[lnk] (d1.east|-rc)--(rc);
\draw[arr] (ra)--(rb);
\draw[arr] (rb)--(rc);
\ovrow{4}{Starting law for sampling}{Theorem~\ref{thm:gibbs}\\Gibbs invariant law}{The explicit Gibbs law provides an approximate initial distribution for reverse sampling.}{}
\ovrow{5}{Reverse process with a split score}{Proposition~\ref{prop:reverse}\\Hybrid reverse SDE}{The singular barrier part is known, so only a residual score has to be learned.}{}
\ovrow{6}{Decision to fix the barrier exponents}{Theorem~\ref{thm:crossover}, Corollary~\ref{cor:cross}\\Bias--variance trade-off}{Characterises the local bias--variance trade-off under maximum likelihood and motivates the empirical investigation.}{dashed,fill=ovsand}
\ovrow{7}{Implicit reverse step}{Theorem~\ref{thm:robust}, Corollary~\ref{cor:cov}\\Relative-gap robustness}{An error in the learned score changes gaps and variances by a bounded factor in one step, however small the gaps are.}{}
\ovrow{8}{Shorter range $r$\\of interactions}{Propositions~\ref{prop:range}, \ref{prop:allsep}, \ref{prop:banded}\\$r$-adjacent model}{Restricting interactions preserves feasibility and relative-gap robustness while reducing Newton-direction complexity.}{}
\ovrow{9}{Covariance reconstruction}{Proposition~\ref{prop:spd}\\Algebraic reconstruction}{Every generated spectrum gives a positive definite covariance with norm below the ceiling $c$.}{}
\foreach \i/\j in {1/4,4/5,5/6,6/7,7/8,8/9} \draw[arr] (d\i)--(d\j);
\end{tikzpicture}
\caption{Role of the theoretical results in the design of the generative model. Each step of the design (left) rests on results (middle) that answer a specific need (right). For the forward diffusion, Theorem~\ref{thm:local}, Lemma~\ref{lem:cluster} and Theorem~\ref{thm:nonhit} build on each other. The dashed box is guidance rather than a guarantee for the sampler.}
\label{fig:design}
\end{figure}

Figure~\ref{fig:design} shows which step of the model design each result supports, and why it is needed.

Throughout, $z(0)\in\Ccap$ is deterministic; conditioning on $z(0)$ extends the results to any initial law on $\Ccap$.
Complete proofs, including every It\^o expansion used in the cluster argument, are given in Appendices~\ref{app:wellposed}--\ref{app:spd} and~\ref{app:range}.

\begin{theorem}[Local existence and uniqueness]
\label{thm:local}
For every $z(0)\in\Ccap$ there exists a unique strong solution of~\eqref{eq:dlam}--\eqref{eq:dc} up to its maximal lifetime $\tau$, the limit of the first exit times from the sets $\{\|z\|<m,\ \min_\ell X_\ell(z)>1/m\}$.
\end{theorem}

The drift is $C^\infty$ on every compact $K\Subset\Ccap$ and the diffusion is constant, so the claim is standard.
Global existence is the content of the next two results.

The main difficulty is not an isolated face but a corner at which several gaps vanish together.
Isolated-face Lyapunov functions do not automatically control mixed terms such as $1/[(c-\lambda_1)(\lambda_1-\lambda_2)]$.
The argument therefore analyses a candidate collision cluster jointly.

\begin{lemma}[Bessel reduction on a boundary stratum]
\label{lem:cluster}
Let $S$ be a candidate boundary stratum, that is, a set of simultaneously vanishing gaps, and let $S=C_1\sqcup\dots\sqcup C_r$ be its decomposition into connected clusters in the chain $c\,|\,\lambda_1\,|\,\cdots\,|\,\lambda_k\,|\,\eta_0$. Localise near a point of this stratum so that every gap outside $S$ is bounded away from zero.
After the linear whitening $y=A^{-1/2}z$ and orthogonal projection $U=P_S(y-y_S)$ onto the normal space of the whole stratum, with $y_S$ any point of the stratum, set $R=\|U\|^2/2$.
Up to a locally bounded drift perturbation,

\begin{equation}
dR=\delta_S\,dt+2\sqrt{R}\,dB,
\qquad
\delta_S=d_S+M_S=\sum_{a=1}^{r}\bigl(d_{C_a}+M_{C_a}\bigr),
\label{eq:besq}
\end{equation}

where $d_S$ is the codimension of the stratum in whitened coordinates and $M_S$ the number of singular linear gap factors vanishing on it.
\end{lemma}

The decomposition in~\eqref{eq:besq} is what makes simultaneous collisions of \emph{disconnected} clusters---say $\lambda_1=\lambda_2$ and $\lambda_3=\lambda_4$ at the same instant---fall out of the same argument rather than needing a separate one. The normal spaces of distinct clusters are orthogonal, so $d_S=\sum_a d_{C_a}$; and the vanishing part of $h$ factorises as $\prod_a h_{C_a}(U_{C_a})$, each factor homogeneous in its own block, so the joint function is homogeneous of degree $\sum_a M_{C_a}$ and Euler's identity applies unchanged to $U$. Since every single cluster already has $\delta_{C_a}\ge2$, any stratum with $r\ge2$ has $\delta_S\ge4$: multiple simultaneous collisions are strictly harder to reach than single ones.

\begin{theorem}[Non-hitting of the capped Weyl chamber]
\label{thm:nonhit}
The unique strong solution of~\eqref{eq:dlam}--\eqref{eq:dc} is non-explosive and
\[
\Pbb\bigl(z(t)\in\Ccap\text{ for all }t\ge 0\bigr)=1.
\]
In particular the coordinates remain strictly ordered and strictly off the floor and ceiling.
\end{theorem}

\begin{boundaryremark}[Relation to polyhedral non-attainment]
The boundary assertion of Theorem~\ref{thm:nonhit} also follows from \citet[Theorems~3.1 and~4.1]{lepingle2010}. Including $c$ as a state coordinate makes the chamber a fixed polyhedron. After whitening, the logarithmic terms meet the single-face criterion even at the critical exponent (Appendix~\ref{app:cluster}). We give the direct proof through Lemma~\ref{lem:cluster} because it also identifies the effective Bessel dimension of each stratum, including mixed wall collisions and disconnected clusters. The same count applies to the restricted interactions in Section~\ref{sec:range}.
\end{boundaryremark}

The dimension count is the structural content of the proof and is recorded in Table~\ref{tab:dim}.
A squared Bessel process of dimension $\delta\ge 2$, started positive, does not hit zero \citep{revuz1999}.
Girsanov removes a bounded remainder drift on a localised, stopped neighbourhood. At a finite lifetime the path would have a limit on the boundary, so this covers every possible approach to a wall (Appendix~\ref{app:range}). Finite-time explosion is excluded by a Lyapunov function valid \emph{uniformly up to the boundary}, so that no inverse-minimum-gap constant enters: centring at the vertex $z_\circ=(\eta_0,\dots,\eta_0)$ and putting $V(z)=1+\|A^{-1/2}(z-z_\circ)\|^{2}$, every barrier factor is a linear form in $z-z_\circ$, so $h$ is homogeneous of degree $p$ there and Euler's identity gives $(z-z_\circ)^\top\nabla\log h=p$, whence

\begin{equation}
\mathcal{L}V=2(k+1)+2p-2(z-z_\circ)^\top\nabla U_{\mathrm{conf}}(z)\le C-c_2V
\label{eq:LV}
\end{equation}

with constants independent of the distance to $\partial\Ccap$ (Appendix~\ref{app:explosion}).

\begin{xtable}
\centering
\caption{Effective Bessel dimension of a connected collision cluster. Equality $\delta_C=2$ holds only on simple faces. A cluster that contains both walls must contain every eigenvalue, which is the last row; a stratum made of several disjoint clusters has $\delta_S=\sum_a\delta_{C_a}\ge4$ by Lemma~\ref{lem:cluster}.}
\label{tab:dim}

\setlength{\tabcolsep}{3pt}
\begin{tabular}{@{}lccc@{}}
\toprule
Cluster & $d_C$ & $M_C$ & $\delta_C$ \\
\midrule
interior $m\ge 2$ eigenvalues
  & $m-1$ & $\binom{m}{2}$ & $\tfrac{(m-1)(m+2)}{2}\ge 2$ \\
ceiling $+\,m\ge 1$ eigenvalues
  & $m$ & $\binom{m}{2}+1$ & $\tfrac{m(m+1)}{2}+1\ge 2$ \\
floor $+\,m\ge 1$ eigenvalues
  & $m$ & $\binom{m}{2}+1$ & $\tfrac{m(m+1)}{2}+1\ge 2$ \\
both walls $+$ all $k$
  & $k+1$ & $\binom{k}{2}+2$ & $\tfrac{k(k+1)}{2}+3\ge 4$ \\
\bottomrule
\end{tabular}
\end{xtable}

\begin{theorem}[Gibbs invariant law]
\label{thm:gibbs}
The Langevin dynamics admits the invariant probability
\begin{equation}
\pi(d\lambda\,dc)=Z^{-1}e^{-H(\lambda,c)}\,d\lambda\,dc
\quad\text{on }\Ccap,
\label{eq:pi}
\end{equation}
where $Z<\infty$.
Equivalently,
\begin{align*}
\pi(\lambda,c)
&\propto
\Biggl(\prod_{i<j}(\lambda_i-\lambda_j)\Biggr)
(c-\lambda_1)(\lambda_k-\eta_0)\\
&\qquad\times
\exp\Biggl(
-\frac{\beta}{2\alpha}\sum_i\lambda_i^2
-\frac{\kappa}{\sigma_c^2}(c-c^\star)^2
\Biggr).
\end{align*}
The diffusion is uniformly elliptic on the connected open chamber $\Ccap$.
Non-explosion follows from the bound~\eqref{eq:LV}, which is uniform up to $\partial\Ccap$; non-hitting of the walls is Theorem~\ref{thm:nonhit}.
Uniqueness and Harris recurrence then follow from ellipticity, irreducibility and the existence of $\pi$ (Appendix~\ref{app:gibbs}).

\end{theorem}

\begin{suppthm}[Quantitative convergence to equilibrium]\label{thm:mix}
Let $m=\min\{\beta,\kappa\}$ and write $W_{2,A^{-1}}$ for the Wasserstein distance with squared cost $(x-y)^\top A^{-1}(x-y)$. For any initial law $\mu_0$ on $\Ccap$ with finite second moment, including an empirical law, the forward law $\mu_T$ satisfies, for $T>0$,
\[
\begin{aligned}
W_{2,A^{-1}}(\mu_T,\pi)&\le e^{-mT}W_{2,A^{-1}}(\mu_0,\pi),\\
\KL(\mu_T\Vert\pi)&\le \frac{m}{2(e^{2mT}-1)}W_{2,A^{-1}}^2(\mu_0,\pi).
\end{aligned}
\]
The bounds hold for each $r$-adjacent process of Section~\ref{sec:range} with its own invariant law $\pi_r$. The rate is independent of dimension and range, although the initial distance can depend on both.
\end{suppthm}
Appendix~\ref{app:transport} proves both estimates by first bounding the distance between two implicit chains on the same time grid.

Write $\Ubar(z)=-\sum_{i<j}\log(\lambda_i-\lambda_j)-\log(c-\lambda_1)-\log(\lambda_k-\eta_0)$ for the singular part of $H$, and let $p_t$ be the law of $z(t)$ for a data law $p_0$ supported on $\Ccap$.
Near a gap $x$, $\partial_x\Ubar=-1/x$ while at stationarity $\nabla\log p_t$ is of order $+1/x$, because $\pi$ vanishes linearly at the wall.
The combination $\nabla\log p_t-\nabla\Ubar$ therefore doubles the singularity.
The residual that is smooth at stationarity is
\[
s^\star(z,t)=\nabla\log p_t(z)+\nabla\Ubar(z)=\nabla\log p_t(z)-\nabla\log h(z).
\]
When $p_t=\pi$ this residual equals $-\nabla U_{\mathrm{conf}}$, which is linear.

\begin{proposition}[Hybrid reverse SDE]
\label{prop:reverse}
Let $T>0$ and let $p_0$ be any probability on $\Ccap$, including an empirical law. Then $p_t$ is smooth and strictly positive on $\Ccap$ for $t>0$. If $s_\theta(\cdot,t)=s^\star(\cdot,t)$ for $0<t\le T$, the time reversal of the forward process on $[0,T]$ is the unique-in-law continuous $\Ccap$-valued solution of
\begin{equation}
dz=\bigl\{-f(z)+2A\bigl[-\nabla\Ubar(z)+s_\theta(z,t)\bigr]\bigr\}dt+\sqrt{2A}\,d\bar W
\label{eq:reverse}
\end{equation}
as a reverse-time SDE from $T$ to $0$, where $dt$ is a positive step of reverse time, with terminal law $p_T$ and time-$t$ marginals $p_t$.
If $\|s_\theta(\cdot,t)-s^\star(\cdot,t)\|_{L^2(p_t)}$ is small uniformly in $t$ and the sampler starts from a law $\nu$ with small $\KL(p_T\Vert\nu)$, the path measure of~\eqref{eq:reverse} is close to the true reverse in relative entropy away from $t=0$, under the conditions on $s_\theta$ stated in Appendix~\ref{app:reverse}.
\end{proposition}

The drift is that of Anderson's time-reversal formula \citep{anderson1982}, but the usual conditions for it include a finite Fisher information.
At $\delta_C=2$ that quantity diverges logarithmically at the walls, already for $p_t=\pi$.
The proof in Appendix~\ref{app:reverse} uses the reversibility of the forward process instead and needs no such hypothesis, so it covers the unit exponents used here.
\begin{proposition}[Reconstructed covariance is SPD]
\label{prop:spd}
Let $z=(\lambda,c)\in\Ccap$ and let $V_k\in\R^{d\times k}$ have orthonormal columns.
Then
\begin{equation}
\Sigma_{\mathrm{gen}}
=V_k\,\diag(\lambda_1,\ldots,\lambda_k)\,V_k^\top
+\eta_0\bigl(I-V_kV_k^\top\bigr)
\label{eq:recon}
\end{equation}
satisfies $\Sigma_{\mathrm{gen}}\succ 0$, $\lambda_{\min}(\Sigma_{\mathrm{gen}})\ge\eta_0$ (equality iff $k<d$), and $\|\Sigma_{\mathrm{gen}}\|_2=\lambda_1<c$.
Given $V_k$, the factored action $\Sigma_{\mathrm{gen}}x=\eta_0x+V_k[(\diag(\lambda)-\eta_0 I_k)V_k^\top x]$ costs $O(dk)$.
Materialising the dense matrix $\Sigma_{\mathrm{gen}}$ costs $O(d^2k)$.
\end{proposition}
\subsection{When does the barrier prior help?}
\label{sec:prior}

The barrier does more than keep the process inside $\Ccap$: it \emph{fixes} the exponents with which
the invariant density vanishes at each wall, instead of leaving them to be estimated. That is a
structural prior, and like any prior it buys variance at the price of bias. This subsection makes the
trade precise and suggests a sample-size scale for its reversal. The statement is about maximum
likelihood in the exponential family that contains $\pi$; Remark~\ref{rem:sm} states how it relates to the
training used here.

Write $z=(\lambda,c)$ and collect the log-barrier statistics

\begin{equation}
L(z)=\Bigl(\bigl(\log(\lambda_i-\lambda_j)\bigr)_{i<j},\ \log(c-\lambda_1),\ \log(\lambda_k-\eta_0)\Bigr)\in\R^{p},
\qquad p=\frac{k(k-1)}{2}+2,
\label{eq:Lstat}
\end{equation}

one for each singular factor of $h$. Let $T:\Ccap\to\R^{d}$ be smooth statistics spanning the confining part of the
potential. These include the quadratic confinement terms and so are unbounded on
$\Ccap$; what is required below is only that $\theta^{*}$ lie in the interior of the
natural parameter space, which gives $T$ exponential moments under $p_{\theta^{*}}$.
Consider

\begin{equation}
p_\theta(z)=\exp\bigl(\langle\gamma,L(z)\rangle+\langle\beta,T(z)\rangle-A(\gamma,\beta)\bigr),
\qquad \theta=(\gamma,\beta)\in\R^{p}\times\R^{d}.
\label{eq:family}
\end{equation}

By Theorem~\ref{thm:gibbs}, $\pi$ is the member of~\eqref{eq:family} whose $\gamma$ equals the barrier
weights (all one, in~\eqref{eq:H}) and whose $T$ are the quadratic confinement statistics. Imposing the
barrier is therefore exactly the restriction $\gamma=\gamma^{0}$.

\begin{assumption}\label{ass:main}
(i) $\Theta$ is an open convex subset of $\{\theta:A(\theta)<\infty\}$, the true parameter $\theta^{*}=(\gamma^{*},\beta^{*})$
lies in its interior, and the Fisher information $I=I(\theta^{*})=\nabla^{2}A(\theta^{*})$ is positive
definite. (ii) $Z_{1},\dots,Z_{N}$ are i.i.d.\ $p_{\theta^{*}}$. (iii) The barrier exponents satisfy
$\gamma^{0}_{N}=\gamma^{*}+h/\sqrt{N}$ for a fixed $h\in\R^{p}$.
(iv) The families $\{N\,\mathrm{KL}(p_{\theta^{*}}\|p_{\hat\theta_{A}})\}_N$ and
$\{N\,\mathrm{KL}(p_{\theta^{*}}\|p_{\hat\theta_{S}})\}_N$ are uniformly integrable.
\end{assumption}

Part~(iv) is what licenses passing from the distributional limits in
Theorem~\ref{thm:crossover} to the comparison of expected risks; convergence in
distribution alone does not give convergence of expectations. It holds, for instance,
when the estimators are restricted to a compact neighbourhood of $\theta^{*}$ on which
$A$ is $C^{3}$, which is the regime the asymptotics describe in any case.

Let $\hat\theta_{A}$ maximise the likelihood over $\Theta$---the \emph{agnostic} estimator, which estimates the boundary exponents from data---and let
$\hat\theta_{S}$ maximise it over the slice $\{\gamma=\gamma^{0}_{N}\}$, the \emph{structured} estimator,
which fixes them. If a maximiser does not exist, use a fixed admissible fallback on the corresponding parameter set, subject to (iv). Write
\begin{equation}
G=I_{\gamma\gamma}-I_{\gamma\beta}I_{\beta\beta}^{-1}I_{\beta\gamma}
\label{eq:schur}
\end{equation}
for the effective information about the exponents once the smooth part has adjusted.

\begin{theorem}[Bias--variance crossover for the barrier prior]
\label{thm:crossover}
Under Assumption~\ref{ass:main},

\begin{equation}
N\,\mathrm{KL}\bigl(p_{\theta^{*}}\,\|\,p_{\hat\theta_{A}}\bigr)\xrightarrow{\;d\;}\tfrac12\chi^{2}_{p+d},
\qquad
N\,\mathrm{KL}\bigl(p_{\theta^{*}}\,\|\,p_{\hat\theta_{S}}\bigr)\xrightarrow{\;d\;}\tfrac12\bigl(\chi^{2}_{d}+h^{\top}Gh\bigr),
\label{eq:limits}
\end{equation}

so the limiting risks are $\tfrac12(p+d)$ and $\tfrac12(d+h^{\top}Gh)$. The structured estimator has strictly lower limiting scaled risk if and only if $h^{\top}Gh<p$.
\end{theorem}
\begin{proof}
\emph{Step 1 (KL is the Bregman divergence of $A$).} For $\theta$ near $\theta^{*}$, smoothness of $A$ on
the open set $\Theta$ gives
\begin{equation}
\mathrm{KL}(p_{\theta^{*}}\|p_{\theta})=A(\theta)-A(\theta^{*})-\langle\theta-\theta^{*},\nabla A(\theta^{*})\rangle
=\tfrac12(\theta-\theta^{*})^{\top}I(\theta-\theta^{*})+O(\|\theta-\theta^{*}\|^{3}).
\label{eq:bregman}
\end{equation}

\emph{Step 2 (agnostic).} By the classical asymptotics of exponential-family maximum likelihood,
$u_{A}:=\sqrt N(\hat\theta_{A}-\theta^{*})\xrightarrow{d}Z\sim\mathcal N(0,I^{-1})$. With
\eqref{eq:bregman}, $N\,\mathrm{KL}=\tfrac12u_{A}^{\top}Iu_{A}+o_{P}(1)\xrightarrow{d}\tfrac12\chi^{2}_{p+d}$.

\emph{Step 3 (structured).} Put $u_{S}=\sqrt N(\hat\theta_{S}-\theta^{*})=(h,v)$ with
$v=\sqrt N(\hat\beta-\beta^{*})$. Local asymptotic normality of~\eqref{eq:family} gives
\[
\ell_{N}\bigl(\theta^{*}+u/\sqrt N\bigr)-\ell_{N}(\theta^{*})=u^{\top}W_{N}-\tfrac12u^{\top}Iu+o_{P}(1),
\qquad W_{N}=\tfrac1{\sqrt N}\sum_{i}\bigl(S(Z_{i})-\E S\bigr)\xrightarrow{d}\mathcal N(0,I),
\]
with $S=(L,T)$. Since $I_{\beta\beta}$ is positive definite, the implicit function theorem applied to the restricted score equation gives a consistent local root with probability tending to one. Strict concavity makes it the maximiser. Expanding this root gives
$v=I_{\beta\beta}^{-1}(W_{N,\beta}-I_{\beta\gamma}h)+o_P(1)$.
Set $m=-I_{\beta\beta}^{-1}I_{\beta\gamma}h$ and $\xi_N=I_{\beta\beta}^{-1}W_{N,\beta}\xrightarrow{d}\mathcal N(0,I_{\beta\beta}^{-1})$. Then
\begin{equation}
u_{S}^{\top}Iu_{S}
=\underbrace{\bigl[h^{\top}I_{\gamma\gamma}h+2h^{\top}I_{\gamma\beta}m+m^{\top}I_{\beta\beta}m\bigr]}_{(a)}
+2\underbrace{\bigl[h^{\top}I_{\gamma\beta}+m^{\top}I_{\beta\beta}\bigr]}_{(b)}\xi_N
+\underbrace{\xi_N^\top I_{\beta\beta}\xi_N}_{(c)}+o_P(1).
\label{eq:expand}
\end{equation}
Since $m^{\top}I_{\beta\beta}=-h^{\top}I_{\gamma\beta}$, term $(b)$ vanishes identically: the bias and the
fluctuation do not interact. The same substitution reduces $(a)$ to
$h^{\top}(I_{\gamma\gamma}-I_{\gamma\beta}I_{\beta\beta}^{-1}I_{\beta\gamma})h=h^{\top}Gh$, and
$(c)\xrightarrow{d}\chi^2_d$ by continuous mapping. Combining with~\eqref{eq:bregman}
gives the second limit in~\eqref{eq:limits}; uniform integrability in Assumption~\ref{ass:main}(iv) gives the expected-risk comparison.
\end{proof}
\begin{corollary}[Local risk comparison]
\label{cor:cross}
Let $\mathcal R_S,\mathcal R_A$ denote the unscaled expected KL losses in Theorem~\ref{thm:crossover}. Under Assumption~\ref{ass:main}, for fixed dimension and $\Delta_N=\gamma_N^0-\gamma^*=h/\sqrt N$,
\begin{equation}
N(\mathcal R_S-\mathcal R_A)\longrightarrow\tfrac12(h^\top Gh-p).
\label{eq:Nstar}
\end{equation}
Equivalently,
\begin{equation}
\mathcal R_S-\mathcal R_A
=\tfrac12\Bigl(\Delta_N^\top G\Delta_N-\frac pN\Bigr)+o(N^{-1}).
\label{eq:diff}
\end{equation}
\end{corollary}

Subtracting the two expected-risk limits proves~\eqref{eq:Nstar}. For fixed $h$ the leading sign does not change with $N$, and $h^\top Gh=p$ gives a tie only at leading order. For a small \emph{fixed} discrepancy $\Delta\ne0$, balancing the two terms in~\eqref{eq:diff} suggests the scale
$N^*\approx p/(\Delta^\top G\Delta)$. The local result does not establish a finite-sample crossing or its uniqueness.

Writing $a_k=\Delta^\top G_k\Delta/p$ for the effective discrepancy per exponent gives two heuristic predictions. Extrapolating across dimensions requires uniform control of the remainders. Similar coordinatewise discrepancies alone do not control $a_k$.
\begin{enumerate}
\item[(P1)] \emph{Magnitude.} At fixed $N$, if $a_k$ is constant across dimensions, the leading risk difference $p(a_k-1/N)/2$ scales with $p=k(k-1)/2+2$.
\item[(P2)] \emph{Location.} The suggested scale $1/a_k$ stays fixed if $a_k$ does. It grows proportionally to $p$ if the total discrepancy $\Delta^\top G_k\Delta$ stays fixed.
\end{enumerate}

Section~\ref{sec:testing} compares (P1) with real spectra. Our data do not resolve (P2).

\begin{remark}[Numerical check]
\label{rem:numeric}
In the one-dimensional instance $p_{\theta}(x)\propto x^{\gamma}e^{-\beta_{1}x-\beta_{2}x^{2}/2}$ we take $(\gamma,\beta_1,\beta_2)=(1,1,0.5)$. With $\gamma>-0.9$, $\beta_2>10^{-6}$ and $15{,}999$ quadrature nodes on $[10^{-7},40]$, we obtain
$G=0.0361$, so Theorem~\ref{thm:crossover} gives equal leading risks at $h=\sqrt{p/G}=5.27$. Over $3000$ replicates at $N=8000$ (seed 7) the measured values of $N\,\mathrm{KL}$ are $1.487$ (agnostic, predicted $1.500$),
$0.988$ at $h=1$ (predicted $1.018$), $1.457$ at $h=5.27$ (predicted $1.501$) and $2.091$ at $h=8$
(predicted $2.154$).
\end{remark}

\begin{remark}[Scope]
\label{rem:sm}
Theorem~\ref{thm:crossover} concerns maximum likelihood, whereas the sampler is trained by one-step regression on the score (Section~\ref{sec:training}).
We expect the same trade-off, a variance that grows with the number of free exponents against a bias quadratic in their misspecification, but with different constants.
We do not prove this, and we use Theorem~\ref{thm:crossover} as a guide to when the prior should help, not as a statement about the sampler.
\end{remark}

\begin{remark}[What is not claimed]
\label{rem:notclaimed}
With exact scores and unbounded capacity the two parameterisations are equivalent. In $u=\log x$ the score
of $x^{\gamma}e^{-V}$ is $(\gamma+1)-e^{u}V'(e^{u})$, which is bounded and smooth at the wall, so log-gap
coordinates are not analytically deficient and no separation can hold in the limit. Any advantage of the
barrier is finite-sample, which is what Theorem~\ref{thm:crossover} quantifies.

A second and stronger caveat concerns what fixing the barrier costs. It is tempting to read
Theorem~\ref{thm:crossover} as saying that a fixed exponent \emph{necessarily} biases the generative
model whenever the data have different boundary behaviour. That does not follow. The sampler does not draw
from the Gibbs law $p_{\theta}$; it integrates a time-dependent reverse SDE, and a time-dependent score that
is exact for the true forward interpolation reproduces the data law exactly, whatever its boundary
exponents, with the fixed barrier still in the drift---the learned residual simply absorbs the difference.
The misspecification in Theorem~\ref{thm:crossover} is therefore a property of the \emph{restricted
parametric family} it analyses, and transfers to the sampler only to the extent that the learned residual is
capacity- or sample-limited near the walls, which is exactly the finite-sample regime the theorem describes.
We state the theorem as a model of that regime, not as a proof that the generative model inherits the bias.
\end{remark}
\section{METHOD}
\label{sec:method}

\subsection{What is generated}

T-DBM samples $z=(\lambda,c)\in\Ccap$.
Eigenvectors are not sampled.
Given a prescribed frame $V_k$---a truncated DCT dictionary, a PCA dictionary estimated from training patches, or any other orthonormal $k$-frame---equation~\eqref{eq:recon} reconstructs an SPD matrix whose top spectrum is the sampled $\lambda$.
This is conditional spectral synthesis.

\subsection{Training the residual score}
\label{sec:training}

The forward process~\eqref{eq:dlam}--\eqref{eq:dc} has a singular Coulomb drift, so the transition $p_{t\mid 0}$ is not Gaussian and a denoising score-matching target $\nabla\log p_{t\mid 0}$ is not available in closed form.
We therefore do not write a DSM loss against that unavailable target.
Two constructions are distinguished.

\paragraph{T-DBM reversal.}
The forward process is T-DBM and the reverse drift is~\eqref{eq:reverse}.
Chamber-coordinate implicit score matching of the full score is unavailable: at stationarity the density vanishes linearly at each wall while the score diverges, so the surface term in Hyv\"arinen's identity \citep{hyvarinen2005} does not vanish and a cutoff $\min X>\varepsilon$ only moves the surface.
We therefore learn the residual by \emph{one-step regression along the simulated forward chain}.
Write $\Uconf$ for the quadratic part of $H$. For consecutive states $(z_{i-1},z_i)$ of the simulated forward chain with step $\Delta_i$, we regress
\begin{equation}
Y_i=\tfrac12\Bigl[\tfrac{1}{\Delta_i}A^{-1}(z_{i-1}-z_i)+\nabla U_{\mathrm{bar}}(z_{i-1})-\nabla U_{\mathrm{conf}}(z_i)\Bigr]
\label{eq:target}
\end{equation}
on $(z_i,t_i)$. By construction, $x+hA(\nabla\Uconf(x)+2\E[Y_i\mid x])=\E[X+hA\nabla\Ubar(X)\mid x]$ for $X=z_{i-1}$, $x=z_i$ and $h=\Delta_i$. Computing $Y_i$ requires neither the transition density nor a divergence term.
The model is the sum of a regressed linear field, a bounded analytic term that cancels the barrier at distances much larger than the noise scale, and a neural network.

The target~\eqref{eq:target} has three properties worth noting.
\emph{Bias.} Write $F(x)=x+hA\nabla H(x)$. By~\eqref{eq:prox}, $F(x)=X+\sqrt{2hA}\,\xi$. Let $q$ be the density of this Gaussian convolution. Differentiating it gives $\E[X\mid x]=F(x)+2hA\nabla\log q(F(x))$, hence
\[
\E[Y_i\mid x]=\nabla\log q(F(x))+\tfrac12\bigl(\nabla\Ubar(x)+\E[\nabla\Ubar(X)\mid x]\bigr).
\]
The discrete output density is $q(F(x))\det DF(x)$. For an exact incoming marginal at positive time, the interior regularity and integrability assumptions in Appendix~\ref{app:repro} give $\E[Y_i\mid x]=s^\star(x,t_i)+O(h)$. This local estimate gives no uniform control near walls or for an empirical initial law.
\emph{Variance.} Substituting the forward equation~\eqref{eq:prox} gives the exact decomposition
\[
Y_i=\underbrace{-A^{-1/2}\xi_i/\sqrt{2\Delta_i}}_{N_i}
+\underbrace{\tfrac12\bigl(\nabla\Ubar(z_{i-1})+\nabla\Ubar(z_i)\bigr)}_{B_i}.
\]
The unconditional covariance of $N_i$ is $A^{-1}/(2\Delta_i)$. When second moments exist, $\mathrm{Cov}(Y_i)$ is the sum of both component covariances and the two cross-covariances, since $B_i$ also depends on $\xi_i$. The noise covariance alone does not give the conditional variance at fixed $z_i$. An exactly Gibbs-distributed input gives infinite conditional second moment (Appendix~\ref{app:repro}), whereas an implicit forward step regularises the incoming gaps for the next target.

\begin{suppprop}[Inverse-gap moments]\label{prop:invgap}
Suppose the input lies in $\Ccap$ almost surely and has finite moments of every positive order. For each fixed $\Delta_i>0$, the exact forward output $z_i$ has the same moment property and $\E[\ell_j(z_i)^{-p}]<\infty$ for every retained gap $\ell_j$ and every $p>0$. This holds for every interaction range.
\end{suppprop}
The first target still involves the original data. If their density is bounded below by a positive constant near an isolated face, even its conditional absolute first moment can diverge. A finite strictly interior pool has finite moments at the first step. Exact ties or equality with a wall must be excluded before evaluating the target (Appendix~\ref{app:repro}).
\emph{Down-weighting.} We therefore weight each sample by a soft clip on the \emph{target magnitude} rather than on the distance to the wall,
\[
w_i=\Bigl(1+\bigl[\sigma_{t}^{2}\|Y_i\|^{2}/(c_w^{2}(k{+}1))-1\bigr]_{+}\Bigr)^{-1},
\qquad c_w=30,
\]
so that $w_i=1$ unless $\|Y_i\|>c_w\sqrt{k+1}/\sigma_t$, beyond which $w_i$ decays like $\|Y_i\|^{-2}$. At fixed $t>0$ the threshold is constant while the innovation scale grows as $\Delta_i^{-1/2}$, so finer grids can down-weight even typical targets. Appendix~\ref{app:repro} lists the constants. Because $w_i$ depends on $Y_i$, the fit targets $\E[w_iY_i\mid z_i]/\E[w_i\mid z_i]$, and at a fixed threshold this second bias need not vanish as $\Delta_i\to0$.

\begin{suppcor}[Integrability of the weighted objective]\label{cor:weight}
At fixed $t>0$ with $0<\sigma_t<\infty$, put $C_t=c_w\sqrt{k+1}/\sigma_t$. For any almost surely finite target, $w_i\|Y_i\|^2\le C_t^2$ and $\|w_iY_i\|\le C_t$. Thus the conditional weighted squared loss is finite for every finite prediction, even when the raw target has no first moment.
\end{suppcor}
Indeed $w_i=\min(1,C_t^2/\|Y_i\|^2)$, with weight one at zero. The two bounds follow by splitting at $C_t$, and $w_i\|Y_i-a\|^2\le 2C_t^2+2\|a\|^2$. The conditional mean weight is positive almost surely.

\begin{suppprop}[Optimal prediction on the discrete grid]\label{prop:discreteKL}
Start~\eqref{eq:prox} from a finite interior pool. Use exact solves, positive steps and the same barrier and mobility in both directions. Fix $i\ge2$ and let $P_i^x$ be the conditional law of $z_{i-1}$ given $z_i=x$. Let $Q_i^{s,x}$ be the noisy reverse law~\eqref{eq:revstep} from $x$ with predictor $s$. For $m_i(x)=\E[Y_i\mid z_i=x]$ and any square-integrable predictor under the forward marginal, almost everywhere,
\[
 \KL(P_i^x\Vert Q_i^{s,x})=\KL(P_i^x\Vert Q_i^{m_i,x})
 +\Delta_i\|A^{1/2}(s(x)-m_i(x))\|^2 .
\]
\end{suppprop}
Thus the unweighted conditional mean minimises the discrete reverse divergence within this family. The first term can remain positive. Substituting the weighted mean in the second term gives the excess cost of down-weighting whenever that mean is square-integrable. The proof in Appendix~\ref{app:repro} stops at level one, before the deterministic reconstruction.

\begin{remark}[A residual implicit-score alternative]
\label{rem:rism}
One-step regression is not the only route. Writing $p_t=h\,\rho_t$ and matching only the residual $s_\theta\approx\nabla\log\rho_t$ gives an implicit objective
\begin{equation}
\mathcal{L}(\theta)=\E\bigl[\|s_\theta\|^{2}+2\operatorname{div}s_\theta+2\,s_\theta^{\top}\nabla\log h\bigr],
\label{eq:rism}
\end{equation}
in which the surface term in Hyv\"arinen's identity is carried by $h$ rather than by $s_\theta$, so it vanishes when $\rho_t$ and $s_\theta$ are bounded near the walls, assuming integrability of the terms and vanishing flux at infinity. This avoids the discretisation bias above and needs no weighting, at the cost of a divergence term and of an estimator whose variance we have not characterised. We did not implement it and make no claim about its relative accuracy; it is the most natural competitor to~\eqref{eq:target}, and we leave the comparison to future work.
\end{remark}

\paragraph{Log-gap VP-SDE.}
Map $z$ to $u_\ell=\log X_\ell\in\R^{k+1}$ and run a VP-SDE with denoising score matching.
This is an unconstrained competitor, not Anderson reversal of T-DBM.

\subsection{Discrete scheme}
\label{sec:discrete}

Theorem~\ref{thm:nonhit} is a continuous-time statement, and Euler--Maruyama on a $1/x$ drift overshoots: after a projection to distance $\varepsilon$ from a wall the next barrier increment is of order $\alpha\Delta t/\varepsilon$.
We therefore do not simulate the explicit scheme.
Since $H$ is convex on $\Ccap$, we replace it by the implicit step
\begin{equation}
z^{+}=\arg\min_{z\in\mathcal C_k^{\mathrm{cap}}}\ \frac{1}{2\Delta t}\bigl\|z-z_n-\sqrt{2A\Delta t}\,\xi\bigr\|_{A^{-1}}^2+H(z),\qquad \xi\sim\mathcal N(0,I),
\label{eq:prox}
\end{equation}
solved by a damped Newton method.
The objective is strictly convex and diverges at every face of $\partial\Ccap$, so the minimiser is unique and strictly feasible, no projection is required, and the discrete chain inherits the non-attainability of Theorem~\ref{thm:nonhit} by construction rather than by a safeguard.
In the reverse SDE the barrier is treated implicitly and all other terms explicitly.
The explicit scheme with projection is retained only as a baseline, to quantify what the structure-preserving integrator removes; Section~\ref{sec:experiments} reports both.
\subsection{Robustness of the implicit reverse step}
\label{sec:robust}

The structural prior also protects the sampler when the learned residual is inaccurate.
In increasing reverse time, with step size $\Delta t>0$, the semi-implicit update from the current state $z$ is
\begin{equation}
R_{\Delta t}(u):=u+\Delta t\,A\nabla\Ubar(u)
=z+\Delta t\,A\bigl\{\nabla\Uconf(z)+2s_\theta(z,t)\bigr\}+\zeta,
\label{eq:revstep}
\end{equation}
where $\zeta\sim\mathcal N(0,2\Delta t\,A)$, and $\zeta=0$ at the final deterministic step.
For a right-hand side $y$, the solution is the minimiser of $\|u-y\|_{A^{-1}}^{2}/(2\Delta t)+\Ubar(u)$.
This objective is strictly convex and coercive, and it diverges at every finite boundary point.
Every finite network prediction therefore gives a unique interior solution.
This is a property of the exact update, not a guarantee of numerical convergence.

\begin{theorem}[Relative-gap robustness]
\label{thm:robust}
Let $\Ubar=-\sum_j w_j\log \ell_j$ with positive weights $w_j$ on affine factors $\ell_j$ that include every chamber face.
Fix the current state and innovation in~\eqref{eq:revstep}.
For residuals $s$ and $s+e$, let $u$ and $v$ be the corresponding exact outputs, and define $B=\sqrt{\Delta t}\,\|A^{1/2}e\|_2$.
Then
\begin{equation}
\|v-u\|_{A^{-1}}\le 2\sqrt{\Delta t}\,B,
\qquad
\sum_j w_j\log^2\frac{\ell_j(v)}{\ell_j(u)}\le B^2.
\label{eq:robust}
\end{equation}
In particular, each included separation changes by a factor between $\exp(-B/\sqrt{w_j})$ and $\exp(B/\sqrt{w_j})$, independently of the smallest gap.
\end{theorem}

\begin{proof}
Put $\delta=v-u$ and $D=R_{\Delta t}(v)-R_{\Delta t}(u)=2\Delta t\,Ae$.
Since the factors are affine, taking the $A^{-1}$ inner product with $\delta$ and completing the square gives
\[
\bigl\|\delta-D/2\bigr\|_{A^{-1}}^{2}
+\Delta t\sum_j w_j\frac{(\ell_j(v)-\ell_j(u))^2}{\ell_j(v)\,\ell_j(u)}
=\tfrac14\|D\|_{A^{-1}}^{2}.
\]
The first bound follows from the triangle inequality.
For the second, set $t_j=\log(\ell_j(v)/\ell_j(u))$ and use $4\sinh^2(t_j/2)\ge t_j^2$.
\end{proof}

\paragraph{Sharpness.}
For the full and $r$-adjacent T-DBM barriers all retained factors vanish at the chamber vertex. For $M=\Delta t\,A^{1/2}\nabla^2\Ubar(u)A^{1/2}$, scaling $u$ about the chamber vertex scales $M$ by the inverse square of the scaling factor.
Choose a scale at which $Mq=q$ for a unit eigenvector $q$.
Every such $u$ is reachable by a finite choice of the residual in~\eqref{eq:revstep}.
For $e=\tau A^{-1/2}q$, implicit differentiation at $\tau=0$ yields
$v'(0)=2\Delta t\,A^{1/2}(I+M)^{-1}q=\Delta t\,A^{1/2}q$.
Consequently $v'(0)^\top\nabla^2\Ubar(u)\,v'(0)=\Delta t$, so the ratio of the two sides of the squared log bound tends to one.

\begin{corollary}[Covariance robustness]
\label{cor:cov}
For two reconstructions~\eqref{eq:recon} in the same frame and with the same floor,
\[
\sup_{x\ne0}\frac{|x^\top(\Sigma_v-\Sigma_u)x|}{x^\top\Sigma_u x}
=\max_{i\le k}\frac{|\lambda_i(v)-\lambda_i(u)|}{\lambda_i(u)}.
\]
For a single coupled update with unit face weights, this is at most $e^{B}-1$.
\end{corollary}

\begin{proof}
In the common eigenbasis, the quotient before taking the absolute value is a weighted average of signed relative changes, with zero change on the complement.
Equality is attained at a maximising eigenvector.
Since $\lambda_i=\eta_0+\sum_{j=i}^{k}X_j$, the adjacent-gap and floor ratio bounds imply the same multiplicative bounds for each eigenvalue.
\end{proof}

For a feasible approximate solution $\tilde u$ of $R_{\Delta t}(u)=y$, the same identity bounds the norm of the weighted log-gap error by $\|R_{\Delta t}(\tilde u)-y\|_{A^{-1}}/(2\sqrt{\Delta t})$.
A feasibility check alone is therefore insufficient.
These bounds compare one step at a common state and innovation; they do not assert uniform stability of an entire learned trajectory.

\subsection{$r$-adjacent T-DBM}
\label{sec:range}

The structural prior need not use every pairwise interaction.
Adjacent gaps already define all ordering faces, while longer-range interactions affect the distribution inside the chamber.
For $k\ge2$ and $1\le r\le k-1$, define
\begin{gather}
E_r=\{(i,j):1\le i<j\le k,\ j-i\le r\},
\qquad m_r=rk-r(r+1)/2,\nonumber\\
U_r=-\log X_0-\log X_k-\sum_{(i,j)\in E_r}\log(\lambda_i-\lambda_j),
\qquad H_r=U_r+\Uconf.
\label{eq:Hr}
\end{gather}
The $r$-adjacent process is~\eqref{eq:sde} with $H_r$ in place of $H$.
In~\eqref{eq:dlam} the sum is restricted to $0<|j-i|\le r$; \eqref{eq:dc} is unchanged.
The endpoints $r=1$ and $r=k-1$ are the adjacent-only and full-interaction models.
Each range uses its own forward paths, residual field and matching barrier in both integrators.

\begin{proposition}[Boundary protection and Gibbs law]
\label{prop:range}
At unit exponents the $r$-adjacent process has a unique global strong solution from every interior point, almost surely never hits the boundary, and has the reversible probability density
\[
\pi_r(z)\propto X_0X_k\prod_{(i,j)\in E_r}(\lambda_i-\lambda_j)\,e^{-\Uconf(z)}.
\]
The hybrid reverse formula of Proposition~\ref{prop:reverse} applies with the range-specific potential and time marginals.
\end{proposition}

\begin{proof}
Local well-posedness is unchanged.
Homogeneity about the vertex gives~\eqref{eq:LV} with degree $m_r+2$.
At a stratum with active chain gaps $S$, the affine equalities are independent, so $d_S=|S|$.
Every active chain gap contributes a retained factor.
A block of $b$ equal eigenvalues contributes $\sum_{j=1}^{\min(r,b-1)}(b-j)$ pair factors, plus one per incident wall.
Thus $M_{S,r}\ge|S|$, and the normal squared-radius dimension is $\delta_{S,r}=d_S+M_{S,r}\ge2|S|\ge2$.
The affine normal projection is taken relative to a point on the stratum.
The complete finite-lifetime argument in Appendix~\ref{app:range} applies to all ranges, including the full model.

Quadratic confinement makes the density integrable.
The Langevin divergence form gives symmetry on compact killed subdomains; exhaustion using non-attainment gives a conservative symmetric semigroup and hence invariance.
Interior ellipticity gives uniqueness as in Theorem~\ref{thm:gibbs}.
The reversal argument of Appendix~\ref{app:reverse} then applies with $U_r$ in the score split.
\end{proof}

\begin{proposition}[All separations remain protected]
\label{prop:allsep}
Every exact forward or reverse update has a unique interior solution for finite inputs.
Under the coupling of Theorem~\ref{thm:robust} with unit weights, every separation, including omitted pairs, satisfies
\[
e^{-B}\le\frac{\lambda_i(v)-\lambda_j(v)}{\lambda_i(u)-\lambda_j(u)}\le e^{B}\qquad(i<j).
\]
Both wall distances satisfy the same bounds.
\end{proposition}

\begin{proof}
The retained face terms diverge at the boundary, and the proximal quadratic ensures coercivity and strict convexity.
Induction gives feasibility.
Theorem~\ref{thm:robust} bounds each adjacent ratio; the displayed ratio is a weighted average of those ratios with positive weights $X_\ell(u)/\sum_{a=i}^{j-1}X_a(u)$.
The joint squared log bound sums only retained factors.
\end{proof}

\begin{proposition}[Banded Newton directions]
\label{prop:banded}
In coordinate order $(c,\lambda_1,\ldots,\lambda_k)$, both implicit objectives have positive definite Hessians of half-bandwidth at most $r$.
A Newton direction costs $O(kr^2)$ operations and $O(kr)$ working storage.
\end{proposition}

\begin{proof}
For affine factors $\ell_j(z)=b_j^\top z+d_j$, the Hessian is $D+\sum_j b_jb_j^\top/\ell_j(z)^2$, where $D$ is positive diagonal.
Each retained pair touches indices at most $r$ apart.
The ceiling couples the first two coordinates; the floor contributes one diagonal term.
Assembly costs $O(kr)$, and banded Cholesky updates at most $r$ rows and columns per eliminated coordinate.
\end{proof}

This complexity is per Newton direction, not per generated sample.
Iteration counts, line searches and the dense affine residual, which costs $O(k^2)$ per evaluation, also contribute.
Section~\ref{sec:cost} measures the practical trade-off.
\section{EXPERIMENTS}
\label{sec:experiments}

\begin{figure}[t]
\centering
\begin{tikzpicture}[
  font=\footnotesize,
  grp/.style={draw=ovline,fill=ovblue,rounded corners=2pt,line width=0.5pt,align=center,inner sep=4pt,text width=2.7cm},
  res/.style={draw=ovline,fill=white,rounded corners=2pt,line width=0.5pt,align=center,inner sep=3pt,text width=4.5cm,minimum height=0.94cm},
  why/.style={align=flush left,inner sep=2pt,text width=7.1cm},
  hd/.style={font=\small\bfseries},
  arr/.style={-{Stealth[length=5pt]},draw=ovline,line width=0.7pt},
  lnk/.style={draw=ovline,line width=0.5pt}]
\definecolor{ovline}{HTML}{56646F}
\definecolor{ovblue}{HTML}{E4EDF5}
\def\ovs{1.2}
\newcommand{\exrow}[3]{
  \node[res] (e#1) at (4.3,-#1*\ovs) {#2};
  \node[why,anchor=west] at (6.85,-#1*\ovs) {#3};}
\node[hd] at (0,-0.45) {Question};
\node[hd] at (4.3,-0.45) {Experiment};
\node[hd,anchor=west] at (6.85,-0.45) {Finding};
\exrow{1}{\textbf{\ref{sec:integrator}} Integrator\\tests the law in Theorem~\ref{thm:gibbs}}{The implicit scheme approaches the Gibbs law as the step shrinks; the projected explicit scheme blows up.}
\exrow{2}{\textbf{\ref{sec:bounds}} Floor and moving ceiling\\tests the walls of Theorem~\ref{thm:nonhit}}{The walls guarantee valid spectra and a bound for each sample.}
\exrow{3}{\textbf{\ref{sec:exprobust}} Near-collisions, score errors\\tests Theorem~\ref{thm:robust}}{Barriers reduce relative gap sensitivity in matched steps. Trajectory rankings depend on how errors are added.}
\exrow{4}{\textbf{\ref{sec:kernel}} Synthetic kernels}{T-DBM has the lowest mean error at $N=100$; the VP baselines are better at $N=10{,}000$.}
\exrow{5}{\textbf{\ref{sec:real}} Protein and image spectra}{Clear gains at $k=16$ for $N=100$ and $250$; on images they reverse at $N=1{,}000$.}
\exrow{6}{\textbf{\ref{sec:testing}} Number of modes $k$\\compared with (P1)}{Both the gain at small $N$ and the penalty at large $N$ grow with $k$.}
\exrow{7}{\textbf{\ref{sec:cost}} Interaction range $r$\\tests Proposition~\ref{prop:banded}}{Shorter ranges reduce cost. At $k=128$, recalibrating $r=8$ improves fit but increases sensitivity to score errors.}
\node[grp,minimum height=3.34cm] (g1) at (0,-2*\ovs) {\textbf{Is it valid\\and robust?}};
\node[grp,minimum height=2.14cm] (g2) at (0,-4.5*\ovs) {\textbf{Is it accurate,\\and when?}};
\node[grp,minimum height=0.94cm] (g3) at (0,-6*\ovs) {\textbf{Does it match\\the analysis?}};
\node[grp,minimum height=0.94cm] (g4) at (0,-7*\ovs) {\textbf{What does it cost?}};
\foreach \g/\e in {1/1,1/2,1/3,2/4,2/5,3/6,4/7} \draw[lnk] (g\g.east|-e\e)--(e\e);
\foreach \i/\j in {1/2,2/3,3/4} \draw[arr] (g\i)--(g\j);
\end{tikzpicture}
\caption{Overview of the experiments, grouped by the question they address. Numbers in bold are sections.}
\label{fig:experiments}
\end{figure}
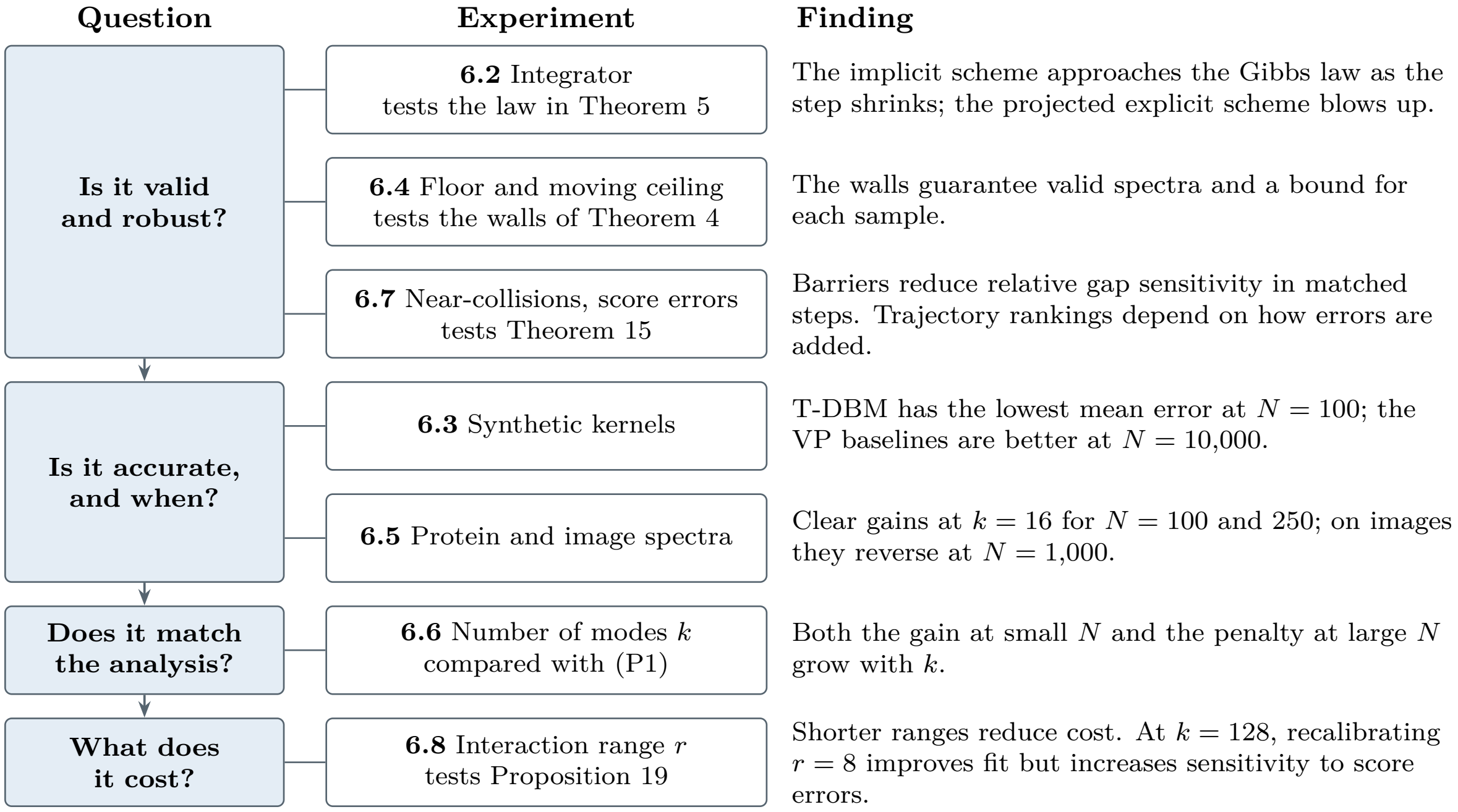

Figure~\ref{fig:experiments} lists the question behind each experiment and what we find.
Unless a section states its own budget, the settings are those of Section~\ref{sec:setup}.

\subsection{Setup}
\label{sec:setup}

All experiments use small networks and a prescribed eigenframe.

\paragraph{Data.} The synthetic targets are top-$k$ spectra of exponential kernels $K_{ab}=\exp(-\|x_a-x_b\|/\ell)$, with $c=\lambda_1+\mathrm{U}(0.3,1)$ and $\eta_0=10^{-3}$.
\emph{Random, $k=3$}: 10 uniform points in $[0,1]^2$, $\ell\sim\mathrm U(0.3,1.2)$.
\emph{Random, $k=8$}: 36 uniform points in $[0,6]^2$, $\ell\sim\mathrm U(1.5,3)$.
\emph{Near-degenerate, $k=8$}: a $6\times6$ unit grid whose points are perturbed by $\mathcal N(0,0.08^2I)$, $\ell\sim\mathrm U(1.5,3)$. The exact grid has repeated eigenvalues and lies on $\partial\mathcal C_k^{\mathrm{cap}}$; the perturbation splits them, so three adjacent gaps have medians between $0.04$ and $0.09$ while $\lambda_1\approx 11$.

\paragraph{Parameters.} Time is measured in units of $1/\beta$. We set $\kappa=\beta$, $\sigma_c^2=2\alpha$, $c^\star=\overline c_{\rm train}$, and choose $\alpha/\beta$ so that the Gibbs law approximately matches $\mathbb E\|\lambda\|^2$ of the training set. The ceiling parameter is a confinement centre. In fact, stationarity in~\eqref{eq:dc} gives $\E_\pi c=c^\star+\sigma_c^2\E_\pi[X_0^{-1}]/(2\kappa)$. The horizon is $T=3$ with 120 steps, uniform in log signal-to-noise ratio, from noise scale $\sigma_{\min}=0.01$. At $m=1$, Theorem~\ref{thm:mix} gives a continuous-time Wasserstein contraction factor $e^{-3}\simeq0.050$ over this horizon. Reverse sampling starts from an approximate draw from the Gibbs law $\pi$ (250 implicit steps of length $0.02$ from gaps of $0.5$), not from the empirical $p_T$.

\paragraph{Baselines.} (i) \emph{Log-gap VP}: a VP diffusion with denoising score matching on $u=\log X$. (ii) \emph{Softplus-gap VP}: the same with $X=\mathrm{softplus}(u)$. (iii) \emph{Raw VP}: the same on $(\lambda,c)$, with no constraints. (iv) \emph{Gaussian}: a full-covariance Gaussian in log-gap coordinates. VP baselines use fully whitened coordinates, a Gaussian-optimal skip connection and 240 sampling steps. All learned methods use the same network body (three hidden layers of width 128), 15{,}000 Adam steps \citep{kingma2015} and weight averaging. Settings were chosen on separate validation data; T-DBM received more development effort than the baselines, because its training target had to be designed.

\paragraph{Metrics.} We report sliced $W_2$ on $\lambda$, and \emph{log-gap $W_1$}, the mean $W_1$ distance between generated and true $\log(\lambda_i-\lambda_{i+1})$ over $i<k$, which is sensitive to near-collisions. Unless otherwise specified, each compares $10^4$ generated spectra with $10^4$ reference spectra. For a fixed frame $V_k$, $\|\Sigma_{\mathrm{gen}}-\Sigma'_{\mathrm{gen}}\|_F=\|\lambda-\lambda'\|_2$, so distances between spectra equal Frobenius distances between reconstructed covariances. Tables give means and standard errors over independent training sets; tests are paired $t$-tests over the same sets, without correction for multiple comparisons.
\subsection{Integrator}
\label{sec:integrator}

\begin{xtable}
\centering
\caption{This separate integrator test uses its own parameters in place of the defaults in Section~\ref{sec:setup}. Stationary means for $k=3$ with $(\alpha,\beta,\kappa,\sigma_c,\eta_0,c^\star)=(0.15,0.08,0.6,0.15,10^{-3},12)$: implicit scheme (2{,}000 chains, $t=60$; typical standard errors $0.019$, $0.014$, $0.009$) against importance sampling from $\pi$. Marginal $W_1$ is estimated on 199 quantiles from 0.005 to 0.995 and averaged over $\lambda_1,\lambda_2,\lambda_3$.}
\label{tab:integrator}
\begin{tabular}{lcccc}
\toprule
 & $\mathbb E\lambda_1$ & $\mathbb E\lambda_2$ & $\mathbb E\lambda_3$ & marginal $W_1$\\
\midrule
Reference $\pi$ & 2.926 & 1.524 & 0.640 & --\\
Implicit, $\Delta t=0.2$ & 2.871 & 1.480 & 0.619 & 0.041\\
Implicit, $\Delta t=0.1$ & 2.875 & 1.497 & 0.625 & 0.033\\
Implicit, $\Delta t=0.05$ & 2.896 & 1.501 & 0.634 & 0.022\\
Implicit, $\Delta t=0.02$ & 2.933 & 1.520 & 0.625 & 0.014\\
\bottomrule
\end{tabular}
\end{xtable}

Table~\ref{tab:integrator} shows that the implicit scheme approaches the Gibbs law as $\Delta t$ decreases, with steps 20--200 times larger than the $10^{-3}$ used for Euler--Maruyama. Projected Euler--Maruyama fails for a structural reason: after a projection to distance $\varepsilon=10^{-8}$ from a wall, the next barrier increment is of order $\alpha\Delta t/\varepsilon\approx1.5\cdot10^{4}$. With $k=8$, $\Delta t=10^{-3}$ and $T=2$, we observed $\max_i|\lambda_i|>100$ on $11$--$14\%$ of 400 paths (two seeds), and these paths produced over $70\%$ of all recorded exits. Raw exit rates of the projected scheme are therefore not a reliable measure of barrier quality. In reverse time the effect is worse: with the \emph{same} learned residual, explicit stepping with projection sent more than $99.9\%$ of samples to $\|z\|_\infty>100$ in all 14 runs, whereas the implicit scheme produced none.
\subsection{Generating kernel spectra}
\label{sec:kernel}

\begin{xtable}
\centering\footnotesize
\setlength{\tabcolsep}{3.5pt}
\caption{Sliced $W_2$ on $\lambda$ (top) and log-gap $W_1$ (bottom), lower is better; $n$ is the number of training sets. Bold marks the lowest mean among generative methods and does not imply significance.}
\label{tab:main}
\begin{tabular}{lrrccccc}
\toprule
Data & $N$ & $n$ & T-DBM & Log-gap VP & Softplus VP & Raw VP & Gaussian\\
\midrule
\multicolumn{8}{l}{\emph{Sliced $W_2$ on $\lambda$}}\\
Random, $k=3$ & 100 & 10 & \textbf{0.103}\,{\scriptsize$\pm$0.015} & 0.118\,{\scriptsize$\pm$0.016} & 0.118\,{\scriptsize$\pm$0.016} & 0.119\,{\scriptsize$\pm$0.016} & 0.444\,{\scriptsize$\pm$0.030} \\
 & 1{,}000 & 5 & 0.032\,{\scriptsize$\pm$0.004} & 0.030\,{\scriptsize$\pm$0.008} & \textbf{0.030}\,{\scriptsize$\pm$0.005} & 0.031\,{\scriptsize$\pm$0.007} & 0.432\,{\scriptsize$\pm$0.004} \\
 & 10{,}000 & 5 & 0.022\,{\scriptsize$\pm$0.003} & \textbf{0.016}\,{\scriptsize$\pm$0.001} & 0.020\,{\scriptsize$\pm$0.002} & 0.021\,{\scriptsize$\pm$0.002} & 0.411\,{\scriptsize$\pm$0.007} \\
\midrule
Near-degen., $k=8$ & 100 & 10 & \textbf{0.099}\,{\scriptsize$\pm$0.019} & 0.111\,{\scriptsize$\pm$0.022} & 0.111\,{\scriptsize$\pm$0.022} & 0.111\,{\scriptsize$\pm$0.022} & 0.283\,{\scriptsize$\pm$0.008} \\
 & 1{,}000 & 5 & \textbf{0.030}\,{\scriptsize$\pm$0.005} & 0.032\,{\scriptsize$\pm$0.008} & 0.034\,{\scriptsize$\pm$0.006} & 0.033\,{\scriptsize$\pm$0.006} & 0.270\,{\scriptsize$\pm$0.003} \\
 & 10{,}000 & 5 & 0.030\,{\scriptsize$\pm$0.002} & \textbf{0.017}\,{\scriptsize$\pm$0.004} & 0.019\,{\scriptsize$\pm$0.003} & 0.022\,{\scriptsize$\pm$0.002} & 0.276\,{\scriptsize$\pm$0.003} \\
\midrule
Random, $k=8$ & 1{,}000 & 5 & \textbf{0.054}\,{\scriptsize$\pm$0.006} & 0.060\,{\scriptsize$\pm$0.007} & 0.062\,{\scriptsize$\pm$0.004} & 0.061\,{\scriptsize$\pm$0.005} & 0.307\,{\scriptsize$\pm$0.007} \\
\midrule
\multicolumn{8}{l}{\emph{Log-gap $W_1$}}\\
Random, $k=3$ & 100 & 10 & \textbf{0.065}\,{\scriptsize$\pm$0.008} & 0.073\,{\scriptsize$\pm$0.009} & 0.073\,{\scriptsize$\pm$0.009} & 0.073\,{\scriptsize$\pm$0.008} & 0.116\,{\scriptsize$\pm$0.008} \\
 & 1{,}000 & 5 & 0.025\,{\scriptsize$\pm$0.003} & 0.022\,{\scriptsize$\pm$0.003} & \textbf{0.021}\,{\scriptsize$\pm$0.003} & 0.022\,{\scriptsize$\pm$0.003} & 0.102\,{\scriptsize$\pm$0.003} \\
 & 10{,}000 & 5 & 0.017\,{\scriptsize$\pm$0.001} & \textbf{0.012}\,{\scriptsize$\pm$0.001} & 0.012\,{\scriptsize$\pm$0.001} & 0.013\,{\scriptsize$\pm$0.001} & 0.097\,{\scriptsize$\pm$0.001} \\
\midrule
Near-degen., $k=8$ & 100 & 10 & \textbf{0.044}\,{\scriptsize$\pm$0.002} & 0.047\,{\scriptsize$\pm$0.002} & 0.046\,{\scriptsize$\pm$0.002} & 0.047\,{\scriptsize$\pm$0.002} & 0.071\,{\scriptsize$\pm$0.004} \\
 & 1{,}000 & 5 & 0.024\,{\scriptsize$\pm$0.001} & 0.018\,{\scriptsize$\pm$0.001} & \textbf{0.017}\,{\scriptsize$\pm$0.001} & 0.021\,{\scriptsize$\pm$0.001} & 0.061\,{\scriptsize$\pm$0.001} \\
 & 10{,}000 & 5 & 0.022\,{\scriptsize$\pm$0.001} & \textbf{0.008}\,{\scriptsize$\pm$0.001} & 0.008\,{\scriptsize$\pm$0.000} & 0.010\,{\scriptsize$\pm$0.001} & 0.061\,{\scriptsize$\pm$0.000} \\
\midrule
Random, $k=8$ & 1{,}000 & 5 & \textbf{0.028}\,{\scriptsize$\pm$0.002} & 0.028\,{\scriptsize$\pm$0.003} & 0.029\,{\scriptsize$\pm$0.003} & 0.037\,{\scriptsize$\pm$0.002} & 0.097\,{\scriptsize$\pm$0.002} \\
\bottomrule
\end{tabular}
\end{xtable}

\begin{xfigure}
\centering\includegraphics[width=\linewidth]{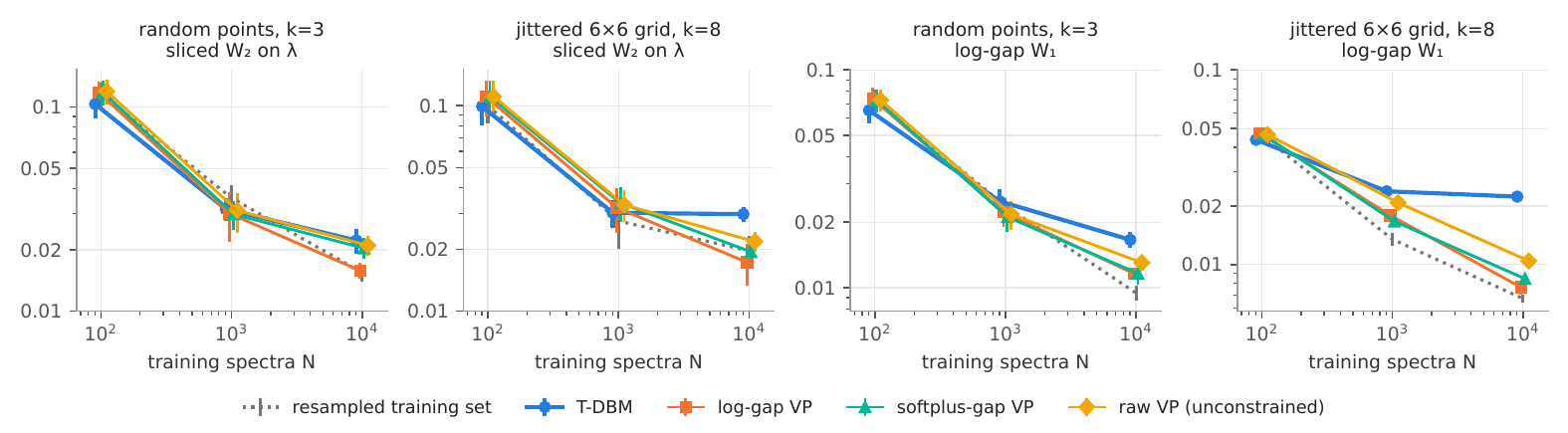}
\caption{Error against training-set size (mean $\pm$ standard error; ten training sets at $N=100$, five otherwise). T-DBM has the lowest mean error at $N=100$; the VP baselines are better at $N=10^4$.}
\label{fig:main}
\end{xfigure}

Table~\ref{tab:main} and Figure~\ref{fig:main} show a dependence on sample size.

\paragraph{Small data ($N=100$).} T-DBM has the lowest mean error on both datasets. Against log-gap VP, sliced $W_2$ is $12\%$ lower on the random $k=3$ kernels (better on 10 of 10 training sets, $p<0.001$) and $10\%$ lower on the near-degenerate kernels (7 of 10, $p=0.10$); log-gap $W_1$ is $11\%$ lower ($p<0.001$) and $7\%$ lower ($p=0.045$). The second sliced-$W_2$ difference is not significant.

\paragraph{Medium data ($N=1{,}000$).} No method is significantly better in sliced $W_2$. On the near-degenerate kernels, log-gap VP is already better in log-gap $W_1$ ($0.018$ against $0.024$, $p=0.005$).

\paragraph{Large data ($N=10{,}000$).}
On both kernel datasets, all three VP baselines have lower mean
errors than T-DBM on both metrics. The largest difference occurs
for near-degenerate kernels, where mean log-gap $W_1$ is $0.022$
for T-DBM and $0.008$ for both log-gap VP and softplus VP.
In a separate T-DBM run on the near-degenerate kernels with
$\sigma_{\min}=10^{-3}$, $160$ steps and $30{,}000$ forward paths,
neither metric improved. Sliced $W_2$ was $0.035$ and log-gap
$W_1$ was $0.024$.

\paragraph{Constraints.} T-DBM and the gap-coordinate baselines satisfy all constraints by construction. For raw VP we count violations before sorting the eigenvalues and flooring them at $\eta_0+10^{-8}$ for the distances in Table~\ref{tab:main}. Raw VP violates the constraints in $0.04$--$0.5\%$ of samples at $N\ge1{,}000$.

\subsection{What the floor and the moving ceiling contribute}
\label{sec:bounds}

\begin{xfigure}
\centering\includegraphics[width=\linewidth]{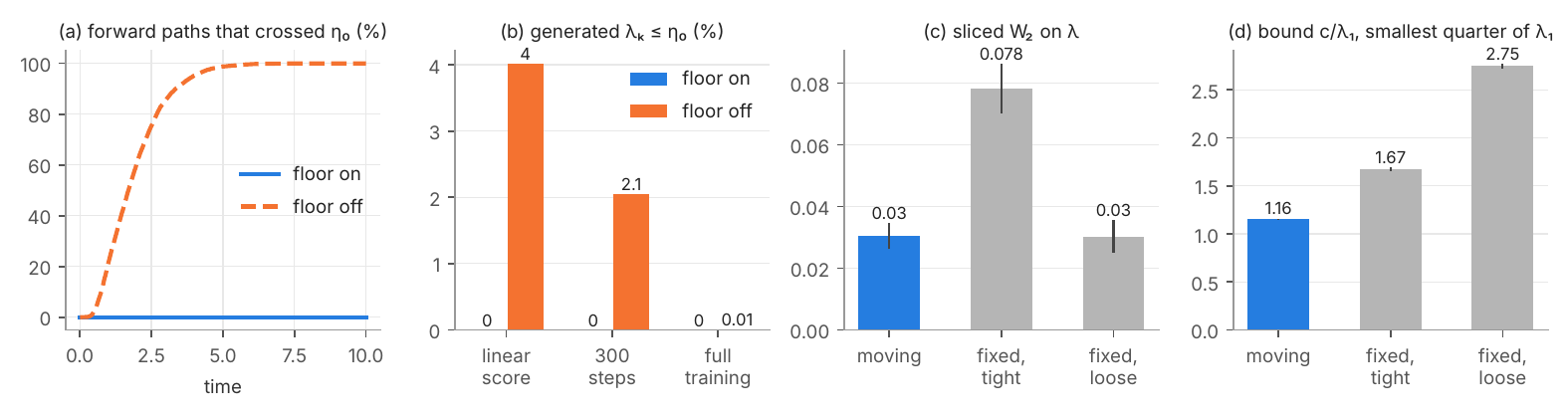}
\caption{Effect of the bounds. (a) Share of forward paths that have crossed $\eta_0$, $k=8$, 4{,}000 paths, parameters of Table~\ref{tab:integrator}. (b) Generated spectra at or below the floor, for a linear score, 300 training steps (both 20 sampling steps) and full training (120 sampling steps). (c,d) Ceiling variants: error, and median bound $c/\lambda_1$ over the quarter of samples with the smallest $\lambda_1$. Bars in (b)--(d) average four training sets; error bars are standard errors.}
\label{fig:bounds}
\end{xfigure}

We remove or replace one wall at a time and retrain. Removing the floor also recalibrates $\alpha$. For fixed ceilings we set $A_{cc}=10^{-12}$ and exclude training spectra above the cap. Panels (b)--(d) of Figure~\ref{fig:bounds} use the top $k=8$ eigenvalues of the 10-point kernels, where $\lambda_k$ is close to the floor, with $N=1{,}000$ and 8{,}000 training steps.

\paragraph{Floor.} Without the floor, Coulomb repulsion pushes the lowest eigenvalue out of the admissible range: $61\%$ of forward paths cross $\eta_0$ by $T=2$ and all of them by $T=60$, while no path crosses with the floor present. At $T=2$, $45.1\%$ are below the floor. The crossing rates measure whether a path ever crossed, and a positive eigenvalue below $\eta_0$ can still yield an SPD covariance. In generation the floor acts as a safeguard against score error. Without it, $4.0\%$ of samples fall at or below $\eta_0$ with a linear score and $2.1\%$ after 300 training steps, but only $0.01\%$ after full training. With the floor the rate is zero in every case.

\paragraph{Moving ceiling.} A fixed ceiling forces a compromise. Set tightly, at the $90$th percentile of $\lambda_1$, it excludes valid data, and sliced $W_2$ rises from $0.030$ to $0.078$. Set loosely, at $1.5$ times the training maximum, it matches the accuracy of the moving ceiling but gives a weak bound: the median of $c/\lambda_1$ is $2.02$, and $2.75$ for small spectra. The moving ceiling attains the low error \emph{and} a sample-specific certificate $\|\Sigma_{\mathrm{gen}}\|_2<c$ with median ratio $1.12$, and $1.16$ for small spectra. The barrier is what makes the certificate hold: without the force $1/(c-\lambda_1)$, $0.055\%$ of samples violate $\lambda_1<c$ with 120 sampling steps and $0.3\%$ with 20.

\subsection{Two real datasets}
\label{sec:real}

The synthetic kernels have no exact degeneracies and moderate $k$. We now repeat the comparison on spectra from two unrelated real sources, varying both the number of modes $k$ and the number of training spectra $N$.

\paragraph{Protein slow modes.} We use the DIMS trajectory of adenylate kinase \citep{beckstein2009} distributed with MDAnalysis \citep{michaud2011,gowers2016} (98 frames of a closed-to-open transition, 214 $C_\alpha$ atoms). One sample is drawn by picking a frame and a residue at random and taking the $m=48$ spatially nearest $C_\alpha$ atoms; for this substructure we build the Gaussian network model \citep{bahar1997} with a $7.3$\,\AA{} contact cutoff and keep the $k$ largest eigenvalues of the pseudo-inverse Kirchhoff matrix, that is, the amplitudes of the slowest collective modes. The nugget is physical rather than chosen: $\eta_0=0.12$ lies just below the mean amplitude of the discarded fast modes (median $0.140$), and the spectra are shifted so that this value coincides with the floor.

\paragraph{Image patch covariances.} The second dataset is the patch model named in Section~1. From seventeen photographs shipped with scikit-image \citep{vanderwalt2014} we draw a $40\times40$ window, form the covariance of its $8\times8$ patches ($1089$ patches, $64$ dimensions), normalise its trace so that windows of different contrast are comparable, and keep the $k$ leading eigenvalues. Windows with pixel standard deviation below $0.03$ are skipped as textureless. Here no physical nugget is available, so $\eta_0$ is the fifth percentile of $\lambda_k$ over a reference pool of $12{,}000$ windows, and the $\approx5\%$ of windows below it are rejected.

In both cases $c=\lambda_1(1+\mathrm U(0.05,0.3))$ and $\lambda_1$ is heavy-tailed, so we report sliced $W_2$ after dividing each coordinate by its standard deviation in the test set. Samples are drawn i.i.d.\ from one protein and from one small image collection, so they are not fully independent; windows and patches may overlap. Training and reference spectra come from the same pool and can coincide. These comparisons measure fit within the sampled pools. For protein spectra at $k=8$, the results at $N=250$ and $500$ use three training sets each, compared with six at $N=100$.

\paragraph{Near-degeneracy.} At $k=16$ the protein spectra touch $\partial\mathcal C_k^{\mathrm{cap}}$: $0.2\%$ contain an exactly degenerate pair and $4.8\%$ have a gap below $10^{-4}$. Degenerate samples make $\log X$ undefined and the log-gap baselines fail outright on them. For all methods we enforce minimum adjacent gaps of $10^{-6}$ on protein and $10^{-9}$ on images, and floor gaps at $10^{-6}$ in the log-gap metric. The need for this floor is a property of the data, not of the models.

\begin{xtable}
\centering\footnotesize
\setlength{\tabcolsep}{4pt}
\caption{Scale-normalised sliced $W_2$ on real spectra, mean $\pm$ standard error over $n$ training sets; bold marks the lowest mean among generative methods. The last column is the paired $p$-value for T-DBM against log-gap VP.}
\label{tab:real}
\begin{tabular}{rrrcccc}
\toprule
$k$ & $N$ & $n$ & T-DBM & Log-gap VP & Softplus VP & $p$\\
\midrule
\multicolumn{7}{l}{\emph{Protein slow modes}}\\
8 & 100 & 6 & \textbf{0.226}\,{\scriptsize$\pm$0.013} & 0.241\,{\scriptsize$\pm$0.019} & 0.250\,{\scriptsize$\pm$0.025} & 0.357 \\
 & 250 & 3 & \textbf{0.145}\,{\scriptsize$\pm$0.015} & 0.176\,{\scriptsize$\pm$0.013} & 0.170\,{\scriptsize$\pm$0.019} & 0.395 \\
 & 500 & 3 & \textbf{0.135}\,{\scriptsize$\pm$0.020} & 0.180\,{\scriptsize$\pm$0.023} & 0.176\,{\scriptsize$\pm$0.022} & 0.401 \\
16 & 100 & 6 & \textbf{0.183}\,{\scriptsize$\pm$0.006} & 0.306\,{\scriptsize$\pm$0.031} & 0.316\,{\scriptsize$\pm$0.029} & 0.013 \\
 & 250 & 6 & \textbf{0.140}\,{\scriptsize$\pm$0.015} & 0.311\,{\scriptsize$\pm$0.020} & 0.302\,{\scriptsize$\pm$0.019} & 0.002 \\
 & 500 & 6 & \textbf{0.103}\,{\scriptsize$\pm$0.014} & 0.258\,{\scriptsize$\pm$0.015} & 0.264\,{\scriptsize$\pm$0.015} & 0.003 \\
\midrule
\multicolumn{7}{l}{\emph{Image patch covariances}}\\
8 & 100 & 6 & \textbf{0.124}\,{\scriptsize$\pm$0.003} & 0.155\,{\scriptsize$\pm$0.009} & 0.143\,{\scriptsize$\pm$0.007} & 0.007 \\
 & 250 & 6 & \textbf{0.088}\,{\scriptsize$\pm$0.011} & 0.121\,{\scriptsize$\pm$0.013} & 0.114\,{\scriptsize$\pm$0.009} & 0.028 \\
 & 1000 & 6 & 0.066\,{\scriptsize$\pm$0.005} & \textbf{0.063}\,{\scriptsize$\pm$0.005} & 0.064\,{\scriptsize$\pm$0.005} & 0.619 \\
16 & 100 & 6 & \textbf{0.111}\,{\scriptsize$\pm$0.005} & 0.254\,{\scriptsize$\pm$0.014} & 0.199\,{\scriptsize$\pm$0.014} & $<$0.001 \\
 & 250 & 6 & \textbf{0.106}\,{\scriptsize$\pm$0.014} & 0.238\,{\scriptsize$\pm$0.030} & 0.153\,{\scriptsize$\pm$0.014} & 0.002 \\
 & 1000 & 6 & 0.084\,{\scriptsize$\pm$0.007} & 0.072\,{\scriptsize$\pm$0.005} & \textbf{0.070}\,{\scriptsize$\pm$0.007} & 0.091 \\
\bottomrule
\end{tabular}
\end{xtable}

\begin{xfigure}
\centering\includegraphics[width=.85\linewidth]{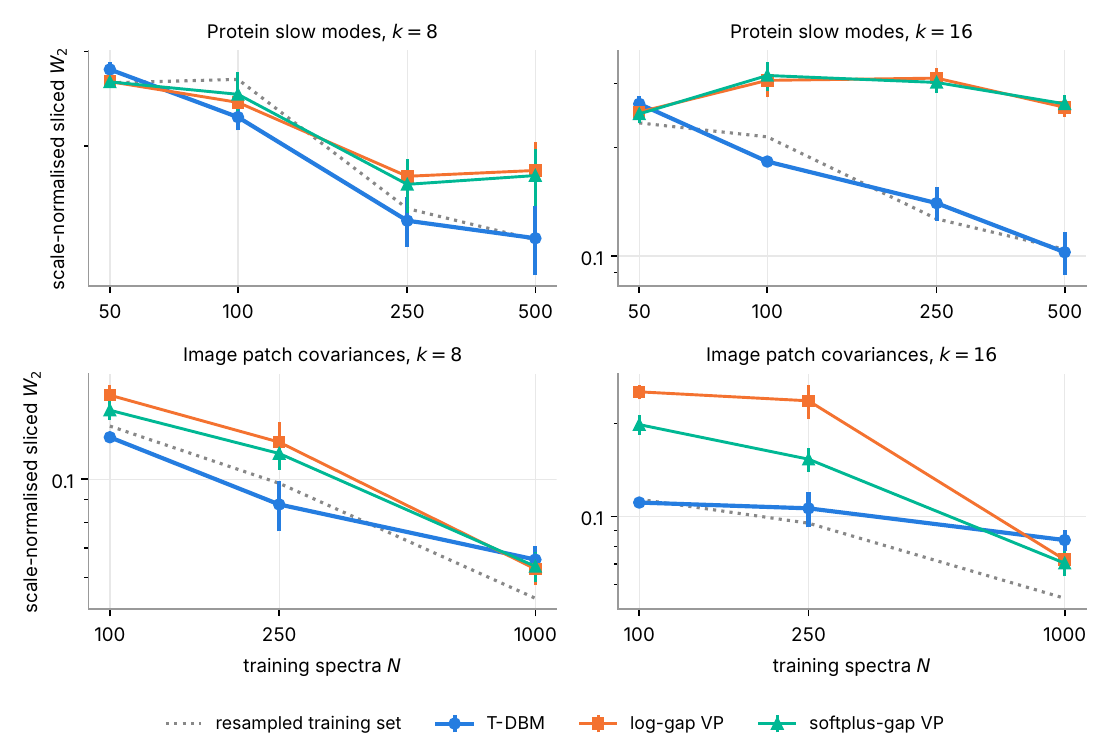}
\caption{Real spectra: scale-normalised sliced $W_2$ against training-set size. The advantage is largest at $k=16$ and small $N$; it reverses on images at large $N$ but persists on protein at $N=100$, $250$ and $500$.}
\label{fig:real}
\end{xfigure}

\paragraph{Findings.} Table~\ref{tab:real} and Figure~\ref{fig:real} show three main effects.

\emph{The advantage grows with $k$.} On image patches at $N=100$, T-DBM improves on log-gap VP by $20\%$ at $k=8$ ($p=0.007$) and by $56\%$ at $k=16$ ($p<0.001$), winning on six of six training sets in both cases. On the protein spectra the same ordering holds: $6\%$ at $k=8$ ($p=0.36$) against $40\%$ at $k=16$ ($p=0.013$). The effect also occurs on images without systematic degeneracy, although the filtering and spectra change with $k$. This is consistent with the Coulomb term acting as an ordering prior whose value grows with the number of interacting coordinates.

\emph{The advantage is a small-sample effect, with one exception.} On image patches the margin falls from $56\%$ at $N=100$ to $55\%$ at $N=250$ and reverses at $N=1{,}000$ ($k=16$). On the protein spectra at $k=16$, the gap-diffusion baselines are substantially worse at $N=100$, $250$ and $500$. Near-degeneracy may explain part of this effect, because very small gaps become extreme log-gap values. This interpretation is consistent with the structural prior but is not a causal identification.

The fine gap structure is mixed. On image patches at $k=16$, T-DBM reduces the log-gap $W_1$ by $42\%$ at $N=100$ and $43\%$ at $N=250$ ($p<0.001$), but on the protein spectra at the same $k$ it is \emph{worse} than log-gap VP at $N=100$ and $500$ ($p<0.03$), with no significant difference at $N=250$ ($p=0.25$). It was also worse on the near-degenerate kernels at $N\ge1{,}000$. T-DBM therefore places the spectrum well but does not reproduce the smallest gaps.
\subsection{Dependence of the gain on the number of modes}
\label{sec:testing}

At constant effective discrepancy per exponent, (P1) of Section~\ref{sec:prior} suggests that both the gain and the eventual penalty of the barrier prior grow with the number of exponents $p=k(k-1)/2+2$.
We examine this on image patch covariances, where $k$ can be varied without changing the data source.
To handle heavy tails, the log-gap baseline here applies a rank-Gaussian (quantile) transform before covariance whitening.

\begin{xtable}
\centering\small
\caption{Image patch covariances, four training sets per cell: T-DBM against the rank-Gaussian log-gap baseline in scale-normalised sliced $W_2$. Negative relative values favour T-DBM; $p$-values are paired.}
\label{tab:cross}
\begin{tabular}{rrrrrr}
\toprule
$k$ & $N$ & T-DBM & Log-gap VP & relative & $p$-value\\
\midrule
4 & 250 & \textbf{0.080} & 0.100 & $-20\%$ & 0.208 \\
 & 1000 & \textbf{0.052} & 0.052 & $-2\%$ & 0.904 \\
 & 4000 & 0.047 & \textbf{0.036} & $+30\%$ & 0.076 \\
\midrule
8 & 250 & \textbf{0.099} & 0.130 & $-24\%$ & 0.076 \\
 & 1000 & 0.071 & \textbf{0.067} & $+5\%$ & 0.601 \\
 & 4000 & 0.062 & \textbf{0.038} & $+62\%$ & 0.001 \\
\midrule
16 & 250 & \textbf{0.114} & 0.275 & $-59\%$ & 0.016 \\
 & 1000 & \textbf{0.090} & 0.093 & $-3\%$ & 0.774 \\
 & 4000 & 0.074 & \textbf{0.042} & $+76\%$ & 0.021 \\
\bottomrule
\end{tabular}
\end{xtable}

Table~\ref{tab:cross} is consistent with (P1), but does not directly test Theorem~\ref{thm:crossover}. The prediction extrapolates a fixed-dimensional maximum-likelihood calculation, whereas the sampler uses one-step regression.
The bias in that restricted family reflects finite data and model capacity. An exact time-dependent score recovers the data law for any choice of boundary exponents (Remark~\ref{rem:notclaimed}).
At $N=250$ the advantage grows from $20\%$ at $k=4$ to $24\%$ at $k=8$ and $59\%$ at $k=16$; at $N=4000$ the penalty grows in the same order, $30\%$, $62\%$ and $76\%$.
Two of the three comparisons at $N=250$ are not significant.
At $N=1000$, the rounded image means in Table~\ref{tab:real} ($n=6$) give T-DBM about $4.8\%$ and $16.7\%$ higher sliced $W_2$ than whitened log-gap VP at $k=8$ and $16$, respectively.
\subsection{Robustness of the structural prior}
\label{sec:exprobust}

We test the one-step guarantee of Theorem~\ref{thm:robust} and then examine sensitivity over a complete trajectory.
The latter is empirical, not a consequence of the one-step bound alone.

\paragraph{Near-simultaneous collisions.}
We set $X_0=X_1=\varepsilon$, draw the other seven gaps independently from $\mathrm U(0.25,0.75)$, and use $A=I$, $\beta=\kappa=1$, $c^\star=4$ and $\eta_0=10^{-3}$.
The stationary residual is $s^\star=-\nabla\Uconf$.
Each setting uses $4{,}096$ clean/perturbed pairs with shared Gaussian noise and uniform unit error directions.
Table~\ref{tab:corner} compares the 99th percentile of the unperturbed output norm at $\Delta t=0.01$ and records the initial solver failures ($\|R_{\Delta t}(u)-y\|_\infty/(1+\|y\|_\infty)>10^{-6}$). The implicit norms are reported after retries.

\begin{ntable}
\centering\small
\caption{One reverse step near a corner.}
\label{tab:corner}
\begin{tabular}{rrrrrr}
\toprule
& \multicolumn{2}{c}{99th percentile $\|u\|_\infty$} & \multicolumn{3}{c}{Pairs flagged before retry}\\
\cmidrule(lr){2-3}\cmidrule(lr){4-6}
$\varepsilon$ & Projected Euler & Implicit & $\Delta t=0.001$ & $\Delta t=0.01$ & $\Delta t=0.1$\\
\midrule
$10^{-2}$ & $5.44$ & $4.52$ & 0 & 0 & 0\\
$10^{-4}$ & $104.42$ & $4.51$ & 0 & 0 & 0\\
$10^{-6}$ & $1.00\times10^{4}$ & $4.51$ & 0 & 0 & 0\\
$10^{-8}$ & $1.00\times10^{6}$ & $4.51$ & 0 & 0 & 0\\
$10^{-10}$ & $1.00\times10^{8}$ & $4.51$ & 9 & 65 & 133\\
$10^{-12}$ & $1.00\times10^{10}$ & $4.51$ & 4096 & 4096 & 4096\\
\bottomrule
\end{tabular}
\end{ntable}

At $\varepsilon=10^{-12}$ the initial Newton solves return the feasible starting point without solving the equation.
Table~\ref{tab:corner} flags $12{,}495$ pairs. Of $6\times3\times4{,}096\times2=147{,}456$ implicit solves, $24{,}801$ required one retry from equal gaps of $0.5$ at fixed right-hand side. All final relative defects were below $4\times10^{-9}$.
Across $73{,}728$ paired outputs, the maximum displacement ratio in~\eqref{eq:robust} is $0.996$ and the maximum weighted log-gap ratio is $0.992$.
This confirms the bound numerically and illustrates why checking the equation, rather than only feasibility, matters.

\paragraph{Interaction range and dimension.}
We repeat this test for the $r$-adjacent models at $k=8$, $32$ and $128$, with the same construction, $2{,}048$ draws per setting and a separate solver implementation. Table~\ref{tab:cornerrange} uses unprojected Euler and measures defect by $\|R_{\Delta t}(u)-y\|_2/\max(1,\|y\|_2)$.
Counting both solves per pair, all $11\times6\times3\times2{,}048\times2=811{,}008$ implicit updates in Table~\ref{tab:cornerrange} are strictly feasible with relative defect below $10^{-8}$.
The one-step bound of Theorem~\ref{thm:robust} holds for every range, and the output norm does not grow as the two gaps close, whereas the explicit step blows up.
No solve fails at first attempt for $\varepsilon\ge10^{-8}$; for smaller gaps many do, and a single retry corrects all of them.
Reducing the interaction range therefore preserves the one-step robustness of the full model at each dimension tested.

\begin{ntable}
\centering\small
\caption{Near-simultaneous collisions for $r$-adjacent models. Each row takes the maximum over $\varepsilon\in\{10^{-2},10^{-4},\ldots,10^{-12}\}$. Norms are 99th percentiles of $\|u\|_\infty$ at $\Delta t=0.01$; they grow with $k$ because $\lambda_1$ does. The last two columns are the largest ratios of each side of~\eqref{eq:robust} to its bound, in norm, over $\Delta t\in\{0.001,0.01,0.1\}$; the theorem requires at most $1$.}
\label{tab:cornerrange}
\begin{tabular}{rrrrrr}
\toprule
& & \multicolumn{2}{c}{99th percentile $\|u\|_\infty$} & \multicolumn{2}{c}{ratio to bound}\\
\cmidrule(lr){3-4}\cmidrule(lr){5-6}
$k$ & $r$ & Explicit & Implicit & Displacement & Log-gap\\
\midrule
8 & 1 & $1.0\times10^{10}$ & $4.6$ & $0.998$ & $0.980$\\
 & 4 & $1.0\times10^{10}$ & $4.6$ & $0.998$ & $0.989$\\
 & 7 (full) & $1.0\times10^{10}$ & $4.6$ & $0.997$ & $0.993$\\
\midrule
32 & 1 & $1.0\times10^{10}$ & $17.4$ & $0.997$ & $0.934$\\
 & 4 & $1.0\times10^{10}$ & $17.4$ & $0.994$ & $0.956$\\
 & 8 & $1.0\times10^{10}$ & $17.4$ & $0.993$ & $0.958$\\
 & 31 (full) & $1.0\times10^{10}$ & $17.4$ & $0.992$ & $0.962$\\
\midrule
128 & 1 & $1.0\times10^{10}$ & $67.0$ & $0.993$ & $0.877$\\
 & 4 & $1.0\times10^{10}$ & $67.0$ & $0.990$ & $0.922$\\
 & 8 & $1.0\times10^{10}$ & $67.0$ & $0.989$ & $0.929$\\
 & 127 (full) & $1.0\times10^{10}$ & $67.0$ & $0.989$ & $0.933$\\
\bottomrule
\end{tabular}
\end{ntable}

\paragraph{One step with identical clean outputs.}
To isolate the response of the implicit map, we fix the clean \emph{output} $x$ rather than the right-hand side. We draw $x$ from each $k=8$ kernel family of Section~\ref{sec:setup}. We take $A=\alpha I$ and construct $y_g=x+\Delta t\,\alpha g\nabla\Ubar(x)$, so solving with barrier strength $g$ returns the same $x$. We then add $2\Delta t\,\alpha e$ to each $y_g$, using the same random unit vector $e$ per pair. This local test uses no fitted score. We tested $\sqrt{2\alpha\Delta t}\in\{0.01,0.1,0.5\}$ and report the middle scale, where the perturbation norm is $0.01$.

We compare $g=0$ and $g=1$ on pairs for which both unprotected outputs are strictly feasible, so repair changes neither. Of $5\times2{,}048$ pairs per kernel, $10{,}163$ remain on the near-degenerate grid and $10{,}234$ on random kernels. For each draw we compute the 99th percentile of the largest absolute change in an interior log-gap. On the grid, the mean $\pm$ standard error falls from $1.1283\pm0.0366$ to $0.0529\pm0.0004$ ($95.3\%$ lower); on random kernels it falls from $0.2961\pm0.0124$ to $0.0483\pm0.0003$ ($83.7\%$ lower). By contrast, over all grid pairs the corresponding absolute eigenvalue shift falls only from $0.00865$ to $0.00782$ with final repair for $g=0$. The stronger effect concerns relative gaps at one step, as in Theorem~\ref{thm:robust}.

\paragraph{Perturbations of learned scores.}
On the near-degenerate grid ($k=8$, $N=250$), we fit all four methods on five paired training sets with three width-64 hidden layers, $3{,}000$ updates and batch size $256$.
T-DBM uses $8{,}192$ forward paths.
Each fit supplies $2{,}048$ generated and reference spectra.
We use common sampling noise within each clean/perturbed pair, single-precision networks and double-precision implicit solves.
Log-gaps are clipped to $[-40,8]$ and softplus outputs receive a $10^{-12}$ offset.
For each path we use one random unit direction, shared across methods and steps.
We add $e$ to the T-DBM residual and $s^{2}J_D(x)^\top e$ to the VP denoiser at whitened state $x$ and noise scale $s$, where $D$ decodes to physical coordinates and $J_D$ is its Jacobian.
Errors are applied at physical noise scales in $[0.1,0.5]$; T-DBM uses $\sigma_i$ and VP uses $s\sqrt{\E_{\mathrm{train}}\|J_D\|_F^2/9}$.

\begin{ntable}
\centering\small
\caption{Pooled 99.9th percentile of the final maximum eigenvalue shift $D_a$ at error norm $a$, and sliced $W_2$ (mean $\pm$ standard error over five fits) without error and at norm $10$.}
\label{tab:perturb}
\begin{tabular}{lrrrrr}
\toprule
& & & & \multicolumn{2}{c}{sliced $W_2$}\\
\cmidrule(lr){5-6}
Method & $D_1$ & $D_3$ & $D_{10}$ & Clean & Norm $10$\\
\midrule
Raw VP & $3.599$ & $5.627$ & $8.226$ & $0.070\pm0.009$ & $0.267\pm0.019$\\
Log-gap VP & $2.242$ & $4.555$ & $6194$ & $0.077\pm0.008$ & $167.0\pm18.6$\\
Softplus VP & $2.705$ & $4.891$ & $7.912$ & $0.067\pm0.005$ & $0.272\pm0.010$\\
T-DBM & $0.133$ & $0.398$ & $1.326$ & $0.153\pm0.007$ & $0.156\pm0.007$\\
\bottomrule
\end{tabular}
\end{ntable}

At norm $10$, T-DBM reduces the extreme absolute shift $D_{10}$ by $83.2\%$ versus softplus VP (Table~\ref{tab:perturb}). Softplus has lower sliced $W_2$ at norms $0,1,3$ despite larger $D_1,D_3$.
Only about two draws per fit exceed its 99.9th percentile.
In a separate variant of Table~\ref{tab:perturb}, capping gaps at training maxima removes log-gap excursions. At norm $10$, capped sliced $W_2$ is $0.128$ (T-DBM), $0.201$ (log-gap VP) and $0.240$ (softplus VP).
For errors in native network units, sliced $W_2$ favours softplus VP ($0.331$) over T-DBM ($1.207$).
This comparison is specific to the perturbation protocol. Noise geometry and discretisation also differ, so the $83.2\%$ reduction cannot be attributed to the barrier alone.
These fits use a smaller network and training budget than Table~\ref{tab:main}, so their clean errors are not comparable with it.

Corollary~\ref{cor:cov} bounds one step. At paired trajectory endpoints we empirically measure the largest relative variance change along shared eigenvectors. For T-DBM and softplus VP, respectively, $0\%$ and $12.97\%$ exceed $10\%$ at norm $3$, and $3.39\%$ and $55.91\%$ at norm $10$.
These thresholds were chosen post hoc.
A final repair of raw VP restores clean feasibility with a change of less than $0.001$ in sliced $W_2$. The implicit barrier enforces feasibility at every exact update.

\paragraph{Robustness to independent network training.}
We compare two fits with independent network initialisations and minibatch streams, holding the training data, forward pool and sampling randomness fixed within each method. No score error is injected. This separate experiment uses the top eight eigenvalues of trace-normalised patch covariances from three sample photographs (Grace Hopper, China and Flower). We omit one photograph in turn and draw five training sets of 250 spectra from the remaining two. Each fit uses three hidden layers of width 64, 2,000 updates with batch size 128, and 120 reverse steps. We use 512 paired paths per training set and record every fifteenth step, including the last.

Table~\ref{tab:refitstable} reports the fraction of pairs for which both states are feasible, the largest absolute eigenvalue difference is at most $0.05$, and the ratio of each corresponding gap lies in $[1/(1+p),1+p]$. We include all seven adjacent gaps and both wall distances. For raw VP, every-step repair feeds the projected state back into the chain. The log-gap decoder enforces strict ordering at machine precision.

\begin{table}[tb]
\centering
\caption{Repeatability and held-out accuracy for the same fits. The first three columns pool $3\times5\times512\times8=61{,}440$ paired checkpoints per method. Final uses only the last step at $p=20\%$. Pass rates are percentages (higher is better). The last two columns give final distributional errors (lower is better).}
\label{tab:refitstable}
\small
\setlength{\tabcolsep}{4pt}
\begin{tabular}{lrrrrrr}
\toprule
Method & $5\%$ & $10\%$ & $20\%$ & Final & Sliced $W_2$ & Log-gap $W_1$\\
\midrule
T-DBM & \textbf{51.6} & \textbf{78.0} & \textbf{91.5} & \textbf{51.4} & 0.0705 & 0.589\\
Log-gap VP & 3.1 & 11.1 & 29.2 & 23.2 & 0.0770 & 0.489\\
Softplus-gap VP & 5.6 & 16.0 & 35.7 & 23.8 & 0.0739 & \textbf{0.488}\\
Raw VP, final repair & 0.1 & 1.2 & 7.7 & 13.9 & 0.0679 & 0.785\\
Raw VP, every-step repair & 19.1 & 25.3 & 39.3 & 17.4 & \textbf{0.0607} & 0.581\\
\bottomrule
\end{tabular}
\end{table}

For each fit we compare 512 final spectra with the same 512 held-out spectra per fold. We take the square root of the mean squared projected Wasserstein distance over 200 shared unit directions, then average errors equally over both fits, five draws and three photographs. The 15 training draws yield 15 refit pairs per method. Checkpoints on a path are dependent, and equal step indices correspond to different noise levels across methods.

T-DBM has the highest final agreement in all three folds. Omitting the ceiling gap changes its final $20\%$ pass rate from $51.4\%$ to $52.4\%$, compared with $23.8\%$ to $23.9\%$ for softplus. Under these exploratory tolerances, greater repeatability coexists with higher sliced $W_2$ than every-step repair and higher log-gap $W_1$ than either gap-coordinate model.

\paragraph{Verification of both one-step bounds.}
To test Theorem~\ref{thm:robust}, we evaluate both T-DBM fits at the same input to each recorded update along the first fit's path and reuse its innovation. The residual difference at that input supplies $e$. Across 61,440 coupled updates, the largest ratios of the displacement and weighted log-gap norms to their respective bounds were $0.99307$ and $0.99316$. Neither bound was exceeded. The log-gap norm here includes all 28 pairwise separations and both walls. This check compares a single update from a common state, whereas the table lets each fit follow its own trajectory.

\subsection{Interaction range and computational cost}
\label{sec:cost}

At $k=8$, generating $10^4$ samples on two CPU cores took about $9$\,s for T-DBM and $2$\,s for log-gap VP even though the latter used twice as many steps. T-DBM solves a convex problem at each step.

We test whether reducing the number of pair factors preserves useful distributional structure while reducing computational cost.
We use $N=250$ and five paired training draws per setting.
Within each draw we fix the confinement, grid, network initialisation, minibatch indices and innovations across ranges, and we train a separate residual for each range.
On the two $k=8$ kernels we use the budget of Section~\ref{sec:exprobust} and $120$ levels.
For $k\in\{8,16,32,64,128\}$ we also use the inverse tridiagonal precision family
\[
\lambda_i=\frac{v(1-\rho^2)}{1+\rho^2-2\rho\cos(\pi i/(k+1))},
\qquad \rho\sim\mathrm U(0.25,0.85),
\qquad v\sim\mathrm U(0.7,1.3),
\]
with independent parameters, $c=\lambda_1+\mathrm U(0.3,1)$, $\eta_0=10^{-3}$, $\beta=\kappa=1$, $\sigma_c^2=2\alpha$, $c^\star$ the training mean ceiling, and
$\alpha=\overline{\|\lambda\|^2}/\bigl(k+\binom{k}{2}+1\bigr)$ fixed across ranges.
We use $512$ forward paths, $32$ levels up to $T=3$, three width-64 layers, $1{,}000$ Adam updates of batch size $128$, and $64$ initialisation steps of length $5/64$ from the training mean.
We compare $192$ outputs and reference spectra per draw using $200$ projections.
The kernel runs use $2{,}048$ outputs per condition. In this sweep each perturbed path uses a fixed unit residual error at every level, whereas Table~\ref{tab:perturb} uses a noise window.

\begin{ntable}
\centering\small
\caption{Range sweep at $k=128$, mean $\pm$ standard error over five fits. $S$ and $S_e$ are the clean and unit-residual-perturbed sliced $W_2$; $D_{99}$ is the 99th percentile of the largest absolute interior log-gap change. Time is reverse CPU seconds per $1{,}000$ outputs, excluding initialisation.}
\label{tab:range}
\begin{tabular}{rrrrrr}
\toprule
$r$ & Pairs & $S$ & $S_e$ & $D_{99}$ & Time\\
\midrule
1 & 127 & $0.321\pm0.023$ & $0.321\pm0.024$ & $0.198\pm0.009$ & $4.64\pm0.58$\\
2 & 253 & $0.239\pm0.022$ & $0.238\pm0.022$ & $0.194\pm0.020$ & $5.56\pm0.86$\\
4 & 502 & $0.160\pm0.013$ & $0.160\pm0.013$ & $0.183\pm0.009$ & $5.56\pm0.87$\\
8 & 988 & $0.127\pm0.018$ & $0.128\pm0.018$ & $0.205\pm0.007$ & $7.23\pm0.75$\\
127 & 8128 & $0.173\pm0.025$ & $0.174\pm0.025$ & $0.429\pm0.048$ & $84.89\pm4.80$\\
\bottomrule
\end{tabular}
\end{ntable}

At $k=128$, $r=8$ reduces reverse CPU time by $91.5\%$ relative to full interaction (Table~\ref{tab:range}); banded elimination alone is $8.68$ times faster than dense elimination for the same range.
The paired mean clean error reduction is $0.046\pm0.018$ (four of five fits).
A fresh draw gives nearly identical clean errors for $r=8$ and full interaction ($0.1242$ and $0.1240$), but reverse wall times of $3.32$ and $43.73$ seconds per $1{,}000$ outputs.
On both $k=8$ kernels full interaction gives the lowest mean perturbed error, with $r=4$ about $1\%$ higher.
The sweep covers eight kernel settings (two kernels, four ranges each) and 24 precision settings (four ranges at $k=8$, five at each larger $k$). Counting clean and perturbed paths for five fits per setting gives $5\times2\times(8\times2{,}048\times120+24\times192\times32)=21{,}135{,}360$ reverse updates. All are strictly feasible and pass the equation check (maximum normalised residual below $10^{-9}$).

\begin{ntable}
\centering\small
\caption{High-dimensional clean sliced $W_2$, five paired draws, mean $\pm$ standard error. All outputs are counted, including invalid ones.}
\label{tab:highdim}
\begin{tabular}{lrrr}
\toprule
Method & $k=32$ & $k=64$ & $k=128$\\
\midrule
T-DBM, $r=4$ & $0.111\pm0.013$ & $0.119\pm0.013$ & $0.160\pm0.013$\\
T-DBM, $r=8$ & $\mathbf{0.108}\pm0.014$ & $\mathbf{0.123}\pm0.012$ & $\mathbf{0.127}\pm0.018$\\
Isotropic VP + repair & $0.233\pm0.008$ & $0.294\pm0.012$ & $0.300\pm0.013$\\
Raw VP + repair & $0.129\pm0.005$ & $0.152\pm0.013$ & $0.160\pm0.009$\\
Softplus VP & $0.168\pm0.030$ & $0.175\pm0.023$ & $0.278\pm0.027$\\
\bottomrule
\end{tabular}
\end{ntable}

Table~\ref{tab:highdim} compares T-DBM with VP controls that use the same width, optimiser budget and $32$ reverse steps.
Raw VP without repair has $34.9\%$ invalid outputs at $k=128$ and mean errors $0.138$, $0.163$ and $0.176$ at the three dimensions; isotropic VP without repair has $100\%$ invalid outputs at $k=128$ and errors $0.189$, $0.258$ and $0.287$.
The repaired controls and softplus are feasible.
The mean error at $r=8$ is below all VP controls, but the paired $95\%$ intervals against repaired raw VP include zero at all dimensions.

In a separate serial timing that includes initialisation, $r=8$ at $k=128$ takes $10.03$ CPU seconds per $1{,}000$ outputs, against $0.21$ for repaired raw VP and $0.19$ for softplus.
With $240$ steps, repaired raw VP takes $1.32$ seconds and achieves $0.146$.
The range extension thus improves scalability within T-DBM, not absolute speed over coordinate-based diffusion.

\paragraph{Range-specific calibration.}
We use an independent reimplementation for this recalibration. At each level we smooth the reciprocal gap $1/x$ to $x/(x^2+\sigma_t^2)$ in the analytic residual correction, with $\sigma_t^2=\alpha(1-e^{-2t})$. We fit the remaining $\sigma_t$-scaled target by weighted ridge regression on standardised states (penalty $0.01$ times the path count) and a SiLU residual network with three hidden layers of width $64$. We use the weighted target of Section~\ref{sec:training} and check implicit equation defects to relative tolerance $10^{-9}$. Comparisons are paired within this implementation.
We repeat the inverse tridiagonal precision experiment at all five dimensions with $512$ forward paths per fit, $32$ levels, $1{,}000$ updates and $192$ output pairs per draw as above. We compare the fixed full-count mobility with
\[
\alpha_r=\frac{\overline{\|\lambda\|^2}}{k+rk-r(r+1)/2+1},
\]
which counts the retained pairs at $\beta=1$. This is a moment heuristic. Integrating the stationary drift of $\|\lambda\|^2$ under $\pi_r$ gives
\[
 \frac{\beta}{\alpha}\E_{\pi_r}\|\lambda\|^2
 = k+m_r+1+\eta_0\E_{\pi_r}[X_k^{-1}]-\E_{\pi_r}[\lambda_1/X_0].
\]
Each retained pair contributes one, and $\lambda_k/X_k=1+\eta_0/X_k$. The calibration drops the final two wall corrections. We keep both walls, set $\sigma_c^2=2\alpha_r$ in the recalibrated runs and share the full-count time grid and standard Gaussian draws. Changing $\alpha$ changes both the physical noise amplitude and the multiplier $2\alpha\Delta t$ on the unit residual error. We therefore interpret $D_{99}$ as sensitivity under each calibration. The fixed columns in Table~\ref{tab:calibration} are new paired controls, separate from Table~\ref{tab:range}.

\begin{ntable}
\centering\small
\caption{Calibration at $k=128$ over five paired draws. Lower is better for clean sliced $W_2$ and $D_{99}$. Bold marks the smaller mean within each pair. The full model uses the same mobility in both columns and is fitted once per draw.}
\label{tab:calibration}
\begin{tabular}{rrrrr}
\toprule
&\multicolumn{2}{c}{Clean sliced $W_2$}&\multicolumn{2}{c}{$D_{99}$}\\
\cmidrule(lr){2-3}\cmidrule(lr){4-5}
$r$ & Fixed & Recalibrated & Fixed & Recalibrated\\
\midrule
1 & $0.3896\,{\scriptstyle\pm0.0072}$ & $\mathbf{0.1239}\,{\scriptstyle\pm0.0132}$ & $\mathbf{0.373}\,{\scriptstyle\pm0.020}$ & $1.986\,{\scriptstyle\pm0.133}$\\
2 & $0.3151\,{\scriptstyle\pm0.0065}$ & $\mathbf{0.1257}\,{\scriptstyle\pm0.0116}$ & $\mathbf{0.354}\,{\scriptstyle\pm0.024}$ & $1.656\,{\scriptstyle\pm0.139}$\\
4 & $0.2309\,{\scriptstyle\pm0.0094}$ & $\mathbf{0.1271}\,{\scriptstyle\pm0.0112}$ & $\mathbf{0.419}\,{\scriptstyle\pm0.033}$ & $1.468\,{\scriptstyle\pm0.136}$\\
8 & $0.1712\,{\scriptstyle\pm0.0093}$ & $\mathbf{0.1232}\,{\scriptstyle\pm0.0056}$ & $\mathbf{0.517}\,{\scriptstyle\pm0.028}$ & $1.237\,{\scriptstyle\pm0.116}$\\
127 & $0.1577\,{\scriptstyle\pm0.0082}$ & $0.1577\,{\scriptstyle\pm0.0082}$ & $0.880\,{\scriptstyle\pm0.079}$ & $0.880\,{\scriptstyle\pm0.079}$\\
\bottomrule
\end{tabular}
\end{ntable}

At $k=128$ and $r=8$, recalibration raises the ratio of terminal forward to training mean squared spectral norm from $0.125$ to $0.888$. This is a finite-time measurement. Clean error falls by $28.0\%$ (paired difference $-0.0480$, exploratory $95\%$ $t$-interval $[-0.0818,-0.0141]$), while $D_{99}$ more than doubles. The recalibrated $r=8$ fit beats full interaction on clean error in all five draws, although the shorter recalibrated ranges have similar means. At $k=16,32,64$ the paired intervals for recalibration at $r=8$ all include zero. At $k=8$, where full interaction has $r=7$, the mean at $r=4$ changes from $0.0687$ to $0.0688$. With $192$ pairs per draw the tail quantile depends on very few observations.
\section{CONCLUSION}

T-DBM is overdamped Langevin dynamics for an explicit Coulomb-plus-confinement Hamiltonian on a capped and floored Weyl chamber.
It gives an explicit Gibbs law, an analytic singular score and non-attainment of collision strata. Exponential convergence to equilibrium bounds the initialisation term in the continuous reverse error estimate when sampling starts from the Gibbs law.
Fixing the barrier exponents is a structural prior; Theorem~\ref{thm:crossover} quantifies its bias--variance trade-off in a restricted parametric family.
The experiments show sample-efficiency gains in some regimes and reversals in others.
The implicit reverse step guarantees feasibility throughout sampling and bounds the relative change in spectral gaps caused by a one-step score error, even near collisions.
The $r$-adjacent formulation preserves both guarantees while allowing a banded Newton solve. The range sweep shows that restricting interactions can substantially reduce sampling time within T-DBM.
With identical clean spectra, the implicit barrier substantially reduces relative gap changes under matched one-step perturbations.
At $k=128$ and $r=8$, range-specific calibration improves distributional accuracy but increases sensitivity to residual errors.
Future work includes sampling the eigenframe and closing the gap between the parametric theory and learned residual estimation.

\appendix
\section*{Appendix}
\setcounter{theorem}{0}
\renewcommand{\thetheorem}{A.\arabic{theorem}}
\renewcommand{\theHtheorem}{A.\arabic{theorem}}
These appendices give complete, self-contained proofs of every claim in the main text, together with additional experimental detail.
The goal is that a reader comfortable with It\^o calculus and elementary Markov-process theory can check the arguments line by line without consulting external notes, beyond the classical polarity of BESQ$(\delta)$ for $\delta\ge 2$, Girsanov's theorem and interior parabolic regularity.

\section{GENERATOR, NOTATION, AND STANDING CONVENTIONS}
\label{app:notation}

\paragraph{State and gaps.}
Write $z=(\lambda,c)\in\R^{k+1}$ with $\lambda=(\lambda_1,\ldots,\lambda_k)$ ordered decreasingly on the event $\{z\in\Ccap\}$.
The $k+1$ linear gap forms are~\eqref{eq:gaps}.
Each face of $\partial\Ccap$ is the zero set of one gap; a corner is the simultaneous zero set of two or more gaps.

\paragraph{Hamiltonian derivatives.}
Differentiating~\eqref{eq:H} on $\Ccap$ gives
\begin{align}
\partial_{\lambda_i}H
&=
-\sum_{j\neq i}\frac{1}{\lambda_i-\lambda_j}
+\frac{\delta_{i1}}{c-\lambda_1}
-\frac{\delta_{ik}}{\lambda_k-\eta_0}
+\frac{\beta}{\alpha}\lambda_i,
\label{eq:dHlam}\\
\partial_c H
&=
-\frac{1}{c-\lambda_1}
+\frac{2\kappa}{\sigma_c^2}(c-c^\star).
\label{eq:dHc}
\end{align}
The identity $f=-A\nabla H$ is then a direct matrix-vector product and reproduces~\eqref{eq:dlam}--\eqref{eq:dc}.
In particular the ceiling computation is
\[
-A_{cc}\,\partial_c H
=
-\frac{\sigma_c^2}{2}
\Biggl(
-\frac{1}{c-\lambda_1}
+\frac{2\kappa}{\sigma_c^2}(c-c^\star)
\Biggr)
=
-\kappa(c-c^\star)
+\frac{\sigma_c^2/2}{c-\lambda_1},
\]
which matches~\eqref{eq:dc} exactly.
The same check holds for each Coulomb term and for the floor.

\paragraph{Generator.}
For $u\in C^2(\Ccap)$,
\begin{equation}
\mathcal{L}u
=
\sum_{i=1}^k f_i\,\partial_{\lambda_i}u
+f_c\,\partial_c u
+\alpha\sum_{i=1}^k\partial_{\lambda_i}^2 u
+\frac{\sigma_c^2}{2}\,\partial_c^2 u.
\label{eq:gen}
\end{equation}
The noise convention $\sqrt{2A}\,dW$ is paired with this generator: the It\^o correction is $\tr(A\nabla^2 u)$.
All proofs use~\eqref{eq:gen}.

\paragraph{Singular factorisation.}
Write
\begin{equation}
h(z)
=
\Biggl(\prod_{1\le i<j\le k}(\lambda_i-\lambda_j)\Biggr)
(c-\lambda_1)(\lambda_k-\eta_0),
\label{eq:h}
\end{equation}
so that the singular part of $H$ is $-\log h$ and $\nabla\log h=-\nabla\Ubar$.
The SDE can equivalently be written
\begin{equation}
dz
=
A\nabla\log h(z)\,dt
+b_0(z)\,dt
+\sqrt{2A}\,dW,
\label{eq:split}
\end{equation}
where $b_0$ collects the globally Lipschitz confinement forces
$(b_0(z))_i=-\beta\lambda_i$ and $(b_0(z))_c=-\kappa(c-c^\star)$.

\paragraph{Whitening.}
Set $y=A^{-1/2}z$.
Explicitly,
$y_i=\alpha^{-1/2}\lambda_i$ for $1\le i\le k$ and
$y_c=\sqrt{2}\,\sigma_c^{-1}c$.
Under this linear change the diffusion covariance becomes $2I_{k+1}$.
Each gap $X_\ell$ is an affine function of $z$, hence an affine function of $y$:
\begin{align}
X_0
&=
c-\lambda_1
=
\frac{\sigma_c}{\sqrt{2}}\,y_c
-\sqrt{\alpha}\,y_1,
\label{eq:X0y}\\
X_i
&=
\lambda_i-\lambda_{i+1}
=
\sqrt{\alpha}\,(y_i-y_{i+1}),
\label{eq:Xiy}\\
X_k
&=
\lambda_k-\eta_0
=
\sqrt{\alpha}\,y_k-\eta_0.
\label{eq:Xky}
\end{align}
Consequently every vanishing factor of $h$ remains a linear form in the whitened coordinate $U$ used below, and Euler's identity applies without change.
This is the only property of $A$ required by the cluster argument; $A$ need not be a multiple of the identity.

\section{PROOF OF THEOREM~\ref{thm:local}: LOCAL WELL-POSEDNESS}
\label{app:wellposed}

\begin{proof}[Proof of Theorem~\ref{thm:local}]
Fix $z(0)\in\Ccap$.
Let $K_n$ be the compact exhaustion
\[
K_n
=
\bigl\{
z\in\Ccap:\
\min_\ell X_\ell(z)\ge n^{-1},\
\|z\|\le n
\bigr\}.
\]
On a neighbourhood of $K_n$ every denominator in~\eqref{eq:dlam}--\eqref{eq:dc} is bounded below by $(2n)^{-1}$, so the drift $f$ is $C^\infty$ (in particular locally Lipschitz) and bounded on $K_n$.
The diffusion matrix $\sqrt{2A}$ is constant.
Standard strong-existence theory for SDEs with locally Lipschitz coefficients \citep[Ch.~IX]{revuz1999} yields a unique strong solution up to the first exit time $\tau_n$ of $K_n$.
The sequence $\tau_n$ is nondecreasing.
The maximal solution is therefore defined and unique up to the lifetime $\tau=\lim_n\tau_n$. If $\tau<\infty$, the path leaves every compact subset of $\Ccap$ before $\tau$.
Non-explosion of $\|z\|$ is postponed to Appendix~\ref{app:explosion}; non-hitting of $\partial\Ccap$ is Theorem~\ref{thm:nonhit}.
\end{proof}

\section{PROOF OF LEMMA~\ref{lem:cluster} AND THEOREM~\ref{thm:nonhit}}
\label{app:cluster}

This appendix is the core argument.
We first describe boundary strata, then whiten, then isolate the homogeneous singular factor of a cluster, then compute the It\^o dynamics of the squared normal radius, then count dimensions, then remove the bounded perturbation by Girsanov, and finally exclude explosion.

\paragraph{Alternative application of the polyhedral criterion.}
Set $D_0=(2A)^{1/2}$ and $x=D_0^{-1}(z-z_\circ)$ with $z_\circ=\eta_0\mathbf 1$. The noise is standard Brownian motion and the drift is $-\nabla_x[H(z_\circ+D_0x)/2]$. Every retained gap is $b^\top x$ for a nonzero $b$; for the ceiling it is $\sigma_c x_{k+1}-\sqrt{2\alpha}\,x_1$. With $u=b^\top x/\|b\|$, the corresponding potential is $-\tfrac12\log u$ up to a constant. Thus the active factors satisfy $\int_{0+}\exp(2\phi(u))\,du=\infty$ in the notation of \citet{lepingle2010}. Non-adjacent gaps impose redundant inequalities. The separable quadratic confinement also fits equation~(2.3) there: use the implied inequalities $x_i>0$, extend each coordinate quadratic by $+\infty$ on $x_i<0$, and combine the last eigenvalue's quadratic with the floor logarithm. This leaves the open chamber unchanged and preserves divergence of the floor integral. The resulting univariate potentials are convex and lower semicontinuous, and smooth on the positive half-line. Theorems~3.1 and~4.1 there exclude intersections and individual faces. From an interior start there is consequently no reflection term, and local uniqueness identifies the solution with our diffusion.

\subsection{Boundary strata and localisation}

Let $\tau_\partial$ denote the maximal lifetime $\tau$ of Theorem~\ref{thm:local}.
On $\{\tau_\partial<\infty\}$ the path is bounded and has a limit on $\partial\Ccap$ as $t\uparrow\tau_\partial$; Appendix~\ref{app:range} proves this for all interaction ranges, including the full model. The set of gaps that vanish at this limit forms one or more connected blocks in the ordered chain
\[
c\ \big|\ \lambda_1\ \big|\ \lambda_2\ \big|\ \cdots\ \big|\ \lambda_k\ \big|\ \eta_0.
\]
Two gaps are adjacent if they share a coordinate.
A \emph{connected cluster} $C$ is a maximal connected block of vanishing gaps.

It is important that the argument be run on the \emph{whole} set of gaps that vanish, and not on one cluster at a time. Nothing prevents two or more disconnected clusters from collapsing at the same instant---for instance $\lambda_1=\lambda_2$ simultaneously with $\lambda_3=\lambda_4$---and a localisation that bounds all gaps outside a single chosen cluster away from zero is then vacuous, because the gaps of the other collapsing clusters violate it. We therefore fix a boundary stratum and decompose it.

Let $\mathcal{G}\subseteq\{0,1,\ldots,k\}$ be a nonempty set of gap indices and let $S=S_{\mathcal{G}}$ be the stratum on which exactly the gaps in $\mathcal{G}$ vanish. Decompose $\mathcal{G}$ into its maximal connected blocks,
\[
\mathcal{G}=\mathcal{G}_{C_1}\sqcup\cdots\sqcup\mathcal{G}_{C_r},
\qquad r\ge1,
\]
so that no gap in $\mathcal{G}_{C_a}$ shares a coordinate with a gap in $\mathcal{G}_{C_b}$ for $a\neq b$.
Localise on the patches
\[
D_m=\{z:\|z\|<m,\ X_\ell(z)>1/m\ \text{for all }\ell\notin\mathcal G\},\qquad m\in\mathbb N.
\]
Each point of $S$ belongs to some $D_m$, though a single lower bound need not hold on all of $S$.
Stop on leaving $D_m$. Every nonvanishing pair or wall factor contains an inactive gap in its sum, so its reciprocal is bounded by $m$ there.
Since there are finitely many subsets $\mathcal{G}$, and $\tau_\partial<\infty$ forces the vanishing set at $\tau_\partial$ to be one of them, it suffices to exclude each stratum separately.
We use $S$ for the full stratum, indexed by $\mathcal G$, and $C_a$ for its connected clusters. A subscript $S$ refers to the joint calculation, while $C$ denotes a single generic cluster.

\subsection{Collision manifold in whitened coordinates}

Recall $y=A^{-1/2}z$.
Let $E_S$ be the affine subspace of $y$-space on which every gap in $\mathcal{G}$ vanishes, and let $P_S$ be the orthogonal projection onto the Euclidean normal space $E_S^\perp:=(E_S-E_S)^\perp$.
Fix any origin $y_S\in E_S$ and set
\[
U=P_S(y-y_S)\in E_S^\perp.
\]
Then $U=0$ if and only if all gaps indexed by $\mathcal{G}$ vanish.
Write $d_S=\dim E_S^\perp$ for the codimension of the collision manifold.

Because the map $z\mapsto y$ is linear and invertible, a collision in $z$ occurs if and only if a collision occurs in $y$.
The diffusion of $y$ is
$dy=A^{-1/2}f(z)\,dt+\sqrt{2}\,dB$,
with $B$ a standard Brownian motion in $\R^{k+1}$.
Restricting to the normal coordinates,
\begin{equation}
dU
=
P_S A^{-1/2}f(z)\,dt
+\sqrt{2}\,dB^{(d_S)},
\label{eq:dU}
\end{equation}
where $B^{(d_S)}$ is standard Brownian motion in $E_S^\perp\cong\R^{d_S}$.

\subsection{Homogeneous singular factor}

Let $h_S(U)$ be the product of exactly those transformed linear gap factors that vanish on $E_S$.
By~\eqref{eq:X0y}--\eqref{eq:Xky} each such factor is a linear form $\ell_r(U)$ (an additive constant is absorbed into the choice of origin on $E_S$, or vanishes identically on $E_S$).
Hence $h_S$ is homogeneous of degree $M_S$, defined as the number of singular \emph{factors of $h$} that vanish on $E_S$. This is not the same as $|\mathcal{G}|$, the number of vanishing chain gaps, and the distinction matters: $h$ contains a Coulomb factor $\lambda_i-\lambda_j$ for every pair $i<j$, not only for adjacent pairs, so a cluster of $m$ eigenvalues contributes $\binom{m}{2}$ vanishing factors while only $m-1$ chain gaps vanish. The set $\mathcal{G}$ determines \emph{which} stratum is active; $M_S$ counts the factors that vanish on it, and is computed stratum by stratum in the dimension count below. With that reading,
\[
h_S(\gamma U)=\gamma^{M_S}h_S(U),\qquad\gamma>0.
\]
Euler's theorem for homogeneous functions yields the identity
\begin{equation}
U\cdot\nabla\log h_S(U)=M_S
\qquad\text{on }\{h_S\neq 0\}.
\label{eq:euler}
\end{equation}

We now identify the singular part of the normal drift.
From~\eqref{eq:split}, the singular drift of $z$ is $A\nabla\log h(z)$.
The corresponding singular drift of $y$ is
\[
A^{-1/2}A\nabla_z\log h
=
A^{1/2}\nabla_z\log h
=
\nabla_y\log \tilde h(y),
\]
where $\tilde h$ is $h$ written in $y$-coordinates (the gradient transforms as a Euclidean gradient after whitening because $A^{1/2}$ is the Jacobian).
Localisation bounds every factor of $\tilde h$ that does not vanish on $E_S$, so
\[
\nabla_y\log \tilde h
=
\nabla_y\log h_S
+
\text{(bounded field)}.
\]
Projecting onto $E_S^\perp$ and using that $\log h_S$ depends only on the normal coordinate $U$,
\[
P_S\nabla_y\log \tilde h
=
\nabla_U\log h_S(U)
+
\text{(bounded field)}.
\]
Confinement $b_0$ is linear, hence bounded on the localised region.
We conclude that the stopped normal dynamics take the form
\begin{equation}
dU
=
\nabla\log h_S(U)\,dt
+b_S(t)\,dt
+\sqrt{2}\,dB^{(d_S)},
\label{eq:dU2}
\end{equation}
where $b_S$ is a bounded adapted drift on the localisation and may depend on the tangential coordinates.

\subsection{Squared-radius dynamics}

Set $R=\|U\|^2/2$.
It\^o's formula in $d_S$ dimensions with diffusion $\sqrt{2}\,dB^{(d_S)}$ gives
\begin{align*}
dR
&=
U\cdot dU
+\tfrac12\sum_{a=1}^{d_S}d\bigl\langle U_a,U_a\bigr\rangle\\
&=
U\cdot\nabla\log h_S(U)\,dt
+U\cdot b_S(t)\,dt
+\sqrt{2}\,U\cdot dB^{(d_S)}
+\tfrac12\cdot d_S\cdot 2\,dt.
\end{align*}
The last term is $d_S\,dt$ because each coordinate of $U$ has quadratic variation $2\,dt$.
Euler's identity~\eqref{eq:euler} replaces the first drift by $M_S$.
The radial martingale has quadratic variation
\[
d\Bigl\langle\int\sqrt{2}\,U\cdot dB^{(d_S)}\Bigr\rangle
=
2\|U\|^2\,dt
=
4R\,dt,
\]
so there exists a scalar Brownian motion $B$ with
$\sqrt{2}\,U\cdot dB^{(d_S)}=2\sqrt{R}\,dB$.
Combining these identities,
\begin{equation}
dR
=
\bigl(\delta_S + U\cdot b_S(t)\bigr)\,dt
+2\sqrt{R}\,dB,
\qquad
\delta_S=d_S+M_S.
\label{eq:dR}
\end{equation}
On a neighbourhood of the stratum small enough that $\|U\|\le r_0$, the perturbation satisfies
$|U\cdot b_S(t)|\le\|b_S\|_\infty\|U\|=\|b_S\|_\infty\sqrt{2R}$.
This is the statement of Lemma~\ref{lem:cluster}.

\subsection{Dimension count}

We compute $(d_C,M_C)$ in the three geometries.

\paragraph{Interior cluster of $m\ge 2$ eigenvalues.}
The colliding coordinates may be translated together without leaving the stratum, so the tangent space contains the diagonal direction $(1,\ldots,1)$ in those $m$ coordinates.
The normal space therefore has dimension $d_C=m-1$.
The vanishing gaps are the $\binom{m}{2}$ pairwise differences among the $m$ eigenvalues, so $M_C=\binom{m}{2}$.
Hence
\[
\delta_C
=
(m-1)+\binom{m}{2}
=
\frac{(m-1)(m+2)}{2}.
\]
The minimum over $m\ge 2$ is $2$, attained at $m=2$ (a simple crossing face).

\paragraph{Ceiling cluster containing $c$ and $m\ge 1$ eigenvalues.}
The stratum is defined by $m$ independent equalities $c=\lambda_{j_1}=\cdots=\lambda_{j_m}$, hence $d_C=m$.
The vanishing factors are the $\binom{m}{2}$ pairwise eigenvalue gaps together with the single ceiling gap $c-\lambda_1$, so $M_C=\binom{m}{2}+1$.
Hence
\[
\delta_C
=
m+\binom{m}{2}+1
=
\frac{m(m+1)}{2}+1.
\]
The minimum over $m\ge 1$ is $2$, attained at $m=1$ (the simple ceiling face $\{c=\lambda_1\}$).

\paragraph{Floor cluster containing $m\ge 1$ eigenvalues.}
The floor $\eta_0$ is a fixed wall, not a coordinate.
The $m$ colliding eigenvalues are pinned to $\eta_0$, which removes the common translation direction that an interior cluster would have enjoyed.
Thus $d_C=m$.
The vanishing factors are the $\binom{m}{2}$ pairwise gaps together with the floor gap $\lambda_k-\eta_0$, so again $M_C=\binom{m}{2}+1$ and $\delta_C=m(m+1)/2+1\ge 2$.

\paragraph{Cluster containing both walls.}
A connected cluster that contains the ceiling gap $c-\lambda_1$ and the floor gap $\lambda_k-\eta_0$ must, by connectivity along the chain, contain every intermediate gap, hence all $k$ eigenvalues; the stratum is the single point $z_\circ=(\eta_0,\ldots,\eta_0)$. All $k+1$ coordinates are pinned, so $d_C=k+1$, and every factor of $h$ vanishes, so $M_C=\binom{k}{2}+2=p$. Hence
\[
\delta_C=(k+1)+\binom{k}{2}+2=\frac{k(k+1)}{2}+3\ \ge\ 4 .
\]
This is the chamber vertex.

\paragraph{Several disjoint clusters.}
Let the active gaps of $S$ form $r\ge2$ clusters $C_1,\ldots,C_r$. Distinct clusters involve disjoint sets of coordinates, so their normal spaces are mutually orthogonal in whitened coordinates and
\[
E_S^{\perp}=\bigoplus_{a=1}^{r}E_{C_a}^{\perp},
\qquad
d_S=\sum_{a=1}^{r}d_{C_a},
\qquad
U=(U_{C_1},\ldots,U_{C_r}).
\]
The vanishing part of the barrier factorises accordingly, $h_S(U)=\prod_{a}h_{C_a}(U_{C_a})$, because each singular factor involves coordinates of one cluster only. Each $h_{C_a}$ is homogeneous of degree $M_{C_a}$ in its own block, so the product is homogeneous of degree $\sum_aM_{C_a}$ under the joint scaling $U\mapsto sU$, and Euler's identity applies to $h_S$ on $E_S^{\perp}$ exactly as in the single-cluster case. The squared-radius computation of the previous subsections is unchanged with $R=\|U\|^2/2$, and yields
\[
\delta_S=d_S+M_S=\sum_{a=1}^{r}\bigl(d_{C_a}+M_{C_a}\bigr)=\sum_{a=1}^{r}\delta_{C_a}.
\]
Since each $\delta_{C_a}\ge2$, any stratum with $r\ge2$ satisfies $\delta_S\ge4$. Simultaneous collisions of disconnected clusters are thus \emph{strictly} further from being attainable than the single collisions, and no separate argument is required for them.

In all cases $\delta_S\ge 2$, with equality only on simple faces, which are precisely the strata with $r=1$ and $(m,\text{wall})$ minimal.
This is Table~\ref{tab:dim}.

\subsection{Removal of the bounded perturbation}

Stop additionally before $R$ exceeds a small fixed radius $r_0^2/2$, so that the process remains in the localisation on which $b_S$ is bounded.
The normal SDE~\eqref{eq:dU2} then has constant nondegenerate diffusion and bounded additional drift.
Novikov's condition holds on every finite stopped interval:
\[
\E\exp\Biggl(\tfrac12\int_0^{T\wedge\tau_{\mathrm{loc}}}\|b_S\|^2\,ds\Biggr)
\le
\exp\bigl(\tfrac12 T\|b_S\|_\infty^2\bigr)
<\infty.
\]
Girsanov's theorem therefore yields mutual absolute continuity between the law of the stopped perturbed process and the law of the stopped singular reference diffusion with $b_S\equiv 0$.

For the reference process,~\eqref{eq:dR} reduces to
$dR=\delta_S\,dt+2\sqrt{R}\,dB$,
which is the squared Bessel SDE of dimension $\delta_S$ (in the It\^o convention of \citealt{revuz1999}, BESQ$(\delta)$ satisfies $d\rho=\delta\,dt+2\sqrt{\rho}\,dB$).
If $\delta_S\ge 2$ and $R_0>0$, the origin is polar: $\Pbb(\exists t<\infty:R_t=0)=0$ \citep[Ch.~XI]{revuz1999}.
Absolute continuity preserves polar sets of the stopped processes.
Therefore the event of reaching $R=0$ before the localisation time has probability zero under both laws.

A countable exhaustion by the patches $D_m$ and time horizons $T=N$ rules out every finite-time collision on a fixed stratum. The path may enter a neighbourhood only after time zero, so the argument is applied from every rational time at which the path lies inside it with $R>0$; a path with a limit on the stratum stays inside from some rational time on. There are $2^{k+1}-1$ nonempty strata, finitely many, and on $\{\tau_\partial<\infty\}$ the vanishing set at $\tau_\partial$ is one of them; a union bound over strata therefore gives $\Pbb(\tau_\partial<\infty)=0$.
Boundedness before $\tau_\partial$ is supplied independently by Lemma~\ref{lem:expl}, whose Lyapunov function is regular up to the boundary, so the two ingredients do not depend on one another.

\subsection{Why mixed terms do not need to cancel}

An isolated gap $X$ has generator contribution of BES$(2)$ type.
At a corner, expanding $\mathcal{L}\log(X_i X_j)$ produces the mixed term $2A(\nabla X_i,\nabla X_j)/(X_i X_j)$.
For adjacent gaps this inner product need not vanish (e.g.\ $X_0=c-\lambda_1$ and $X_1=\lambda_1-\lambda_2$ share $\lambda_1$).
A global logarithmic Lyapunov function must dominate these terms; a cluster argument does not.
The object $R$ measures joint Euclidean distance to the whole stratum, and Euler's identity converts the entire singular gradient into the single number $M_S$, independently of mixed-term algebra.

\section{NON-EXPLOSION}
\label{app:explosion}

The bound below is stated for a Lyapunov function that is regular \emph{uniformly up to $\partial\Ccap$}, so that no constant depending on the distance to a wall enters. A quadratic centred at the origin would control the wall forces only on regions $\{\min_\ell X_\ell\ge\varepsilon\}$, with a constant that blows up as $\varepsilon\downarrow0$; centring at the chamber vertex removes this restriction.

Recall $A=\diag(\alpha,\ldots,\alpha,\sigma_c^2/2)$ and fix the chamber vertex
\begin{equation}
z_\circ=(\eta_0,\ldots,\eta_0,\eta_0)\in\R^{k+1},
\qquad
w:=z-z_\circ .
\end{equation}

\begin{lemma}[Euler identity for the barrier]
\label{lem:euler}
Each of the $p=\binom{k}{2}+2$ singular factors of $h$ is a linear form in $w$ with no constant term:
$\lambda_i-\lambda_j=w_i-w_j$, $c-\lambda_1=w_c-w_1$ and $\lambda_k-\eta_0=w_k$. Hence $h$ is homogeneous of degree $p$ in $w$ and
\begin{equation}
w^\top\nabla\log h(z)=p
\qquad\text{for every }z\in\Ccap .
\label{eq:eulervertex}
\end{equation}
\end{lemma}

\begin{proof}
Homogeneity is immediate from the displayed identities, since a product of $p$ linear forms satisfies $h(sw)=s^{p}h(w)$ for $s>0$. Euler's identity for a homogeneous function gives $w^\top\nabla h=p\,h$, and $h>0$ on $\Ccap$ allows division.
\end{proof}

\begin{lemma}[Global Foster--Lyapunov bound]
\label{lem:expl}
Let
\begin{equation}
V(z)=1+\bigl\|A^{-1/2}w\bigr\|^{2}=1+w^\top A^{-1}w .
\label{eq:Vdef}
\end{equation}
Then for every $z\in\Ccap$,
\begin{equation}
\mathcal{L}V(z)=2(k+1)+2p-2\,w^\top\nabla U_{\mathrm{conf}}(z),
\label{eq:LVexact}
\end{equation}
and there are constants $C<\infty$ and $c_2>0$, depending only on $k,\alpha,\beta,\kappa,\sigma_c,\eta_0,c^\star$ and \emph{not} on the distance to $\partial\Ccap$, with
\begin{equation}
\mathcal{L}V\le C-c_2\,V
\qquad\text{on }\Ccap .
\label{eq:LVdrift}
\end{equation}
Consequently the maximal solution does not escape to infinity in finite time. Once Theorem~\ref{thm:nonhit} is proved, $\sup_{t\le T}\E[V(z_t)]<\infty$ for every $T$.
\end{lemma}

\begin{proof}
From~\eqref{eq:Vdef}, $\nabla V=2A^{-1}w$ and $\nabla^2V=2A^{-1}$, so $\tr(A\nabla^2V)=2\tr(I_{k+1})=2(k+1)$. With $f=-A\nabla H$ the first-order term is
\[
f^\top\nabla V=-2(\nabla H)^\top w .
\]
Writing $H=-\log h+U_{\mathrm{conf}}$ and applying Lemma~\ref{lem:euler},
\[
-2(\nabla H)^\top w=2\,w^\top\nabla\log h-2\,w^\top\nabla U_{\mathrm{conf}}=2p-2\,w^\top\nabla U_{\mathrm{conf}},
\]
which with the It\^o term gives~\eqref{eq:LVexact}. The singular drift cancels exactly rather than being bounded, which is the reason for centring at $z_\circ$.

For~\eqref{eq:LVdrift}, use $\partial_{\lambda_i}U_{\mathrm{conf}}=(\beta/\alpha)\lambda_i$ and $\partial_cU_{\mathrm{conf}}=(2\kappa/\sigma_c^2)(c-c^\star)$. On $\Ccap$ we have $w_i=\lambda_i-\eta_0\ge0$, so
\[
\frac{\beta}{\alpha}\sum_i\lambda_i w_i=\frac{\beta}{\alpha}\sum_i\bigl(w_i^2+\eta_0w_i\bigr)\ \ge\ \frac{\beta}{\alpha}\sum_iw_i^{2},
\]
and, completing the square in the ceiling coordinate,
\[
\frac{2\kappa}{\sigma_c^2}w_c\bigl(w_c-(c^\star-\eta_0)\bigr)
\ \ge\
\frac{\kappa}{\sigma_c^2}w_c^{2}-\frac{\kappa}{\sigma_c^2}(c^\star-\eta_0)^{2}.
\]
Hence $w^\top\nabla U_{\mathrm{conf}}\ge c_1\|w\|^2-m$ with $c_1=\min\{\beta/\alpha,\ \kappa/\sigma_c^2\}>0$ and $m=(\kappa/\sigma_c^2)(c^\star-\eta_0)^2$. Since $\|w\|^2\ge\min\{\alpha,\sigma_c^2/2\}\,(V-1)$, substituting into~\eqref{eq:LVexact} gives~\eqref{eq:LVdrift} with $c_2=2c_1\min\{\alpha,\sigma_c^2/2\}$ and $C=2(k+1)+2p+2m+c_2$.

Finally, let $\sigma_n$ be the first time before $\tau$ at which $V(z_t)\ge n$, and let $\tau_m$ be the exit times from the compact exhaustion of Appendix~\ref{app:wellposed}. Dynkin's formula applied to $e^{c_2t}V$ on $[0,t\wedge\sigma_n\wedge\tau_m]$, where all coefficients are bounded, yields $\E[V(z_{t\wedge\sigma_n\wedge\tau_m})]\le e^{c_2t}(V(z_0)+C/c_2)$, uniformly in $n$ and $m$. Markov's inequality, followed by $m\to\infty$, gives $\Pbb[\sigma_n\le T,\ \sigma_n<\tau]\le e^{c_2T}(V(z_0)+C/c_2)/n\to0$, so the path is almost surely bounded on $[0,T]\cap[0,\tau)$. If $\tau=\infty$ almost surely, the same formula and Fatou's lemma bound $\E[V(z_t)]$.
\end{proof}

\begin{remark}[What Lemma~\ref{lem:expl} does and does not give]
\label{rem:scope}
The two ways a maximal solution can fail to be global must be kept apart.
\emph{Escape to spatial infinity} is what Lemma~\ref{lem:expl} excludes, and it does so on its own: $V$ is regular up to $\partial\Ccap$, the drift bound~\eqref{eq:LVdrift} holds everywhere on $\Ccap$, and no appeal to non-hitting enters, so the explosion time $\tau_\infty=\lim_n\inf\{t:V(z_t)\ge n\}$ is a.s.\ infinite.
\emph{Exit through the boundary} is a different event: the maximal solution is a priori defined only up to its lifetime $\tau_\partial$, which Lemma~\ref{lem:expl} does not bound, because $V$ is finite on $\partial\Ccap$ and gives no information there.
Lemma~\ref{lem:expl} therefore yields a solution that is global \emph{on $[0,\tau_\partial)$}. Globality on $[0,\infty)$ follows only once Appendix~\ref{app:cluster} shows $\Pbb(\tau_\partial<\infty)=0$, and that argument in turn uses Lemma~\ref{lem:expl} only for boundedness before $\tau_\partial$, never through non-hitting itself. The two results are thus combined without circularity, each supplying what the other lacks.
\end{remark}

This completes the proof of Theorem~\ref{thm:nonhit}.

\section{PROOF OF THEOREM~\ref{thm:gibbs}: INVARIANT, UNIQUENESS, RECURRENCE}
\label{app:gibbs}

\subsection{Normalisability}

The density $e^{-H}$ on $\Ccap$ factors as
\[
e^{-H}
=
h(z)\,
\exp\Biggl(
-\frac{\beta}{2\alpha}\sum_i\lambda_i^2
-\frac{\kappa}{\sigma_c^2}(c-c^\star)^2
\Biggr).
\]
Quadratic confinement implies Gaussian tails in every coordinate, so the only possible obstruction to $Z<\infty$ is the behaviour of $h$ near $\partial\Ccap$.
Near an isolated face the integrand behaves as a single linear factor $X_\ell$ times a bounded continuous function; $\int_0^1 x\,dx<\infty$.
Near a corner the integrand behaves as a product of $M_C$ linear forms on a cone of dimension $d_C$.
In polar coordinates of the normal space the integral is comparable to $\int_0 r^{M_C+d_C-1}\,dr=\int_0 r^{\delta_C-1}\,dr$, which converges at $0$ because $\delta_C\ge 2$.
Thus $Z<\infty$.

\subsection{Vanishing flux}

For a constant-diffusion Langevin process the probability current of a density $\rho$ is the vector field
\[
J
=
-A(\nabla H)\,\rho
-A\nabla\rho
=
-A\bigl(\rho\nabla H+\nabla\rho\bigr).
\]
Substituting $\rho=Z^{-1}e^{-H}$ gives $\nabla\rho=-\rho\nabla H$, hence $J\equiv 0$.
The Fokker--Planck equation $\partial_t\rho=-\nabla\cdot J$ therefore admits $\pi$ as a stationary solution.
Equivalently, $\mathcal{L}^* \pi=0$ in the weak sense on $C_c^2(\Ccap)$.
Zero flux inside the chamber does not by itself prove invariance, because it says nothing about the walls. Appendix~\ref{app:balance} completes the argument: it proves detailed balance, and hence invariance, using Theorem~\ref{thm:nonhit}.

\subsection{Uniqueness and Harris recurrence}

The diffusion matrix $2A$ is constant and positive definite, hence the process is uniformly elliptic on $\Ccap$.
The chamber $\Ccap$ is open, nonempty, and connected.
A uniformly elliptic diffusion on a connected open set is irreducible: every nonempty open $U\subset\Ccap$ is charged by $P^t(z,\cdot)$ for every $z\in\Ccap$ and every $t>0$.

The function $V$ of Lemma~\ref{lem:expl} controls spatial infinity uniformly up to $\partial\Ccap$.
It is finite on $\partial\Ccap$, so exit through the boundary is excluded separately, by Theorem~\ref{thm:nonhit}.
The Hamiltonian $H$ does tend to $+\infty$ at $\partial\Ccap$ and at infinity, but $\mathcal{L}H$ contains mixed $1/(X_iX_j)$ terms, so $H$ is not used as a global Foster function.

Existence of $\pi$ is elementary: $Z<\infty$ because $e^{-H}$ is a polynomial times a Gaussian factor. Its invariance is proved in Appendix~\ref{app:balance}.
Uniqueness and Harris recurrence on the open chamber then follow from: (i) conservative non-hitting dynamics (Theorem~\ref{thm:nonhit}); (ii) uniform ellipticity, hence a strong Feller resolvent; (iii) irreducibility on the connected open set $\Ccap$; (iv) tightness from the explicit Gibbs density; see \citet{meyn1993} for the general theory.
We do not claim a single Lyapunov function that diverges both at the walls and at infinity.

\section{PROOF OF PROPOSITION~\ref{prop:reverse}: TIME REVERSAL}
\label{app:reverse}

\subsection{Detailed balance and the reversed path law}\label{app:balance}
Write $D=\Ccap$ and $H=\Ubar+\Uconf$, and let $Z$ be the forward process with an arbitrary initial probability $\mu_0=p_0$ on $D$. Let $\mu_t$ be the law of $Z_t$, $p_t$ its density for $t>0$ and $r_t=p_t/\pi$, so that $s^\star(\cdot,t)=\nabla\log r_t-\nabla\Uconf$. Reverse time is $u=T-t$ and $Y_u=Z_{T-u}$.

Write $B=A:\nabla^2$, $L=\mathcal L$ for the generator~\eqref{eq:gen}, $\psi=\sqrt{\pi}$ and $\mathcal V=(B\psi)/\psi$. All three coefficients $\psi,1/\psi,\mathcal V$ are smooth and bounded on each compact subset of $D$. Since $f=2A\nabla\log \psi$, the generator $L$ and its Lebesgue adjoint satisfy
\begin{equation}
 L\phi=\psi^{-1}(B-\mathcal V)(\psi\phi),\qquad L^*p=\psi (B-\mathcal V)(p/\psi).
\label{eq:conj}
\end{equation}
Indeed $B(\psi\phi)=\psi B\phi+2\nabla \psi^\top A\nabla\phi+\phi B\psi$. Taking the formal adjoint against compactly supported functions gives the second identity. These are interior identities. In particular, they require no integration by parts at a singular wall.

\paragraph{Detailed balance.}
Exhaust $D$ by increasing connected smooth bounded domains $D_n\Subset D$. On $D_n$, kill the process at exit. By \eqref{eq:conj} its semigroup is
\[
 P_s^{(n)}\phi=\psi^{-1}\exp\!\big(s(B-\mathcal V)_{D_n}\big)(\psi\phi),
\]
where the operator on the right has Dirichlet boundary conditions. Indeed both sides solve the same killed backward equation. The Dirichlet heat operator is symmetric in Lebesgue measure and $\mathcal V$ is a bounded real potential there. Thus $P_s^{(n)}$ is symmetric in $L^2(\pi)$, extending killed functions by zero. By Theorem~\ref{thm:nonhit}, each continuous trajectory on a finite interval lies in a compact subset of $D$ almost surely. The exit times therefore tend to infinity. Bounded convergence passes symmetry to $P_s$. Since $P_s1=1$, $\pi$ is invariant, and the stationary process is reversible by detailed balance and the Markov property.

\paragraph{Interior densities.}
Testing It\^o's formula against compactly supported smooth functions gives $\partial_t\mu_t=L^*\mu_t$ in distributions on $(0,\infty)\times D$. Interior parabolic hypoellipticity gives a smooth density there \citep[Theorem~1.1]{hormander1967}. Indeed the constant diffusion fields span space, and the time derivative in the drift supplies the remaining direction. Weak continuity against compactly supported tests identifies this version at every positive time. For positivity, fix $z\in D$ and take $D_n$ containing $z$ with $\mu_0(D_n)>0$. The killed heat kernel is strictly positive in the connected interior by the Dirichlet heat kernel and the bounded Feynman--Kac weight in \eqref{eq:conj}. Its contribution is a lower bound for $\mu_t$. Continuity yields $p_t(z)>0$.

\paragraph{A change of measure on paths.}
Fix $0<\varepsilon<T$, set $S=T-\varepsilon$, and let $\RR$ be the stationary law on $C([0,S],D)$ with coordinate $X$ and natural filtration $\mathcal F_u$. Denote the reversed law on this interval by $\PP_S$. The forward segment $[\varepsilon,T]$ starts from $r_\varepsilon\pi$ with the same transitions as $\RR$. Reversing the segment and using stationarity and reversibility gives
\begin{equation}
 \frac{d\PP_S}{d\RR}=r_\varepsilon(X_S),\qquad
 M_u:=\E_{\RR}[r_\varepsilon(X_S)\mid\mathcal F_u]=r_{T-u}(X_u).
\label{eq:rn}
\end{equation}
For the second equality use $P_{S-u}r_\varepsilon=r_{T-u}$ $\pi$-almost everywhere by symmetry, first for truncated functions and then by monotone convergence. More explicitly, for every bounded test function $\phi$,
\[
 \int_D \phi\,P_{S-u}r_\varepsilon\,d\pi
  = \int_D P_{S-u}\phi\,d\mu_\varepsilon
  = \int_D\phi\,d\mu_{T-u}.
\]
Thus the right side of \eqref{eq:rn} is a continuous version of this martingale. This is a one-sided Doob transform of a reversible reference law \citep{leonard2014}. Its expectation is one by construction, without an exponential moment assumption. In particular no bound on the full score in $L^2(\mu_t)$ enters this step.

\subsection{The reverse equation and the endpoint}\label{app:endpoint}
Since $L^*(\pi r)=\pi Lr$, one has $\partial_t r_t=Lr_t$. Applying It\^o's formula under $\RR$ to \eqref{eq:rn} yields
\[
 dM_u=M_u\big(\sqrt{2A}\,\nabla\log r_{T-u}(X_u)\big)^\top\,dW_u .
\]
Here $M_0=r_T(X_0)$ changes the initial law to $\mu_T$. After that initial tilt, $M_u/M_0$ is a positive true martingale by \eqref{eq:rn}. Girsanov's theorem, localised to $D_n$ if necessary, adds $2A\nabla\log r_{T-u}$ to $f$. Using $f=A\nabla\log\pi$ shows directly that
\[
 f+2A\nabla\log r_t=f+2A(\nabla\log p_t-\nabla\log\pi)
 =-f+2A\nabla\log p_t,
\]
which is~\eqref{eq:reverse} with $t=T-u$. The shifted Brownian motion can equivalently be recovered from the coordinate path by subtracting the drift and multiplying by $(2A)^{-1/2}$. Hence the constructions agree on overlapping intervals. The exact reverse paths never exit $D$. Local Lipschitz continuity on $[0,S]\times\overline D_n$ gives uniqueness up to exit, then uniqueness in law on $[0,S]$ by exhaustion. Letting $S\uparrow T$ gives uniqueness on $[0,T)$, and continuity determines the endpoint.

\paragraph{Absolute integrability up to the data endpoint.}
Continuity already gives $Y_T=Z_0$. To justify the integral equation through $T$, we prove for each compact $K\Subset D$ that
\begin{equation}
 \int_K |\nabla p_t|\,dx\ \le\ C_{K,T}(1+t^{-1/2}),\qquad 0<t\le T .
\label{eq:localgrad}
\end{equation}
Choose $\chi\in C_c^\infty(D)$ equal to one on a neighbourhood of $K$. Put $v_t=p_t/\psi$, $q_t=\chi v_t$, extending the latter by zero. From \eqref{eq:conj}, $\partial_t v_t=(B-\mathcal V)v_t$. The product rule on the full space gives
\[
 (\partial_t-B)q_t=F_t+\nabla\cdot J_t,\qquad
 F_t=(B\chi-\chi \mathcal V)v_t,\qquad J_t=-2v_t A\nabla\chi.
\]
The initial trace $q_0=(\chi/\psi)\mu_0$ is a finite measure. Both source terms have uniformly bounded $L^1$ norms since $1/\psi$ is bounded on the cutoff support and $\mu_t$ has mass one. Moreover $J_t$ is supported at a fixed positive distance $a$ from $K$ (or vanishes).

Let $G_t$ be the Gaussian kernel with covariance $2tA$. Duhamel's formula gives
\[
 q_t=G_t*q_0+\int_0^t \left(G_{t-s}*F_s+
              \sum_j\partial_jG_{t-s}*J_{s,j}\right)\,ds.
\]
This follows by testing against the backward heat kernel, or starting at positive time and passing to the weak initial trace. For the gradient on $K$, use $\|\nabla G_s\|_1\le Cs^{-1/2}$ for the first two terms. For the last term use
$\int_{|x|\ge a}|\nabla^2G_s(x)|\,dx\le C s^{-1}\exp(-c a^2/s)$, integrable at zero. Thus \eqref{eq:localgrad} follows from $p_t=\psi q_t$ near $K$ and the local bounds on $\psi$ and $\nabla \psi$.

By Tonelli's theorem, $\E\int_0^T \mathbf 1_K(Z_t)|\nabla\log p_t(Z_t)|\,dt
=\int_0^T\int_K|\nabla p_t|\,dx\,dt<\infty$. Take $K=\overline D_n$ in turn. Almost surely a single such compact set contains the whole trajectory, and $f$ is bounded there. Thus $-f+2A\nabla\log p_{T-u}$ is absolutely integrable along $Y$. The Brownian motion extends continuously to $T$, and the integral equation passes to the limit. \hfill$\square$

\subsection{Stability for a learned residual}\label{app:GKL}
Fix $S=T-\varepsilon<T$. Let $\QQ_S$ start from $\nu$ and use~\eqref{eq:reverse} with $s_\theta$ in place of $s^\star$. Assume its drift is continuous, locally Lipschitz in space uniformly on compact subsets of $[0,S]\times D$, and the solution stays in $D$ without explosion through $S$. If the right side is finite, then
\begin{equation}
 \KL(\PP_S\Vert\QQ_S)\ \le\ \KL(\mu_T\Vert\nu)
   +\int_\varepsilon^T \E_{\mu_t}\!
       \left\|A^{1/2}(s^\star-s_\theta)(Z_t,t)\right\|^2\,dt .
\label{eq:kl}
\end{equation}
The same upper bound holds for $\KL(\mu_\varepsilon\Vert\mathcal L_{\QQ_S}(X_S))$ by data processing.

\paragraph{Proof of the bound.} Stop both coordinate laws at $\tau_n$, the first exit from $D_n$ capped at $S$, taking $\tau_n=0$ for starts outside $D_n$. First change the learned initial law to $\mu_T$ and then change the drift until $\tau_n$. The common barrier cancels. The Brownian drift shift is
$\xi_u=\sqrt{2A}(s^\star-s_\theta)(X_u,T-u)$ before stopping and zero thereafter. It is bounded for fixed $n$. Girsanov and uniqueness up to exit identify the tilted stopped law with the exact stopped law. The entropy chain rule and the mean-zero stochastic integral under the tilted law give a stopped path divergence at most
\[
 \KL(\mu_T\Vert\nu)+\tfrac12\E_{\PP_S}\int_0^{\tau_n}\|\xi_u\|^2\,du .
\]
Under each law the stopped paths converge uniformly almost surely to the original paths by compact containment. Lower semicontinuity of relative entropy, monotone convergence and $X_u\sim\mu_{T-u}$ under $\PP_S$ give \eqref{eq:kl}. No global Novikov condition is needed. \hfill$\square$

A sufficient growth condition for non-exit is $\|s_\theta(z,t)\|\le C(1+\|z\|)$ uniformly on $D\times[\varepsilon,T]$. Indeed $b^\theta_u-f=2A(\nabla\Uconf+s_\theta)$ is bounded inside each ball, so stopped Girsanov and Theorem~\ref{thm:nonhit} exclude wall hits there. Linear growth preserves the upper bound $L^\theta_u V\le C'(1+V)$ for the quadratic $V$ in~\eqref{eq:LV}. Stopped Gronwall estimates exclude explosion for each start, hence for $\nu$.

\begin{corollary}[Generation error under Gibbs initialisation]\label{cor:gibbsinit}
Under the assumptions of this subsection with $\nu=\pi$ and $\mu_0$ of finite second moment, let $\widehat\mu_\varepsilon$ be the learned reverse law at $S=T-\varepsilon$. Then
\[
\KL(\mu_\varepsilon\Vert\widehat\mu_\varepsilon)
\le \frac{mW_{2,A^{-1}}^2(\mu_0,\pi)}{2(e^{2mT}-1)}
+\int_\varepsilon^T\E_{\mu_t}\|A^{1/2}(s^\star-s_\theta)(Z_t,t)\|^2\,dt .
\]
\end{corollary}
\begin{proof}
Apply data processing to~\eqref{eq:kl} and Theorem~\ref{thm:mix} to its initial divergence. The bound assumes exact Gibbs initialisation and continuous reverse dynamics. It does not bound the error of finite burn-in, reverse discretisation or weighted regression.
\end{proof}

\paragraph{Why finite burn-in is different.}
Let $\nu_b$ be the law after finitely many (at least one) exact implicit forward steps of positive lengths from a fixed interior point, as in Section~\ref{sec:setup}. For unit face exponents and $T>0$, $\KL(\mu_T\Vert\nu_b)=\infty$ even for an empirical start of the continuous process. To see this, fix a chain gap $g$. Lipschitz continuity of the resolvents bounds the last noisy input and output in norm by $C(1+\|\Xi\|)$ for the stacked Gaussian innovations $\Xi$. The directional estimate in the proof of Proposition~\ref{prop:invgap} gives the same bound for $1/g$ at the output, with a step-dependent constant. Hence $\E_{\nu_b}\exp(\delta/g^2)<\infty$ for some $\delta>0$.

In contrast, $\mu_T$ dominates a positive multiple of $\pi$ on any bounded interior region, even one approaching a face. Indeed, put $s=T/2$ and let $P_s$ denote the diffusion semigroup. Taking the two-law limit in Proposition~\ref{prop:discmix} as in Theorem~\ref{thm:mix}, with starts $\pi,\delta_x$, bounds $\KL(\pi\Vert P_s(x,\cdot))$ uniformly for bounded $x$ in the chamber. For a closed interior ball $B$ of positive $\pi$-mass, binary data processing bounds this divergence below by $\pi(B)\log(1/P_s(x,B))-\log 2$. Thus $P_s(x,B)$ is bounded away from zero. By Appendix~\ref{app:balance}, $p_s/\pi$ has a positive minimum on $B$ and $p_T/\pi=P_s(p_s/\pi)$ almost everywhere. On a bounded patch of a simple face the Gibbs density vanishes linearly, so $\E_{\mu_T}g^{-2}=\infty$. Testing the entropy variational inequality with $\min(L,\delta/g^2)$ and letting $L\to\infty$ proves the claim. This rules out substituting $\nu_b$ in~\eqref{eq:kl} to obtain a finite bound. It gives no lower bound on typical sampling error.

\paragraph{On the training target.}
Denoising score matching against $\nabla\log p_{t\mid 0}$ would be justified if $p_{t\mid 0}$ were Gaussian, as in VP/VE SDEs.
It is not, because~\eqref{eq:dlam} contains singular Coulomb and wall forces.
Chamber-coordinate implicit score matching is not used either.
At stationarity the density vanishes linearly at each wall, so $p\,s\cdot n$ has a nonzero limit there and Hyv\"arinen's identity \citep{hyvarinen2005} on $\Ccap$ is biased; a cutoff $\min X>\varepsilon$ only moves that surface.
The residual is therefore learned by the one-step regression~\eqref{eq:target} of Section~\ref{sec:method}, which aligns the unweighted conditional means in the implicit equation and requires neither $p_{t\mid 0}$ nor a divergence term.

\section{PROOF OF PROPOSITION~\ref{prop:spd}: ALGEBRAIC RECONSTRUCTION}
\label{app:spd}

\begin{proof}
Let $x\in\R^d$ and split $x=x_\|+x_\perp$ with $x_\|=V_kV_k^\top x$.
Then
\[
x^\top\Sigma_{\mathrm{gen}}x
=
\sum_{i=1}^k\lambda_i(V_k^\top x)_i^2
+\eta_0\|x_\perp\|^2.
\]
Since $\lambda_i>\eta_0$ on $\Ccap$,
$x^\top\Sigma_{\mathrm{gen}}x\ge\eta_0\|x\|^2$,
with equality for $x$ in the orthogonal complement of the columns of $V_k$.
Thus $\Sigma_{\mathrm{gen}}\succ 0$. Its minimum eigenvalue is $\eta_0$ for $k<d$ and $\lambda_k>\eta_0$ for $k=d$.
On the span of $V_k$ the Rayleigh quotient attains every $\lambda_i$, so the operator norm is $\lambda_1$.
The chamber constraint $\lambda_1<c$ gives $\|\Sigma_{\mathrm{gen}}\|_2<c$.

Given $V_k$, applying $\Sigma_{\mathrm{gen}}$ to a vector costs $O(dk)$.
Forming the dense matrix costs $O(d^2k)$.
Computing $V_k$ itself from a data matrix (thin PCA) costs $O(d^2 k)$ in the naive dense case and is not part of one SDE step.
\end{proof}

\section{WORKED CLUSTER COMPUTATIONS}
\label{app:worked}

To make Appendix~\ref{app:cluster} checkable by hand, we record the two simplest clusters explicitly.

\subsection{Simple crossing $\lambda_1=\lambda_2$}

Take $k\ge 2$ and the face $C=\{\lambda_1=\lambda_2\}$, away from the ceiling and floor.
Whitened coordinates: $y_i=\alpha^{-1/2}\lambda_i$.
The gap is $X_1=\sqrt{\alpha}(y_1-y_2)$, so $M_C=1$.
The normal space is spanned by $(1,-1,0,\ldots)/\sqrt{2}$ in the $(y_1,y_2)$ plane, so $d_C=1$.
Thus $\delta_C=2$.
The squared radius is
$R=\frac14(y_1-y_2)^2=\frac{1}{4\alpha}(\lambda_1-\lambda_2)^2$.
The reference dynamics of $R$ is BESQ$(2)$, whose origin is polar.
This recovers the classical Dyson non-crossing statement for a single pair.

\subsection{Simple ceiling $c=\lambda_1$}

The gap is $X_0=c-\lambda_1=\frac{\sigma_c}{\sqrt{2}}y_c-\sqrt{\alpha}y_1$, so $M_C=1$.
The constraint is one linear equality, so $d_C=1$ and $\delta_C=2$.
With the Langevin pairing $f=-A\nabla H$, the whitened ceiling gap sits at the BESQ$(2)$ threshold rather than BESQ$(1)$, which would be hitting; as Remark~\ref{rem:coeff} notes, this follows from the pairing and not from the particular value $\sigma_c^2/2$.

\subsection{Adjacent corner $c=\lambda_1=\lambda_2$}

Now $m=2$ eigenvalues meet the ceiling.
Then $d_C=2$, $M_C=\binom{2}{2}+1=2$, $\delta_C=4$.
The mixed term $1/[(c-\lambda_1)(\lambda_1-\lambda_2)]$ appears in any expansion of $\mathcal{L}\log(X_0 X_1)$, but it is invisible to $R$, which only sees the joint normal radius.
Polarity of BESQ$(4)$ is even stronger than polarity of BESQ$(2)$.

\section{DISCRETE SCHEME, PROJECTION, AND INVARIANT BIAS}
\label{app:discrete}

\paragraph{Raw Euler--Maruyama.}
Given $z_n=(\lambda^{(n)},c^{(n)})\in\Ccap$ and step $\Delta t$,
\begin{align*}
\lambda_i^{(n+1/2)}
&=
\lambda_i^{(n)}
+f_i(z_n)\Delta t
+\sqrt{2\alpha\Delta t}\,\xi_i^{(n)},\\
c^{(n+1/2)}
&=
c^{(n)}
+f_c(z_n)\Delta t
+\sigma_c\sqrt{\Delta t}\,\xi_c^{(n)},
\end{align*}
with $\xi$ i.i.d.\ standard Gaussian.

\paragraph{Raw exit test.}
Declare a raw exit if any of
$c^{(n+1/2)}\le\lambda_1^{(n+1/2)}$,
$\lambda_i^{(n+1/2)}\le\lambda_{i+1}^{(n+1/2)}$ for some $i$,
or $\lambda_k^{(n+1/2)}\le\eta_0$
holds.
Section~\ref{sec:experiments} does not report per-step rates for this event, because after a projection to distance $\varepsilon$ the next barrier increment is of order $\alpha\Delta t/\varepsilon$ and the rate is dominated by cascades on a few runaway paths; the fraction of paths that blow up is reported instead.

\paragraph{Projection $\Pi_\varepsilon$.}
Set $\varepsilon=10^{-8}$ in all experiments.
Sort $\lambda^{(n+1/2)}$ in decreasing order; replace $\lambda_k$ by $\max(\lambda_k,\eta_0+\varepsilon)$; for $i=k-1,\ldots,1$ replace $\lambda_i$ by $\max(\lambda_i,\lambda_{i+1}+\varepsilon)$; replace $c$ by $\max(c,\lambda_1+\varepsilon)$.
The output $z_{n+1}=\Pi_\varepsilon(z_{n+1/2})$ lies in the closed $\varepsilon$-interior of $\Ccap$.

\paragraph{What is not claimed.}
$\Pi_\varepsilon$ is a convenient safeguard, not a reflected Euler scheme in the sense of \citet{lions1984}, and not a mirror step.
It does not automatically preserve $\pi$.
A reflected or positivity-preserving integrator on the gap vector $(X_0,\ldots,X_k)$ would be a natural improvement; we do not analyse it here.
The experiments in Section~\ref{sec:experiments} use the implicit scheme~\eqref{eq:prox} instead, which is strictly feasible and needs no projection; the explicit scheme recorded here is kept only as the baseline against which that gain is measured.

\subsection{Contraction and reverse transport for the implicit chain}\label{app:transport}

For the continuous reverse transport comparison see \citet[Corollary~3.11]{acreverse}. Here we apply Gaussian shifts before the resolvent to handle unbounded curvature at the walls. Fix the interaction range throughout. In coordinates $x=A^{-1/2}z$, let $V(x)=H(A^{1/2}x)$ with the corresponding retained pairs. Each negative log of a positive affine factor has positive semidefinite Hessian. Hence
\[
\nabla^2 V(x)\succeq\diag(\beta I_k,\kappa)\succeq mI,\qquad m=\min(\beta,\kappa).
\]
For $h>0$, $J_h=(I+h\nabla V)^{-1}$ is defined on all of $\R^{k+1}$ by strict convexity, coercivity and divergence of the proximal objective at the boundary. Subtracting the defining equations and taking their inner product with the output difference gives
$\|J_h(a)-J_h(b)\|\le(1+mh)^{-1}\|a-b\|$.

\begin{proposition}[Two forward laws on an arbitrary grid]\label{prop:discmix}
Evolve two initial laws $\mu_0,\nu_0$ of finite second moment in the chamber by the exact forward update~\eqref{eq:prox} on common positive steps $h_0,\ldots,h_{N-1}$. Write their output laws as $\mu_N^h,\nu_N^h$, and put
\[
P_i=\prod_{j<i}(1+mh_j),\qquad P_0=1,\qquad S_N=\sum_{i=0}^{N-1}h_iP_i^2 .
\]
Then
\[
\begin{aligned}
W_{2,A^{-1}}(\mu_N^h,\nu_N^h)&\le P_N^{-1}W_{2,A^{-1}}(\mu_0,\nu_0),\\
\KL(\mu_N^h\Vert\nu_N^h)&\le (4S_N)^{-1}W_{2,A^{-1}}^2(\mu_0,\nu_0).
\end{aligned}
\]
Both laws evolve on the grid, even when $\nu_0=\pi$. This estimate does not require the discrete kernel to preserve $\pi$.
\end{proposition}
\begin{proof}
Start at fixed whitened points $x,y$. The update is $X_{i+1}=J_{h_i}(X_i+\sqrt{2h_i}\xi_i)$ for independent standard Gaussians. Synchronous innovations and the contraction above give the first estimate after averaging over an optimal coupling.

For the entropy estimate use the same innovations, but add $u_i$ before applying $J_{h_i}$ to the second chain $Y$. Given the past, direct $u_i$ from $Y_i$ toward $X_i$ with length $\min(d_i,a_i)$, where $d_i=\|X_i-Y_i\|$ and $a_i=d_0h_iP_i/S_N$. Take $u_i=0$ at coincidence. Then
\[
P_{i+1}d_{i+1}\le(P_i d_i-P_i a_i)_+,\qquad \sum_i P_i a_i=d_0 .
\]
Thus $Y_N=X_N$. Conditional on the original past, the shifted innovation $\xi_i+u_i/\sqrt{2h_i}$ has divergence $\|u_i\|^2/(4h_i)$ from the standard Gaussian. Conditioning only on the past shifted innovations cannot increase this cost on average, by convexity. The entropy chain rule therefore bounds the divergence of their joint law from independent standard Gaussians by
\[
\sum_i\frac{a_i^2}{4h_i}=\frac{\|x-y\|^2}{4S_N}.
\]
Applying the ordinary chain started at $y$ to these two innovation laws gives the unshifted terminal laws from $x$ and $y$, respectively. Data processing proves the pointwise estimate. Joint convexity of relative entropy and an optimal initial coupling give the stated bound.
\end{proof}

\begin{proof}[Proof of Theorem~\ref{thm:mix}]
Take grids of total length $T$ with mesh tending to zero. Couple to the exact whitened solution $X(t)$ by Brownian increments. Almost surely the path lies in a compact subset of the open chamber on $[0,T]$ by Theorem~\ref{thm:nonhit} (Proposition~\ref{prop:range} for restricted interactions). Thus $g(t)=\nabla V(X(t))$ is uniformly continuous. The exact endpoint of step $i$ satisfies the same resolvent equation with an extra input
$\int_{t_i}^{t_{i+1}}[g(t_{i+1})-g(s)]\,ds$. Nonexpansiveness bounds the terminal error by $T$ times the modulus of continuity of $g$ at the mesh size. This proves weak convergence for each initial law without a global gradient bound.
Now $P_i/e^{mt_i}\to1$ uniformly by summing $\log(1+mh_j)=mh_j+O(h_j^2)$, so $S_N\to(e^{2mT}-1)/(2m)$. Start the second chain at $\pi$, which has finite second moment by quadratic confinement. Its limiting law is $\pi$ by continuous-time invariance. Lower semicontinuity of the quadratic transport cost and relative entropy under joint weak convergence gives both bounds.
\end{proof}

\section{REPRODUCIBILITY: ALGORITHM, HYPERPARAMETERS, AND COST}
\label{app:repro}

This appendix describes the runs of the kernel comparison, the real-data comparison and the study of the number of modes (Sections~\ref{sec:kernel}, \ref{sec:real} and~\ref{sec:testing}). Sections~\ref{sec:bounds} and~\ref{sec:exprobust}--\ref{sec:cost} state their own budgets.

\subsection{Forward step (proximal integrator)}

For $h=\Delta t$ let $f(z)=\|z-y\|_{A^{-1}}^2/(2h)+U(z)$ on $\Ccap$ and $+\infty$ elsewhere. In~\eqref{eq:prox}, $U=H$ and $y=z_n+\sqrt{2hA}\,\xi$. In~\eqref{eq:revstep}, $U=\Ubar$ and $y$ is the explicit right-hand side. Write $d(z)=z+hA\nabla U(z)-y$. The minimum is interior, but a finite Newton trial can cross a wall. The following checked procedure separates accepting a trial from certifying the returned solution.

\begin{algorithm}[H]
\caption{Damped Newton with an equation check}\label{alg:cert}
\begin{algorithmic}[1]
\State \textbf{Input} finite interior start $z$, $U,y,h,A$, residual tolerance $\tau>0$
\For{$j=1,\ldots,100$}
  \State \textbf{if} $\|d(z)\|_{A^{-1}}\le\tau$ \textbf{then return} $z$ with success
  \State Set $G=\nabla f(z)$ and solve $\nabla^2 f(z)s=-G$ by Cholesky
  \State Set $b=-G^\top s$ (squared Newton decrement). Fail on a failed solve or invalid direction.
  \State Try $t=2^{-l}$ for $l=0,\ldots,60$ in order, with $v=z+ts$
  \State Reject nonfinite or infeasible $v$ before evaluating $f(v)$
  \State Accept the first finite $f(v)\le f(z)-0.1tb+10^{-12}(1+|f(z)|)$
  \State \textbf{if} no trial was accepted \textbf{then return} failure. Otherwise set $z=v$
\EndFor
\State Return success only for finite interior $z$ with finite $\|d(z)\|_{A^{-1}}\le\tau$, else failure
\end{algorithmic}
\end{algorithm}

For reverse steps the certified weighted log-gap error is at most $\tau/(2\sqrt h)$ by Theorem~\ref{thm:robust}. The original decrement thresholds $10^{-10}$ and $10^{-16}$ are stopping diagnostics only. Algorithm~\ref{alg:cert} specifies a checked solve, without assuming that every historical run logged this certificate. Section~\ref{sec:exprobust} reports the actual relative defect tests used in the stress studies. On failure, retry once from equal gaps of $0.5$ with the same $y$ and innovation, then report any unresolved failure without advancing the chain.

\subsection{Residual regression}

\begin{table}[H]
\centering\small
\caption{Settings used for the reported runs. Where T-DBM and the VP baselines differ, both columns are given.}
\label{tab:hyper}
\begin{tabular}{lll}
\toprule
Quantity & T-DBM & VP baselines \\
\midrule
Network body & \multicolumn{2}{l}{MLP, $3$ hidden layers, width $128$, SiLU, residual} \\
 & \multicolumn{2}{l}{final layer initialised to zero} \\
Time embedding & \multicolumn{2}{l}{$\sin/\cos$ of $\log\sigma$, frequencies $(0.25,0.5,1,2)$} \\
Optimiser & \multicolumn{2}{l}{Adam, cosine decay, global-norm clip $1.0$} \\
Weight averaging & \multicolumn{2}{l}{EMA, decay $0.998$} \\
Training steps & $15{,}000$ & $15{,}000$ \\
Learning rate & $10^{-3}$ & $2\times10^{-3}$ \\
Batch size & $1024$ & $512$ \\
Time levels / sampling steps & $120$ & $240$ \\
Sub-steps per level & $1$ & --- \\
Forward pool & $15{,}000$ trajectories & --- \\
Noise range & $\sigma_{\min}=0.01$, $T=3$ & $\sigma\in[0.01,50]$, log-uniform \\
Target clip constant & $c_w=30$ & --- \\
\bottomrule
\end{tabular}
\end{table}

Two differences in Table~\ref{tab:hyper} are deliberate and favour the baselines: they are given twice as many sampling steps ($240$ against $120$), and their learning rate and batch size are the values at which they trained most stably in preliminary runs. The main synthetic kernel-spectrum runs of Section~\ref{sec:kernel} use a forward pool of $40{,}000$ rather than $15{,}000$; the main real-data comparisons use $15{,}000$. The time grid is $t_j=\tfrac12\log\bigl(1+\operatorname{geomspace}(e^{\sigma_{\min}^2/\alpha}-1,\ e^{2T}-1)_j\bigr)$, uniform in log-SNR, and $\Delta_j$ is its spacing; with one sub-step per level, $\Delta_j$ is exactly the step at which the one-step target of Section~\ref{sec:method} is formed.

\paragraph{Training and sampling in one procedure.}
Algorithm~\ref{alg:fit} gives the common workflow. The explicit smoothing, scaling and ridge choices below specify the reproducible implementation for Table~\ref{tab:refitstable}. The earlier comparisons use the budgets in Table~\ref{tab:hyper} and Section~\ref{sec:setup}. Their records do not specify every regression and level-sampling convention.

\begin{algorithm}[H]
\caption{T-DBM training and generation with a fixed forward pool}\label{alg:fit}
\begin{algorithmic}[1]
\State Choose an interior training pool, floor and range. Set $c^\star=\overline c_{\rm train}$.
\State Set $\beta=\kappa=1$, $A=\alpha I$ and $\alpha=\overline{\|\lambda\|^2}/(k+\binom{k}{2}+1)$ for full range.
\State Form the grid above with $t_0=0$, $h_i=t_i-t_{i-1}$, $\sigma_i^2=\alpha(1-e^{-2t_i})$.
\State Draw initial states uniformly with replacement from the training pool.
\For{levels $i=1,\ldots,L$}
  \State Advance each path by~\eqref{eq:prox}. Store $z_i$, $Y_i$ from~\eqref{eq:target} and $w_i$ from Section~\ref{sec:training}.
  \State Standardise $z_i$ coordinatewise at this level to obtain $u_i$.
  \State Set $a_i(z)=-\sum_j\nabla\ell_j\,\ell_j(z)/(\ell_j(z)^2+\sigma_i^2)$ over retained factors.
  \State Fit an affine field $B_i(u_i)$ to $v_i=\sigma_i(Y_i-a_i(z_i))$ by weighted ridge regression.
\EndFor
\State Sample path--level pairs uniformly. Fit $n_\theta(u_i,\log\sigma_i)$ to $v_i-B_i(u_i)$
\Statex \hspace{1.5em}by $w_i$-weighted squared loss with Adam. Average parameters after each update.
\State Initialise by forward burn-in. Use the averaged network for generation.
\For{levels $i=L,\ldots,1$}
  \State Standardise the current state $z$ with level $i$ statistics to obtain $u$.
  \State Set $s_\theta=a_i(z)+[B_i(u)+n_\theta(u,\log\sigma_i)]/\sigma_i$.
  \State Solve~\eqref{eq:revstep} with fresh Gaussian noise for $i>1$ and zero noise for $i=1$.
\EndFor
\State Return the final spectrum. Reconstruct in the prescribed frame by~\eqref{eq:recon} if needed.
\end{algorithmic}
\end{algorithm}

For Table~\ref{tab:refitstable}, $k=8$, $\eta_0=10^{-5}$ and $c/\lambda_1\sim\mathrm U(1.05,1.30)$. Each of 1,024 paths contributes at all 120 levels. The ridge penalty is $0.01$ times the path count on all coefficients including the intercept. The network uses the embedding, optimiser and averaging of Table~\ref{tab:hyper} with the width, batch size and budget given alongside Table~\ref{tab:refitstable}. Burn-in uses 100 steps of length $0.05$ from the training mean. This implementation limits Newton steps to $95\%$ of the distance to the first face along the search direction and aborts on solver failure. It checks $\|d\|_\infty/(1+\|y\|_\infty)<10^{-9}$ in the solver's translated coordinates, with the forward confinement centre moved to the right-hand side.

\paragraph{Clipping in the refit experiment.}
Replaying all 30 T-DBM fits reproduced every stored checkpoint. Counting each shared pool once, $1{,}515$ of $15\times1{,}024\times120$ targets ($0.082\%$) had $w_i<1$. All occurred at level one ($9.86\%$ there). The effective sample size $(\sum w)^2/\sum w^2$ was $99.94\%$ of the pooled count and $92.99\%$ at level one. Among the 103 smallest minimum chain gaps of $z_1$ per pool, $56.3\%$ were down-weighted, versus $4.67\%$ elsewhere.

For each observed $z_1$, we also computed the conditional means by summing over all 250 possible initial states with probabilities proportional to $K_1(z_1\mid z_0)$ below, then multiplying by $w_1$ and renormalising for the weighted mean. The mean Euclidean distance between these two $\sigma_1$-scaled means was $131.2$ in the small-gap group and $10.2$ elsewhere. Thus the low overall clip rate masks a substantial first-level change in the regression target. These diagnostics concern this three-photograph study alone.

\paragraph{Local consistency of the unweighted target.}
Fix $t=t_i>0$ and let $X\sim p_{t-h}$ have the exact incoming law for $0<h<t$. Write $a=\nabla\Ubar$, $F(x)=x+hA\nabla H(x)$ and fix a compact set $K$ in the chamber interior. On a relatively compact open neighbourhood $V$ of $K$ inside the chamber, assume that $p_s$ has uniformly bounded spatial derivatives through order three for $s$ near $t$, that $\|p_{t-h}-p_t\|_{C^1(V)}=O(h)$ and that $\inf_K p_t>0$. Assume also that $\int\|a(y)\|p_s(y)\,dy$ is uniformly bounded for these $s$. Then, uniformly on $K$,
\[
  \E[Y_i\mid z_i=x]=\nabla\log p_t(x)+a(x)+O(h)=s^\star(x,t)+O(h).
\]

\begin{proof}
Let $G_h$ be the centred Gaussian density with covariance $2hA$ and set $q=G_h*p_{t-h}$, extending densities by zero outside the chamber. Uniformly for $x\in K$,
\begin{align*}
 q(F(x))&=p_t(x)+O(h), & \nabla q(F(x))&=\nabla p_t(x)+O(h),\\
 (G_h*(a p_{t-h}))(F(x))&=a(x)p_t(x)+O(h).
\end{align*}
Indeed, insert a smooth cutoff supported in $V$ and equal to one near $K$. Since $F(x)=x+O(h)$, the omitted integrals are $O(h^{-M}e^{-c/h})$ for some $M,c>0$ by the Gaussian and first derivative bounds away from zero and the assumed integral bound. For the retained gradient, transfer the derivative to the cutoff density. Taylor expansion about $F(x)$ now gives an $O(h)$ remainder in each convolution by centring and the Gaussian second moment. The shift from $F(x)$ to $x$ and the replacement of $p_{t-h}$ by $p_t$ each cost $O(h)$.

The Jacobian cancels in the conditional law, giving
\[
 \E[a(X)\mid z_i=x]=\frac{(G_h*(a p_{t-h}))(F(x))}{q(F(x))}=a(x)+O(h).
\]
The lower bound on $p_t$ also gives $\nabla\log q(F(x))=\nabla\log p_t(x)+O(h)$. Substitution into the conditional identity in Section~\ref{sec:method} proves the claim.

For comparison, the one-step output density $\rho_h$ from this same exact input satisfies
\[
 \nabla\log\rho_h(x)=DF(x)^\top\nabla\log q(F(x))+\nabla\log\det DF(x).
\]
On $K$, smoothness of $H$ gives $DF=I+O(h)$ and $\partial_j DF=O(h)$. Thus $\partial_j\log\det DF=\operatorname{tr}((DF)^{-1}\partial_j DF)=O(h)$. The same estimate therefore holds with $\nabla\log\rho_h$ in place of $\nabla\log p_t$. This comparison does not control accumulated discretisation error or the bias of the weighted fit.
\end{proof}

\begin{proof}[Proof of Proposition~\ref{prop:invgap}]
Write $X=z_{i-1}$, $Z=z_i$ and $h_i=\Delta_i$. The Lipschitz resolvent in Appendix~\ref{app:transport} maps the Gaussian-perturbed input to an output with all positive moments. By the forward equation,
\[
\nabla\Ubar(Z)=h_i^{-1}A^{-1}(X+\sqrt{2h_i A}\,\xi_i-Z)-\nabla\Uconf(Z).
\]
The last gradient is affine, so the entire right side has all positive moments. In order $(c,\lambda_1,\ldots,\lambda_k)$ choose $v=(k+1,k,\ldots,1)^\top$. Each retained affine factor has $\nabla\ell_j^\top v\ge1$. For positive barrier weights $g_j$ this gives
\[
g_j/\ell_j(Z)\le -v^\top\nabla\Ubar(Z)\le\|v\|\,\|\nabla\Ubar(Z)\|.
\]
This handles simultaneous small gaps and yields all claimed moments. The estimates need not be uniform as $h_i\downarrow0$.
\end{proof}

\paragraph{Incoming and outgoing gaps.}
With $F(z)=z+\Delta_i A\nabla H(z)$, the change of variables from the Gaussian input gives
\[
K_i(z\mid x)=
\frac{\det DF(z)}{(4\pi\Delta_i)^{(k+1)/2}\sqrt{\det A}}
\exp\!\left[-\frac{\|F(z)-x\|_{A^{-1}}^2}{4\Delta_i}\right].
\]
The resolvent gives the inverse of $F$, and $DF$ is similar to a positive definite matrix. At fixed interior $z$ this likelihood is bounded in $x$ and positive up to any finite input wall. Conditional input moments therefore inherit finite unconditional moments after normalisation. In particular, under Proposition~\ref{prop:invgap} the raw targets have finite conditional second moments from step two onward. For the first step, if the input density is comparable to $r^a$ ($a>-1$) on a bounded patch near an isolated wall at distance $r$, the local contribution to the conditional absolute moment of order $p$ is comparable to $\int_0^\epsilon r^{a-p}\,dr$. Indeed the incoming barrier force grows as $1/r$ there and the remaining terms are bounded. For $a=0$ this already diverges at $p=1$. A percentile cutoff by itself gives no positive lower bound on the population gap.

\paragraph{Second moment of the target.}
Let $z_{i-1}\sim\pi$ and fix an interior $z_i=z$ and a step $\Delta_i>0$. Near an isolated face, let $r$ be the normal gap of $z_{i-1}$. The transition density of the implicit step from $z_{i-1}$ to $z$ has a positive finite limit as $r\downarrow0$, so the conditional density of $z_{i-1}$ given $z$ is comparable to $r$ there, while $\|\nabla\Ubar(z_{i-1})\|$ is of order $1/r$ and the other terms of~\eqref{eq:target} are bounded. Hence $\E[\|Y_i\|^2\mid z_i=z]$ contains the divergent integral $\int_0r^{-2}\,r\,dr$. The first moment is finite.

\paragraph{A boundary example for the conditional mean.}
The local $O(h)$ estimate need not extend to $L^2(\pi)$. Take $k=1$, $A=I$, $\beta=\kappa=1$, a Gibbs input and fixed $h>0$. At $x=(\eta_0+r,c)$ with $c$ in a compact interval above the floor, $F_\lambda(x)=-h/r+O(1)$ and $F_c(x)=O(1)$. Write the input as $(\eta_0+d,C)$. Multiplying its Gibbs density by the forward likelihood and integrating out $C$ gives a conditional density proportional to $d e^{-d/(2r)}L_r(d)$. Indeed the cross term in $-(\eta_0+d-F_\lambda)^2/(4h)$ supplies $-d/(2r)+O(d)$. The remaining Gaussian factors and the integral of $(C-\eta_0-d)_+$ against the ceiling Gaussians give $L_r(0)$ bounded away from zero, uniformly bounded local derivatives and Gaussian tail control. Substitution $d=2ru$ gives $\E[d^{-1}\mid x]=1/(2r)+O(1)$ and $\E[d\mid x]=O(r)$. The inverse ceiling gap cancels its Gibbs factor and has bounded conditional mean. Hence
\[
 \E[Y_\lambda\mid x]=-1/(4r)+O(1),\qquad s^\star_\lambda(x,t)=-(\eta_0+r).
\]
The squared discrepancy integrated against the continuous Gibbs density contains $\int_0^\epsilon dr/r$. This example concerns the unweighted mean under a Gibbs input, distinct from a weighted fit on a finite pool.

\begin{proof}[Proof of Proposition~\ref{prop:discreteKL}]
Put $h=\Delta_i$, $X=z_{i-1}$ and $x=z_i$. Rearranging~\eqref{eq:target} gives
\[
 R_h(X)-x-hA(\nabla\Uconf(x)+2s(x))=2hA(Y_i-s(x)).
\]
The reverse map $R_h$ is a diffeomorphism onto $\R^{k+1}$ by strict convexity, interior solvability and the invertible Jacobian. Changing variables in the Gaussian innovation gives
\[
 \log q_i^{s,x}(X)=\log\det DR_h(X)-\tfrac12\log\det(4\pi h A)
 -h\|A^{1/2}(Y_i-s(x))\|^2 .
\]
The first two terms cancel when taking the log ratio of the densities for $m_i$ and $s$. Conditional expectation removes the cross term since $\E[Y_i-m_i(x)\mid x]=0$.

To check finiteness, let $p_i^h$ be the discrete forward density at level $i\ge1$. In the formula for $K_i$ the Gaussian convolution is bounded above and bounded below by $c_1\exp(-c_2(1+\|F(z)\|^2))$ by restricting the input to a bounded set of positive mass. Also $\det DF\ge1$ and grows at most polynomially in inverse gaps, as does $\det DR_h$. Proposition~\ref{prop:invgap} thus gives integrable log marginal and transition densities. Bayes' formula gives the same for the reverse conditional at $i\ge2$, and the displayed log model density is integrable by the second moments. The same marginal bounds for a finite positive burn-in from an interior point give $\KL(p_L^h\Vert\nu_b)<\infty$.

By the chain rule, the path divergence from level $L$ through level one is this initial divergence plus the sum of the expected conditional divergences for $i=L,\ldots,2$. This uses the discrete terminal law, unlike~\eqref{eq:kl}. At $i=1$ the true backward conditional is atomic for an empirical pool, and the final deterministic update has no Gaussian density. Neither is covered by the identity.
\end{proof}

\subsection{Baselines}

The VP baselines share the network body, the optimiser family, the weight averaging and the number of training steps with T-DBM; Table~\ref{tab:hyper} lists the quantities that differ. Beyond those they differ in the coordinate map and in the noise schedule, which is log-uniform in $\sigma\in[0.01,50]$ with EDM preconditioning \citep{karras2022} (an exact Gaussian skip connection on unit-variance data). The log-gap map $u_\ell=\log X_\ell$ uses the preprocessed gaps directly. Section~\ref{sec:real} specifies the dataset-dependent spacings. The evaluation metric floors interior gaps at $10^{-6}$. The rank-Gaussian variant additionally applies a per-coordinate quantile transform to standard normal before whitening, with the inverse applied on generation.

\subsection{Metrics}

Sliced $W_2$ uses $200$ random directions drawn once from a fixed seed ($99$) and shared across every method and every run, so the same projections are used throughout. The scale-normalised variant \texttt{sw2z} divides each coordinate by the per-coordinate standard deviation of the reference sample before slicing. The log-gap $W_1$ averages the one-dimensional Wasserstein distance over the $k-1$ interior log-gaps. Reported $p$-values are two-sided paired tests across training sets, paired on the seed.

\subsection{Cost}

All runs used two CPU cores and no GPU. Generating $10^4$ samples at $k=8$ takes about $9$\,s for T-DBM against about $2$\,s for log-gap VP with twice as many steps, the difference being the convex solve at each step. A single training run at the settings of Table~\ref{tab:hyper} is minutes rather than hours; the cost of the paper is dominated by the number of cells (values of $k$, $N$ and seed), not by any individual fit.

\subsection{What is not controlled}

The eigenframe is prescribed rather than learned and the networks are small. Settings were chosen on separate validation data and then fixed once and reused across every cell reported here; we did not run a per-cell search. T-DBM received more development effort than the baselines, because its training target had to be designed; the comparison is therefore not effort-neutral. Neither method is presented at its best achievable accuracy.

\section{BOUNDARY PROOF FOR RESTRICTED INTERACTIONS}
\label{app:range}

This argument proves the boundary statement of Proposition~\ref{prop:range}. It also supplies the affine-stratum and finite-lifetime details for Lemma~\ref{lem:cluster} and Theorem~\ref{thm:nonhit} of the full model.
Let $D=\Ccap$ and write the retained affine factors as $\ell_j(z)=a_j^\top z+b_j$, with $p_r=m_r+2$ of them.
Let $\zeta$ be the maximal lifetime obtained by stopping on the compact exhaustion $D_m=\{\|z\|<m,\ \min_\ell X_\ell>1/m\}$.
Smoothness and local Lipschitz continuity give a unique maximal strong solution by the usual cutoff construction.

\paragraph{Boundedness and existence of a finite-lifetime limit.}
With $z_\circ=\eta_0\mathbf 1$ and $V=1+\|A^{-1/2}(z-z_\circ)\|^2$, all factors are homogeneous about $z_\circ$.
Euler's identity gives
\[
\mathcal{L}V=2(k+1)+2p_r-2(z-z_\circ)^\top\nabla\Uconf\le C-c_2V.
\]
Stop at $T$, at exit from $D_m$, or at the first time $V$ reaches $b$.
It\^o's formula and nonnegativity yield a hitting probability of at most $(V(z_0)+CT)/b$; first send $m$ and then $b$ to infinity.
Paths are therefore bounded before any finite lifetime.
To exclude oscillation near the boundary, take $v=(k,k-1,\ldots,1,k+1)^\top$ and pair the integral SDE with $A^{-1}v$.
Writing $b_0=-A\nabla\Uconf$, we obtain
\[
\sum_j(a_j^\top v)\int_0^t\frac{ds}{\ell_j(z_s)}
=v^\top A^{-1}\Bigl(z_t-z_0-\int_0^t b_0(z_s)\,ds-\sqrt{2A}\,W_t\Bigr).
\]
Every $a_j^\top v\ge1$.
On a bounded path with $\zeta<\infty$ the right-hand side is bounded, so every inverse factor is integrable up to $\zeta$.
The integral equation gives a finite limit $z_{\zeta-}$; maximality excludes an interior limit.

\paragraph{Affine normal coordinates.}
For a nonempty set $S$ of vanishing chain gaps, let $E_S$ be their affine zero plane in whitened coordinates $y=A^{-1/2}z$.
Fix $y_S\in E_S$, let $P_S$ project orthogonally onto $(E_S-E_S)^\perp$, and set $U=P_S(y-y_S)$ and $R=\|U\|^2/2$.
The offset $y_S$ is essential for floor strata.
Localise to $\|z\|<m$ and all nonactive gaps $>1/m$.
Every vanishing factor is linear in $U$, and their product is homogeneous of degree $M_{S,r}$.
The other log gradients and the confinement drift are bounded.
It\^o's formula and Euler's identity give
\[
dR=(d_S+M_{S,r}+U^\top b_t)\,dt+2\sqrt R\,dB_t,\qquad\|b_t\|\le K.
\]
The active chain equalities are independent, and each is retained; hence $d_S=|S|$, $M_{S,r}\ge|S|$ and $\delta=d_S+M_{S,r}\ge2$.
For full interaction the counts reduce to Table~\ref{tab:dim}.

\paragraph{Critical non-attainment.}
On $0<R<1$ define $\Phi(x)=\int_x^1 e^{K\sqrt{2u}}\,du/u$.
As $x\downarrow0$ it increases to infinity, and it satisfies $2x\Phi''(x)=(K\sqrt{2x}-2)\Phi'(x)$.
Its drift along the stopped process is
\[
\bigl[\delta-2+U^\top b_t+K\sqrt{2R}\bigr]\Phi'(R)\le0.
\]
Start at a rational time $q$ on the event that the process is in the localised region and $1/j\le R_q<1$.
Stop at $R\le a$, at $R\ge1$, at exit from the region, at exit from the compact exhaustion, or at a deterministic horizon $T$.
Optional stopping bounds the probability of reaching $a<1/j$ before the other stops by $\Phi(1/j)/\Phi(a)$.
Send the exhaustion level to infinity and $a$ to zero.
At a finite boundary lifetime the path would, by the preceding argument, have a limiting point; it would eventually remain in the region corresponding to its exact vanishing set, with $R\to0$.
Some rational $q$ and integers $m,j,T$ would then realise one of the excluded events.
The countable union is null.
Thus $\zeta=\infty$ almost surely, including at the critical unit exponent.\hfill\qedsymbol

\section{GLOSSARY OF SYMBOLS}

\begin{center}
\begin{tabular}{@{}ll@{}}
\toprule
Symbol & Meaning \\
\midrule
$\Ccap$ & open capped-and-floored Weyl chamber \\
$H$ & Coulomb-plus-wall-plus-quadratic Hamiltonian \\
$A$ & constant diffusion tensor $\diag(\alpha,\ldots,\alpha,\sigma_c^2/2)$ \\
$\Ubar$ & singular part of $H$ (Vandermonde $+$ walls) \\
$h$ & $\exp(-\Ubar)$, product of linear gap factors \\
$X_0,X_i,X_k$ & ceiling, crossing, and floor gaps \\
$S,\ C_a$ & full collision stratum and its $a$th connected cluster \\
$d_S,M_S,\delta_S$ & codimension, number of vanishing factors, Bessel dimension \\
$R$ & squared normal radius $\|U\|^2/2$ \\
$\pi$ & Gibbs invariant $Z^{-1}e^{-H}$ \\
$s^\star$ & residual $\nabla\log p_t+\nabla\Ubar=-\nabla U_{\mathrm{conf}}$ at stationarity \\
$V_k$ & prescribed orthonormal eigenframe (not sampled) \\
$\Pi_\varepsilon$ & post-step projection onto the $\varepsilon$-interior \\
\bottomrule
\end{tabular}
\end{center}

\begin{thebibliography}{99}
\setlength{\itemindent}{-\leftmargin}
\makeatletter\renewcommand{\@biblabel}[1]{}\makeatother

\bibitem[\protect\citeauthoryear{Ahn and Chewi}{2021}]{ahn2021mirror}
K.~Ahn and S.~Chewi (2021).
Efficient constrained sampling via the mirror-Langevin algorithm.
\textit{NeurIPS}.

\bibitem[\protect\citeauthoryear{Altschuler and Chewi}{2023}]{acreverse}
J.~M.~Altschuler and S.~Chewi (2023).
Shifted composition I: Harnack and reverse transport inequalities.
\href{https://arxiv.org/abs/2311.14520}{\textit{arXiv:2311.14520}}.

\bibitem[\protect\citeauthoryear{Anderson}{1982}]{anderson1982}
B.~D.~Anderson (1982).
Reverse-time diffusion equation models.
\textit{Stochastic Processes and their Applications}, 12(3):313--326.

\bibitem[\protect\citeauthoryear{Anderson, Guionnet, and Zeitouni}{2010}]{anderson2010rmt}
G.~W.~Anderson, A.~Guionnet, and O.~Zeitouni (2010).
\textit{An Introduction to Random Matrices}.
Cambridge University Press.

\bibitem[\protect\citeauthoryear{Bahar, Atilgan, and Erman}{1997}]{bahar1997}
I.~Bahar, A.~R.~Atilgan, and B.~Erman (1997).
Direct evaluation of thermal fluctuations in proteins using a single-parameter harmonic potential.
\textit{Folding and Design}, 2(3):173--181.

\bibitem[\protect\citeauthoryear{Beckstein et al.}{2009}]{beckstein2009}
O.~Beckstein, E.~J.~Denning, J.~R.~Perilla, and T.~B.~Woolf (2009).
Zipping and unzipping of adenylate kinase: atomistic insights into the ensemble of open/closed transitions.
\textit{Journal of Molecular Biology}, 394(1):160--176.

\bibitem[\protect\citeauthoryear{Bru}{1991}]{bru1991}
M.-F.~Bru (1991).
Wishart processes.
\textit{Journal of Theoretical Probability}, 4:725--751.

\bibitem[\protect\citeauthoryear{C\'epa and L\'epingle}{1997}]{cepa1997}
E.~C\'epa and D.~L\'epingle (1997).
Diffusing particles with electrostatic repulsion.
\textit{Probability Theory and Related Fields} 107, 429--449.

\bibitem[\protect\citeauthoryear{C\'epa and L\'epingle}{2007}]{cepa2007}
E.~C\'epa and D.~L\'epingle (2007).
No multiple collisions for mutually repelling Brownian particles.
\textit{S\'eminaire de Probabilit\'es XL}, Lecture Notes in Mathematics 1899, Springer, 241--246.

\bibitem[\protect\citeauthoryear{De Bortoli et al.}{2022}]{debortoli2022riemannian}
V.~De~Bortoli, E.~Mathieu, M.~Hutchinson, J.~Thornton, Y.~W.~Teh, and A.~Doucet (2022).
Riemannian score-based generative modelling.
\textit{NeurIPS}.

\bibitem[\protect\citeauthoryear{Dyson}{1962}]{dyson1962}
F.~J.~Dyson (1962).
A Brownian-motion model for the eigenvalues of a random matrix.
\textit{Journal of Mathematical Physics}, 3(6):1191--1198.

\bibitem[\protect\citeauthoryear{Fishman et al.}{2023}]{fishman2023constrained}
N.~Fishman, L.~Klarner, V.~De~Bortoli, E.~Mathieu, and M.~Hutchinson (2023).
Diffusion models for constrained domains.
\textit{Transactions on Machine Learning Research}.

\bibitem[\protect\citeauthoryear{Floto et al.}{2023}]{floto2023simplex}
G.~Floto, T.~Jonsson, M.~Nica, S.~Sanner, and E.~Z.~Zhu (2023).
Diffusion on the probability simplex.
\textit{arXiv:2309.02530}.

\bibitem[\protect\citeauthoryear{Gowers et al.}{2016}]{gowers2016}
R.~J.~Gowers, M.~Linke, J.~Barnoud, T.~J.~E.~Reddy, M.~N.~Melo, S.~L.~Seyler, J.~Doma\'nski, D.~L.~Dotson, S.~Buchoux, I.~M.~Kenney, and O.~Beckstein (2016).
MDAnalysis: a Python package for the rapid analysis of molecular dynamics simulations.
\textit{Proceedings of the 15th Python in Science Conference}, 98--105.

\bibitem[\protect\citeauthoryear{Holdijk et al.}{2023}]{holdijk2023}
L.~Holdijk, Y.~Du, F.~Hooft, P.~Jaini, B.~Ensing, and M.~Welling (2023).
Stochastic optimal control for collective variable free sampling of molecular transition paths.
\textit{NeurIPS}.

\bibitem[\protect\citeauthoryear{H\"ormander}{1967}]{hormander1967}
L.~H\"ormander (1967).
Hypoelliptic second order differential equations.
\textit{Acta Mathematica}, 119:147--171.

\bibitem[\protect\citeauthoryear{Hyv\"arinen}{2005}]{hyvarinen2005}
A.~Hyv\"arinen (2005).
Estimation of non-normalized statistical models by score matching.
\textit{JMLR}, 6:695--709.

\bibitem[\protect\citeauthoryear{Karimian et al.}{2026}]{karimian2026}
R.~Karimian, A.~Mohades, and J.~Lederer (2026).
How many directions must a truncated diffusion sampler retain? Matching bounds under power-law spectra.
\href{https://arxiv.org/abs/2610.10640}{\textit{arXiv:2610.10640}}.

\bibitem[\protect\citeauthoryear{Karras et al.}{2022}]{karras2022}
T.~Karras, M.~Aittala, T.~Aila, and S.~Laine (2022).
Elucidating the design space of diffusion-based generative models.
\textit{NeurIPS}.

\bibitem[\protect\citeauthoryear{Kingma and Ba}{2015}]{kingma2015}
D.~P.~Kingma and J.~Ba (2015).
Adam: a method for stochastic optimization.
\textit{ICLR}.

\bibitem[\protect\citeauthoryear{K\"onig and Schmid}{2010}]{konig2010}
W.~K\"onig and P.~Schmid (2010).
Brownian motion in a truncated Weyl chamber.
\textit{arXiv:1008.3142}.

\bibitem[\protect\citeauthoryear{L\'eonard}{2014}]{leonard2014}
C.~L\'eonard (2014).
A survey of the Schr\"odinger problem and some of its connections with optimal transport.
\textit{Discrete and Continuous Dynamical Systems}, 34(4):1533--1574.

\bibitem[\protect\citeauthoryear{L\'epingle}{2010}]{lepingle2010}
D.~L\'epingle (2010).
Boundary behavior of a constrained Brownian motion between reflecting-repellent walls.
\textit{Probability and Mathematical Statistics} 30(2), 273--287.

\bibitem[\protect\citeauthoryear{Lions and Sznitman}{1984}]{lions1984}
P.-L.~Lions and A.-S.~Sznitman (1984).
Stochastic differential equations with reflecting boundary conditions.
\textit{Communications on Pure and Applied Mathematics}, 37(4):511--537.

\bibitem[\protect\citeauthoryear{Mangoubi and Vishnoi}{2022}]{mangoubi2022}
O.~Mangoubi and N.~K.~Vishnoi (2022).
Re-analyze Gauss: bounds for private matrix approximation via Dyson Brownian motion.
\textit{NeurIPS}.

\bibitem[\protect\citeauthoryear{Mangoubi and Vishnoi}{2025}]{mangoubi2025}
O.~Mangoubi and N.~K.~Vishnoi (2025).
Private low-rank approximation for covariance matrices, Dyson Brownian motion, and eigenvalue-gap bounds for Gaussian perturbations.
\textit{arXiv:2502.07657}.

\bibitem[\protect\citeauthoryear{Meyn and Tweedie}{1993}]{meyn1993}
S.~P.~Meyn and R.~L.~Tweedie (1993).
Stability of Markovian processes III: Foster--Lyapunov criteria for continuous-time processes.
\textit{Advances in Applied Probability}, 25(3):518--548.

\bibitem[\protect\citeauthoryear{Michaud-Agrawal et al.}{2011}]{michaud2011}
N.~Michaud-Agrawal, E.~J.~Denning, T.~B.~Woolf, and O.~Beckstein (2011).
MDAnalysis: a toolkit for the analysis of molecular dynamics simulations.
\textit{Journal of Computational Chemistry}, 32(10):2319--2327.

\bibitem[\protect\citeauthoryear{Ngo and Taguchi}{2018}]{ngotaguchi}
H.-L.~Ngo and D.~Taguchi (2018).
Semi-implicit Euler--Maruyama approximation for non-colliding particle systems.
\href{https://arxiv.org/abs/1706.10119v2}{\textit{arXiv:1706.10119v2}}.

\bibitem[\protect\citeauthoryear{Nordenh\"og and Sharma}{2025}]{nordenhog2025}
A.~Nordenh\"og and A.~Sharma (2025).
Score-based constrained generative modeling via Langevin diffusions with boundary conditions.
\textit{arXiv:2510.23985}.

\bibitem[\protect\citeauthoryear{Pandey et al.}{2020}]{pandey2020}
A.~Pandey, A.~Kumar, and S.~Puri (2020).
Finite-range Coulomb gas models. I. Some analytical results.
\href{https://doi.org/10.1103/PhysRevE.101.022217}{\textit{Physical Review E}, 101:022217}.

\bibitem[\protect\citeauthoryear{Revuz and Yor}{1999}]{revuz1999}
D.~Revuz and M.~Yor (1999).
\textit{Continuous Martingales and Brownian Motion}.
Springer.

\bibitem[\protect\citeauthoryear{Schwarz et al.}{2026}]{schwarz2025}
T.~Schwarz, C.~Dieball, C.~Kogler, R.~Lambiotte, A.~Doucet, A.~Godec, and G.~Deligiannidis (2026).
Permutation-invariant spectral learning via Dyson diffusion.
\textit{NeurIPS}. arXiv:2510.08535v2.

\bibitem[\protect\citeauthoryear{Song et al.}{2021}]{song2021sde}
Y.~Song, J.~Sohl-Dickstein, D.~P.~Kingma, A.~Kumar, S.~Ermon, and B.~Poole (2021).
Score-based generative modeling through stochastic differential equations.
\textit{ICLR}.

\bibitem[\protect\citeauthoryear{Song, Yao, and Yuan}{2022}]{song2022eigenvalues}
J.~Song, J.~Yao, and W.~Yuan (2022).
Recent advances on eigenvalues of matrix-valued stochastic processes.
\textit{Journal of Multivariate Analysis}, 188:104847.

\bibitem[\protect\citeauthoryear{Tao}{2012}]{tao2012}
T.~Tao (2012).
\textit{Topics in Random Matrix Theory}.
AMS.

\bibitem[\protect\citeauthoryear{van der Walt et al.}{2014}]{vanderwalt2014}
S.~van der Walt, J.~L.~Sch\"onberger, J.~Nunez-Iglesias, F.~Boulogne, J.~D.~Warner, N.~Yager, E.~Gouillart, T.~Yu, and the scikit-image contributors (2014).
scikit-image: image processing in Python.
\textit{PeerJ}, 2:e453.

\end{thebibliography}
\end{document}